\documentclass{article}

\usepackage{microtype}
\usepackage{graphicx}
\usepackage{booktabs}
\usepackage{hyperref}

\usepackage[preprint]{icml2027} 

\usepackage{amsmath}
\usepackage{amssymb}
\usepackage{mathtools}
\usepackage{amsthm}

\usepackage{url}
\usepackage{float}
\usepackage{multirow}
\usepackage{tikz}
\usetikzlibrary{positioning,arrows.meta,fit,shapes.misc}

\usepackage{amsmath,amsfonts,bm}

\def\eqref#1{equation~\ref{#1}}

\def\1{\bm{1}}

\DeclareMathAlphabet{\mathsfit}{\encodingdefault}{\sfdefault}{m}{sl}
\SetMathAlphabet{\mathsfit}{bold}{\encodingdefault}{\sfdefault}{bx}{n}

\def\gR{{\mathcal{R}}}

\newcommand{\R}{\mathbb{R}}

\newcommand{\diag}{\operatorname{diag}}

\newcommand{\x}{\textcolor{red}{XXX }}

\newif\ifrebuttal
\rebuttalfalse

\newtheorem{prop}{Proposition}
\newtheorem{cor}{Corollary}
\newtheorem{lm}{Lemma}

\icmltitlerunning{Overcoming Stiffness Barriers in Neural ODE Training}

\hypersetup{
    pdfsubject={},
    pdfkeywords={Neural ODEs, stiff systems, collocation}
}

\begin{document}

\twocolumn[
  \icmltitle{Overcoming Stiffness Barriers in Neural ODE Training}

  \begin{icmlauthorlist}
    \icmlauthor{Jake Chuharski}{mit}
    \icmlauthor{Theodoros Xenakis}{ntnu}
    \icmlauthor{Saket Murali}{cornell}
    \icmlauthor{Alan Edelman}{mit}
    \icmlauthor{Christopher V. Rackauckas}{mit}
  \end{icmlauthorlist}

  \icmlaffiliation{mit}{Massachusetts Institute of Technology, Cambridge, MA, USA}
  \icmlaffiliation{ntnu}{Norwegian University of Science and Technology, Trondheim, Norway}
  \icmlaffiliation{cornell}{Cornell University, Ithaca, NY, USA}

  \icmlcorrespondingauthor{Jake Chuharski}{chuharsk@mit.edu}

  \icmlkeywords{Neural ODEs, stiff systems, collocation, Machine Learning, ICML}

  \vskip 0.3in
]

\printAffiliationsAndNotice{}

\begin{abstract}
    It was recently established that vanishing sensitivities to fast decay rates can hinder shooting based training of stiff neural ODEs. Does addressing this difficulty require fundamentally new training methods? We investigate how established representation and training techniques can be combined to avoid differentiation through an initial value solve. Specifically, we combine a production rate parameterization with a derivative matching initialization and simultaneous collocation. 
    Analytically, we show for the Dahlquist test equation $u'=-au$, $a>0$, that transformed derivative matching with exact targets retains a restoring gradient for overestimated rates. On one Radau IIA interval with fixed positive damping, the initial joint collocation step retains a nonvanishing log-rate correction as the corresponding shooting step vanishes. With sufficiently small damping and an interpolated initial trajectory, full joint steps converge to the discrete fit from any overestimate. We also show by counterexample that exact trajectory and derivative fits need not identify fast Jacobian eigenvalues. 
    Experimentally, we evaluate both trajectory fitting and extrapolation on six stiff benchmarks. With the same architecture and derivative-matching initialization, collocation achieves lower minimum training errors than shooting on every benchmark where both methods complete. Extrapolation also improves on several systems, although even accurate training fits can extrapolate poorly.
\end{abstract}
\section{Introduction}\label{sec:introduction}

Neural ordinary differential equations (neural ODEs) learn continuous-time dynamics by parameterizing the vector-field of an ODE with a neural network 
\begin{equation}
    \frac{du}{dt}=f_\theta(t,u(t)), \qquad u(t_0)=u_0,
\end{equation}
and obtaining trajectories by numerical integration \citep{Chen18}.
Trajectories can be evaluated at arbitrary times, making neural ODEs well suited for scientific system identification, but learning stiff dynamics remains challenging \citep{shampine1979users,Hairer96,Kim21}. Although there is no single agreed upon mathematical definition of stiffness, many characterize stiffness as the presence of rapidly damped perturbations occurring far shorter than the solution's relevant timescale \citep{sderlind2014stiffness}. These rapidly decaying modes can impose restrictive stability requirements on numerical integration while having little influence on the trajectory after an initial transient. Their recovery therefore depends on how the dynamics are represented, how parameters are estimated, and what information the observations contain. 

Standard shooting based training estimates parameters by solving an initial value problem and then differentiating the resulting predictions with respect to those parameters. In particular, for stiff systems, one typically uses stable solvers (often implicit methods) to relax the stability restrictions imposed by fast modes. However, stable numerical integration does not necessarily produce useful parameter sensitivities. Indeed, \citet{fronk2025vanishing} analyze how sensitivities to fast decay rates vanish through the stability functions of $A$-stable stiff integration methods. They show that an excessively fast candidate rate can produce predictions whose sensitivities vanish with further rate changes even when those predictions disagree with the observations.
In this context, \citet{fronk2025vanishing} call for ``fundamentally new tools or theoretical breakthroughs.''
Motivated by this question, we ask whether established training formulations can retain useful corrections to overestimated fast rates without differentiating through an initial value solve.

We investigate this question by addressing two related difficulties that stiffness creates for neural ODEs: a \textit{representation barrier}, in what the vector-field must be able to express, and a \textit{sensitivity barrier}, in whether training can reach the parameters that express it. The chosen parameterization couples the difficulties because it determines which rates can be expressed and how changing a parameter affects the rates. Our approach, therefore, pairs a representation suited for widely separated scales with training that acts through local dynamics residuals. 

To address the sensitivity barrier, we initialize the network by matching the vector field to finite-difference estimates of the derivatives at observed states. We then use simultaneous collocation to update the trajectory and network parameters jointly. Consider how this differs from shooting on a single Radau interval. Shooting solves the stage equations before differentiating the endpoint prediction. Collocation keeps those equations as residuals, so the update requires no differentiation through an initial value solve.

The representation barrier matters because the local rates that training seeks to recover may differ by orders of magnitude in stiff systems. Existing approaches improve the representation of widely separated scales through scaling \citep{Kim21}, transformations of the stiff dynamics \citep{Caldana25}, or structured decompositions that isolate stiff components \citep{Loya25}. Following the production-destruction view of stiff kinetics \citep{zinihi2026structurepreserving}, we write
\begin{equation}
    f_\theta(u) = P_\theta(u) + R_\theta(u)\odot u.
\end{equation}
Here, \(P_\theta\) is an additive production term and \(R_\theta\) is a state-proportional rate that supplies damping or amplification. Data-derived scales and output transformations allow moderate raw network outputs to represent physical coefficients spanning many orders of magnitude. The rate term contributes directly to the local Jacobian, whose full spectrum also depends on the state derivatives of both terms.

Our contributions are threefold. First, for the Dahlquist test equation \citep{Dahlquist1963}, we show that transformed derivative matching with exact targets and joint collocation retain useful corrections to overestimated rates as shooting loses sensitivity. On one Radau IIA interval, we prove that full joint steps with sufficiently small damping and an interpolated initial trajectory converge to the discrete fit from every overestimate. For fixed accuracy, the number of steps grows at most logarithmically with the initial rate (Section~\ref{sec:scalar-analysis}).

Second, we compare collocation and shooting on six stiff benchmarks using the same production--rate network and derivative-matching initialization (Section~\ref{sec:results}). Collocation yields lower minimum training error on all five problems where both procedures finish, lower median training error on four and lower median extrapolation error on three.

Finally, we show by counterexample that even perfect extrapolation along a single trajectory can leave a fast Jacobian eigenvalue undetermined. We therefore evaluate recovery of the vector field and its Jacobian spectrum separately from trajectory accuracy.
\section{Related Work}\label{sec:related-work}
Work on stiff neural ODEs has addressed both numerical integration and the computation of parameter sensitivities. \citet{Kim21} combine scaling with stabilized sensitivity calculations, and \citet{fronk2024implicit, fronk2024exponential} study training with implicit single step and explicit exponential integrators. \citet{zhang2023PNODE} use discrete adjoints and check-pointing to compute consistent gradients efficiently, including through implicit integration methods. \citet{Pal21} use local error and stiffness estimates to encourage dynamics that are cheaper to integrate. These approaches retain training through numerical trajectories. \citet{fronk2025vanishing} analyze how sensitivities to fast decay rates vanish through the stability functions of stiff methods. An accurately computed shooting gradient can therefore still provide little information for correcting those rates. 

Derivative fitting and simultaneous collocation provide alternative ways to constrain the learned vector-field. \citet{Roesch21} fit the vector-field to state--derivative pairs obtained from a collocation approximation. \citet{huang2025training} combine a related derivative fit with normalization and use the result to initialize solver-based neural-ODE training. \citet{peng2025spinodestiffphysicsinformedneural} similarly use derivative fitting as an intermediate stage. An initial neural ODE fit gives estimated derivatives for training a chemical reaction network with prescribed reaction pathways, followed by refinement with numerical integration. \citet{Shapovalova25} instead optimize a polynomial trajectory and network parameters jointly, while \citet{Langenkamp25} extend direct collocation to physics-enhanced neural ODEs using a high-order Radau transcription. These simultaneous formulations allow parameters to enter local dynamics residuals directly. 

Representation choices complement these training strategies. \citet{Kim21} use deep networks with rectified activations and scale the network outputs and losses. \citet{Caldana25} learn a time reparameterization from the adaptive steps of an implicit reference solver, producing a nonstiff surrogate that can be integrated explicitly. \citet{Loya25} learn a linear--nonlinear decomposition, constrain the spectrum of the linear part, and use an exponential integrator. Related work in chemical kinetics transforms reaction rates with a latent $\operatorname{asinh}$ map \citep{dppel2023efficient} or imposes a gain--loss form with a positivity-preserving discretization \citep{zinihi2026structurepreserving}. These approaches provide explicit mechanisms for handling separated scales and constraints. 
Prior evaluations include trajectory fitting over the observation
interval \citep{Kim21}, prediction beyond it \citep{Shapovalova25}
and recovery of fast modes \citep{valorani2026learning}. We
examine all three on six stiff benchmarks.
\section{Method}\label{sec:methods}
We construct a production rate vector-field (\ref{sec:architecture}) and estimate its parameters in two stages (\ref{sec:training}). We are given observations
\[
\mathcal{D} = \{(t_i,y_i)\}_{i=1}^{N},
\qquad y_i \in \mathbb{R}^{d},
\]
sampled from an unknown dynamical system at times $t_1 < \cdots < t_N$.
Our goal is to learn a neural ODE \(f_\theta\) defining:
\[
\frac{du}{dt} = f_\theta(t,u).
\]
For the autonomous systems considered in this work, we suppress the time argument and write $f_\theta(u)$, with $\theta$ being the network's trainable parameters.

\subsection{Production--rate parameterization}
\label{sec:architecture}

We parameterize the vector-field as
\begin{equation}
    f_\theta(u)
    =
    P_\theta(u)+R_\theta(u)\odot u,
    \label{eq:production-rate}
\end{equation}
where \(P_\theta\) is a signed additive term and \(R_\theta\) is a state-dependent rate. The additive term can remain nonzero when a state coordinate vanishes, while the rate term provides a direct mechanism for the network to apply state proportional damping or amplification. Here $\odot$ and $\oslash$ denote coordinatewise multiplication and division respectively. 

The network receives two views of the state: a linear normalization $\widehat u$ that preserves variation over the observed coordinate ranges, and an $\operatorname{asinh}$ compressed view $z$ that accommodates differences in magnitude. We concatenate these as $\phi(u) =\begin{bmatrix}\widehat u\\z\end{bmatrix} \in\mathbb{R}^{2d}$. A shared network maps $\phi(u)$ to bounded production and rate outputs $\alpha_\theta$ and $\beta_\theta$, as shown in Figure \ref{fig:two-view-two-head}. The exact input normalizations are given in Appendix \ref{app:complete-param}. 

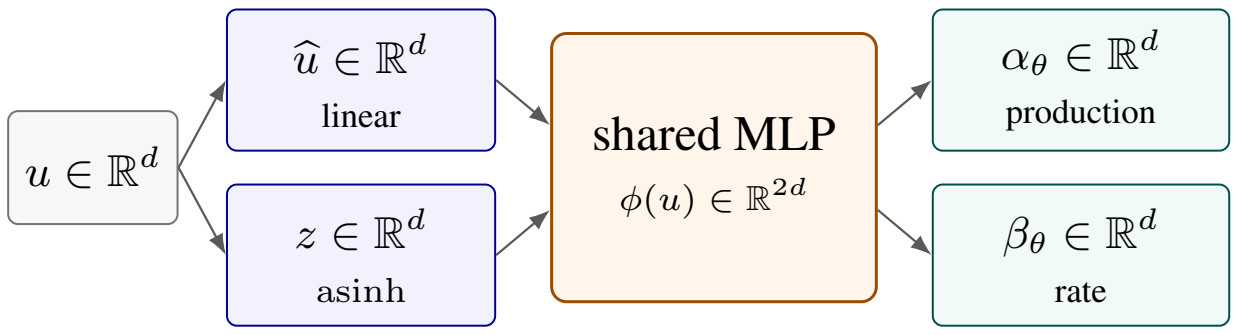
\begin{figure}[h]
\centering
\resizebox{0.98\linewidth}{!}{%
\begin{tikzpicture}[
    font=\footnotesize,
    >={Latex[length=1.5mm]},
    flow/.style={
        ->,
        line width=0.45pt,
        draw=black!65
    },
    state/.style={
        draw=black!55,
        fill=black!3,
        rounded corners=2pt,
        minimum width=12mm,
        minimum height=8mm,
        inner sep=2pt
    },
    view/.style={
        draw=blue!55!black,
        fill=blue!5,
        rounded corners=2pt,
        minimum width=19mm,
        minimum height=10mm,
        align=center,
        inner xsep=3pt,
        inner ysep=2.5pt
    },
    network/.style={
        draw=orange!60!black,
        fill=orange!8,
        rounded corners=3pt,
        minimum width=23mm,
        minimum height=19mm,
        align=center,
        inner xsep=3pt,
        inner ysep=3pt,
        line width=0.6pt
    },
    head/.style={
        draw=teal!60!black,
        fill=teal!5,
        rounded corners=2pt,
        minimum width=21mm,
        minimum height=10mm,
        align=center,
        inner xsep=3pt,
        inner ysep=2.5pt
    }
]

\node[state] (u) at (0,0)
    {$u\in\mathbb{R}^d$};

\node[view] (uhat) at (1.9,0.62)
    {$\widehat u\in\mathbb{R}^d$\\[0.3mm]
     {\scriptsize linear}};

\node[view] (z) at (1.9,-0.62)
    {$z\in\mathbb{R}^d$\\[0.3mm]
     {\scriptsize $\operatorname{asinh}$}};

\node[network] (mlp) at (4.4,0)
    {{\normalsize shared MLP}\\[0.7mm]
     {\scriptsize $\phi(u)\in\mathbb{R}^{2d}$}};

\node[head] (alpha) at (7.0,0.62)
    {$\alpha_\theta\in\mathbb{R}^d$\\[0.3mm]
     {\scriptsize production}};

\node[head] (beta) at (7.0,-0.62)
    {$\beta_\theta\in\mathbb{R}^d$\\[0.3mm]
     {\scriptsize rate}};

\draw[flow] (u.east) -- (uhat.west);
\draw[flow] (u.east) -- (z.west);

\draw[flow]
    (uhat.east) -- ([yshift=3mm]mlp.west);
\draw[flow]
    (z.east) -- ([yshift=-3mm]mlp.west);

\draw[flow]
    ([yshift=3mm]mlp.east) -- (alpha.west);
\draw[flow]
    ([yshift=-3mm]mlp.east) -- (beta.west);

\end{tikzpicture}%
}
\caption{Two-view, two-head production--rate network.}
\label{fig:two-view-two-head}
\end{figure}

To scale the outputs, let $s_j$ be the largest absolute secant slope between consecutive observations and let $y_{\mathrm{scale},j}$ denote the observed range of coordinate $j$. Following the data dependent scaling strategy of \cite{Kim21}, we use the following three scalings
\[
\begin{gathered}
s_j =
\max_{1\leq i<N}
\left|
\frac{y_{i+1,j}-y_{i,j}}
     {t_{i+1}-t_i}
\right|,
\\[3pt]
\kappa = 10^{-3}s,
\qquad
\rho = s\oslash y_{\mathrm{scale}},
\end{gathered}
\]
with $s$ as in Appendix \ref{app:complete-param}, along with numerical safeguards. The scales $\kappa$ and $\rho$ have units of state per unit time and inverse time respectively. 

The default negative rate parameterization is
\begin{equation}
\begin{aligned}
f_\theta(u)
&=
\underbrace{
    \kappa \odot
    \sinh\,\Bigl(
        \alpha_\theta\bigl(\phi(u)\bigr)
    \Bigr)
}_{P_\theta(u)}
\\[4pt]
&\quad+
\underbrace{
    \Bigl[
        -\rho \odot
        \exp\,\Bigl(
            \beta_\theta\bigl(\phi(u)\bigr)
        \Bigr)
    \Bigr]\odot u
}_{R_\theta(u)\odot u}.
\end{aligned}
\label{eq:guaranteed-damping}
\end{equation}
We refer to this production–rate architecture, together with the input and output transformations described above, as the StiffNet. These transformations allow moderate network outputs to represent coefficients spanning many orders of magnitude. In particular, $\beta_\theta$ parameterizes the logarithm of the rate magnitude relative to $\rho$, connecting the architecture to the log rate coordinate used in our scalar analysis. The signed rate variant uses $R_\theta(u) = \rho\odot \sinh(\gamma_\theta(\phi(u)))$, allowing either damping or amplification. Output bounds and details of the two variants are given in Appendices \ref{app:complete-param}-\ref{app:signed-guaranteed}. 

Lastly, observe that the rate term contributes directly to the local linearization because
\[
J_{f_\theta}(u)
=
J_{P_\theta}(u)
+
\operatorname{diag}\bigl(R_\theta(u)\bigr)
+
\operatorname{diag}(u)J_{R_\theta}(u).
\]
The rate term therefore provides an explicit mechanism for large
local decay rates. The Jacobian spectrum, however, depends on all three terms, so a negative state proportional rate alone does not guarantee stability of the learned dynamics.

\subsection{Training}
\label{sec:training}

\subsubsection{Derivative-matching warm start}
\label{sec:derivative-matching}
Derivative matching provides an initial estimate of $\theta$ for the subsequent collocation solve \citep{Roesch21}. Using finite-difference estimates \(\widehat{\dot y}\) of the
observed derivatives, we minimize
\begin{equation}
\begin{aligned}
L_D(\theta)
&=
\frac{1}{|\Omega|}
\sum_{(i,j)\in\Omega}
\Biggl[
\operatorname{asinh}\!\left(
    \frac{f_\theta(t_i,y_i)_j}{\kappa_j}
\right)
\\
&\qquad-
\operatorname{asinh}\!\left(
    \frac{\widehat{\dot{y}}_{i,j}}{\kappa_j}
\right)
\Biggr]^2.
\end{aligned}
\label{eq:derivative_match_loss}
\end{equation}
Here, $\Omega$ indexes the derivative targets retained after filtering. The loss compares the vector-field with estimated slopes at the observed states, so its parameter dependence does not pass through a predicted trajectory. We apply the same scaled \(\operatorname{asinh}\)
transformation to both predictions and targets which makes the comparison approximately linear near zero and logarithmic at large magnitudes. The scalar analysis below examines how this transformation interacts with the log rate parameterization to retain a restoring gradient for overestimated rates. The finite-difference estimator and target-filtering rule are
given in Appendix~\ref{app:deriv-matching}.

\subsubsection{Radau IIA collocation}
\label{sec:collocation}

Collocation represents the trajectory on a finite
mesh and enforces the ODE through algebraic residuals at selected
points within each mesh interval. We use a two stage Radau IIA transcription on a mesh containing all observation times. With $D = \operatorname{diag}(y_\mathrm{scale})$, we jointly optimize the normalized mesh states $\widehat U_i = D^{-1}U_i$, normalized stage increments $\widehat K_{i \ell}$, and network parameters $\theta$. On an interval of width $h_i$, the stage increments are required to agree with $h_i D^{-1}f_\theta(t_{i \ell}, V_{i\ell})$, where $V_{i\ell}$ is the physical state at Radau stage $\ell$. The stage-state construction and residual scalings are given in Appendices \ref{app-theory:collocation} and \ref{app:collocation-init}, respectively. 

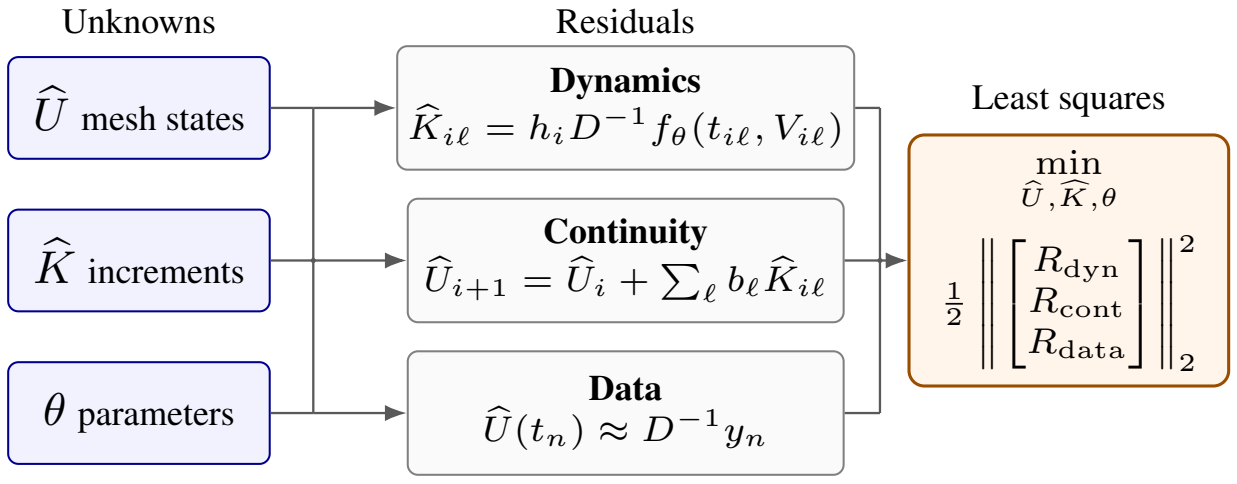
\begin{figure}[!ht]
\centering
\resizebox{0.98\linewidth}{!}{%
\begin{tikzpicture}[
    font=\footnotesize,
    >={Latex[length=1.5mm]},
    flow/.style={
        ->,
        line width=0.45pt,
        draw=black!65
    },
    bus/.style={
        line width=0.45pt,
        draw=black!65
    },
    header/.style={
        font=\scriptsize,
        text=black
    },
    var/.style={
        draw=blue!55!black,
        fill=blue!5,
        rounded corners=2pt,
        minimum width=18mm,
        minimum height=7mm,
        align=center,
        inner sep=2pt
    },
    res/.style={
        draw=black!50,
        fill=black!2,
        rounded corners=2pt,
        minimum width=30mm,
        minimum height=8.5mm,
        align=center,
        inner sep=2pt,
        font=\scriptsize
    },
    obj/.style={
        draw=orange!60!black,
        fill=orange!8,
        rounded corners=3pt,
        minimum width=22mm,
        minimum height=16mm,
        align=center,
        inner sep=3pt,
        line width=0.6pt,
        font=\scriptsize
    }
]

\node[header] at (0,1.65)    {Unknowns};
\node[header] at (3.35,1.65) {Residuals};
\node[header] at (6.4,1.1)   {Least squares};

\node[var] (U) at (0,1.05)
    {$\widehat U$ {\scriptsize mesh states}};
\node[var] (K) at (0,0.0)
    {$\widehat K$ {\scriptsize increments}};
\node[var] (theta) at (0,-1.05)
    {$\theta$ {\scriptsize parameters}};

\node[res] (dyn) at (3.35,1.05)
{
    \textbf{Dynamics}\\
    $\widehat K_{i\ell}=h_iD^{-1}f_\theta(t_{i\ell},V_{i\ell})$
};

\node[res] (cont) at (3.35,0.0)
{
    \textbf{Continuity}\\
    $\widehat U_{i+1}=\widehat U_i+\sum_\ell b_\ell\widehat K_{i\ell}$
};

\node[res] (data) at (3.35,-1.05)
{
    \textbf{Data}\\
    $\widehat U(t_n)\approx D^{-1}y_n$
};

\node[obj] (solve) at (6.4,0.0)
{
    $\displaystyle\min_{\widehat U,\widehat K,\theta}$\\[1mm]
    $\tfrac12\left\|
    \begin{bmatrix}
        R_{\mathrm{dyn}}\\
        R_{\mathrm{cont}}\\
        R_{\mathrm{data}}
    \end{bmatrix}
    \right\|_2^2$
};

\draw[bus] (U.east)     -- (1.2,1.05);
\draw[bus] (K.east)     -- (1.2,0.0);
\draw[bus] (theta.east) -- (1.2,-1.05);
\draw[bus] (1.2,-1.05) -- (1.2,1.05);

\draw[flow] (1.2,1.05)  -- (dyn.west);
\draw[flow] (1.2,0.0)   -- (cont.west);
\draw[flow] (1.2,-1.05) -- (data.west);

\fill[black!65] (1.2,0.0) circle (0.5pt);

\draw[bus] (dyn.east)  -- (5.1,1.05);
\draw[bus] (cont.east) -- (5.1,0.0);
\draw[bus] (data.east) -- (5.1,-1.05);
\draw[bus] (5.1,-1.05) -- (5.1,1.05);

\draw[flow] (5.1,0.0) -- (solve.west);

\fill[black!65] (5.1,0.0) circle (0.5pt);

\end{tikzpicture}%
}
\caption{Collocation as neural ODE training.}
\label{fig:collocation-simultaneous}
\end{figure}
Stage residuals measure the disagreements between the normalized increments and the scaled vector-field evaluations $f_\theta$. Continuity residuals connect adjacent mesh states, and data residuals anchor the trajectory to the observations. We collect these three residuals into $\mathcal R_\mathrm{coll}$ and solve
\begin{equation}
    \min_{U,K,\theta}
    \left\|
    \mathcal R_{\mathrm{coll}}(U,K,\theta)
    \right\|_2^2.
    \label{eq:collocation-objective}
\end{equation}
with Levenberg-Marquardt (LM)~\cite{levenberg1944method,marquardt1963algorithm}. We initialize the mesh states by interpolating the observations and stage increments from the changes between adjacent mesh states. Continuity is imposed by the residual, $\widehat U_{i+1}=\widehat U_i+\sum_\ell b_\ell\widehat K_{i\ell}$, where $b_\ell$ denotes the quadrature weight of stage $\ell$. Note that $t_{il}$ represents the time of stage $l$ inside interval $i$.

After each collocation solve, we check where the fitted trajectory is least consistent with the dynamics. We sum the squared stage and continuity residuals within each observation interval and add mesh points in intervals with large totals, doubling their number of subdivisions. We then repeat the solve on the finer mesh, carrying forward the network parameters and reinitializing the trajectory variables from the observations. The refinement threshold and subdivision limits are given in Appendix \ref{app:refinement}. 

To choose the final model, we compare rollouts of the learned vector-fields from all refinement rounds and retain the parameters with the lowest trajectory error on the training interval. We note that the rollout errors are used for model selection and do not enter either training objective.

\section{Analytic  Results}\label{sec:scalar-analysis}

\citet{fronk2025vanishing} use the Dahlquist test equation $\frac{d u}{dt} = -au$ to study the vanishing of parameter sensitivities as $a$ increases. To examine the implications for training, fix a true rate $a_* > 0$, which generates the observations, and a reference scale $\rho > 0$. Write the candidate rate as $a := \rho e^\beta$, with $\beta \in \R$ and define $\beta_* = \log(a_* / \rho)$. An excessively large candidate rate can produce nearly zero predictions at the observation times even when the observed states remain nonzero. Further increases in the rate then have little effect on those predictions, leaving a poorly fitting model with a small shooting gradient. Holding the observations fixed, we first examine how derivative matching retains a correction in this case. 

\begin{prop}\label{prop:deriv-match}
    For fixed states $\{y_i\}_{i=1}^m$ and exact targets $d_i = -a_* y_i$, let $L_D(\beta)$ denote the scalar version of \eqref{eq:derivative_match_loss}. Assume $\kappa > 0$ and $y_i \neq 0$, and define 
    \[
    \eta = \frac{1}{m} \sum_i \frac{d_i^2}{\kappa^2 + d_i^2}.
    \]
    For $\beta \geq \beta_*$, 
    \[
    L_D''(\beta) \ge 2\eta \qquad L_D'(\beta) \ge 2\eta(\beta-\beta_*)
    \]
\end{prop}

The transformed loss therefore retains a restoring gradient that grows at least linearly with the excess log rate. For $|d_i|\gg\kappa$, the corresponding squared residual is approximately $(\beta-\beta_*)^2$ on the overestimation half-line, so the loss measures the log-rate error directly in this regime. 

Even with fixed errors in the derivative targets, the gradient remains restoring for sufficiently large $a$ (see~\eqref{eq:app-noisy-gradient}). If each retained target has relative error at most $\varepsilon<1$, every stationary point of the resulting loss satisfies $|a-a_*|\le\varepsilon a_*$
(Proposition~\ref{prop:app-target-error}). Filtering alone does not guarantee this accuracy.

Similar to derivative matching, collocation also evaluates local dynamics, however, it has extra degrees of freedom because its trajectory variables can move. We therefore should check whether a joint step still corrects the rate when it could instead use the gradient to adjust the states. We consider one two stage Radau IIA interval of fixed width $h > 0$, with a fixed normalized initial state $u_0>0$ and exact
endpoint observation $y=u_0e^{-ha_*}$. Initialize the endpoint variable at $y$ and both normalized stage increments at $y - u_0$. The residual weights are positive and fixed, and the LM step uses fixed damping $\mu I$, with $\mu > 0$. Let $\delta \beta_C$ denote the log rate component of the initial joint collocation proposal, and let $\delta \beta_S$ denote the corresponding shooting correction using the same Radau formula, observation weight, and damping.

\begin{prop}\label{prop:Radau}
    At this initialization as $ a \to \infty$,
    \[
    \delta \beta_C \to -c \qquad \delta \beta_S = O((ha)^{-1}),
    \]
    for a constant $c \in (0, 1)$. The full joint collocation proposal also decreases the nonlinear collocation objective for all sufficiently large $a$.
\end{prop}
Taking the full initial proposal gives $a_\mathrm{new}/a = e^{\delta \beta_C} \to e^{-c} < 1$, so the rate is reduced by a fixed proportion even when the trajectory variables are free to move. 

\begin{figure}[!ht]
    \centering
    \includegraphics[width=\linewidth]
        {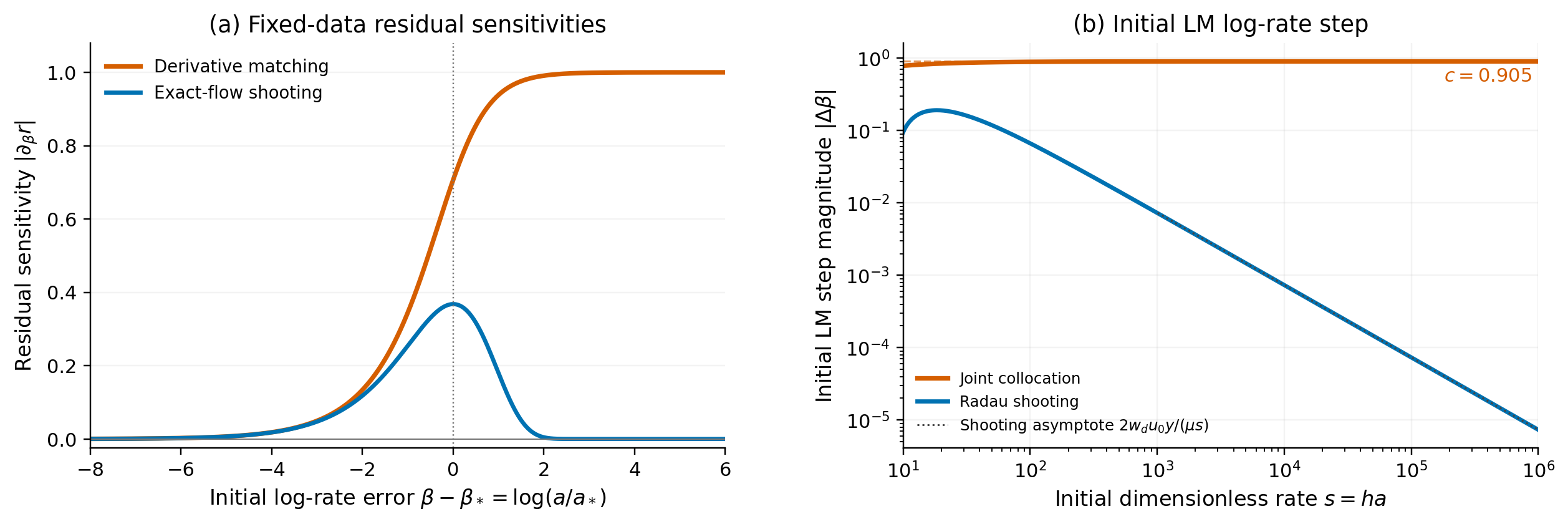}
    \caption{Scalar decay: (a) residual sensitivities;
    (b) initial LM log-rate step magnitudes.}
    \label{fig:dahlquist-corrections}
\end{figure}

Figure \ref{fig:dahlquist-corrections} illustrates the sensitivity and initial step comparisons with fixed observations.  In panel~(a), derivative matching residual sensitivity approaches one as the candidate rate grows, while exact flow shooting sensitivity vanishes. Both sensitivities vanish for severe underestimates. Panel~(b) compares initial LM step magnitudes using the same Radau IIA formula and damping.  

Note that the first step also moves the trajectory. As $a_0\to\infty$, the normalized state at the last Radau stage tends to $cy<y$. The rate $a_1$ can still be arbitrarily large, yet we can no longer apply Proposition~\ref{prop:Radau} directly.

From the same initialization, recompute each joint LM step with damping $\mu_n I$ and take it in full without resetting the trajectory. Let $a_n$ be the rate after $n$ steps and $a_{\mathrm{fit}}$ the unique positive rate for which one Radau step from $u_0$ gives $y$. We measure distance in the normalized stage increments, endpoint and log rate.

\begin{prop}\label{prop:scalar-convergence}
There exist $\bar\mu,C>0$ such that for every $a_0\ge a_{\mathrm{fit}}$ and every damping sequence $0\le\mu_n\le\bar\mu$, the joint iterates converge to the discrete fit. Moreover, for $0<\delta\le1$, the number of steps needed to reach and stay within distance $\delta$ of the fit is at most
\[
    \log(a_0/a_{\mathrm{fit}})+2\log_2(1/\delta)+C.
\]
\end{prop}

Since $a_{\mathrm{fit}}<a_*$, this covers every overestimate of the true rate. For example, multiplying $a_0$ by $1000$ adds fewer than seven steps to the bound (Corollary~\ref{cor:radau-iterations}).

The error in the physical rate satisfies
\[
    |a_n-a_*|\le
    \underbrace{|a_n-a_{\mathrm{fit}}|}_{\text{optimization error}}
    +\underbrace{|a_{\mathrm{fit}}-a_*|}_{\text{discretization error}}.
\]
At fixed $h$, Proposition~\ref{prop:scalar-convergence} establishes that the first term tends to zero. The second remains even at an exact fit and equals $a_*^4h^3/72+O(h^4)$ as $h\to0$ with $a_*$ fixed (see~\eqref{eq:app-radau-discretization-error}).

The following example illustrates a separate identification limit. Consider the production rate family
\[
x' = -x, \qquad y' = (a-1)x -ay,
\]
with $a > 1$. From $(x(0), y(0)) = (1,1)$, every member produces the same trajectory $x(t) = y(t) = e^{-t}$, with identical derivatives for every $a$, yet has Jacobian eigenvalues $-1$ and $-a$. Thus, the fast transverse rate is undetermined by these observations, so improving the optimization cannot resolve the ambiguity. Even exact trajectory and derivative fits, therefore, provide no general guarantee of spectral recovery (cf. Appendix \ref{app:theory-identification}). 
\section{Numerical Experiments}\label{sec:results}

Section~\ref{sec:scalar-analysis} shows how collocation can correct an overestimated rate as shooting loses sensitivity. We now examine how the choice of parameterization and training procedure affects trajectory fitting, extrapolation
and recovery of the local dynamics.

We consider six autonomous stiff benchmarks \citep{Hairer96}: the Van der Pol oscillator (VDPOL) \citep{pol1926lxxxviii}, the air pollution model (POLLU) \citep{verwer1994gaussseidel}, Robertson's reaction system (ROBER) \citep{robertson1966}, the Oregonator (OREGO) \citep{field1974oscillations}, the high irradiance response (HIRES) \citep{schfer1975approach}, and the Davis--Skodje system \citep{davis1999geometric}. The abbreviations VDPOL, ROBER, OREGO and HIRES follow \citet{Hairer96}, which also fixes the initial conditions and integration intervals used throughout; full definitions are given in Appendix \ref{app:problems}.

Each benchmark possesses complementary manifestations of stiffness (see Appendix \ref{app:stiffness}). ROBER tests widely separated time scales, while VDPOL and OREGO exhibit oscillations with rapid transitions. HIRES and POLLU test coupled reaction systems with up to 20 state variables. Davis--Skodje has a fast decay rate controlled by $1/\varepsilon$. We sample VDPOL and OREGO at adaptive solver steps and use logarithmically spaced observations for the other four problems (Appendix~\ref{app:sampling}).

We compare the StiffNet with a plain MLP baseline and the GELU-based scaled model described in \cite{Kim21}. We will refer to the latter as Kim21. For each benchmark, all three architectures have a similar number of trainable network parameters. Network dimensions and parameter counts are given in Appendix \ref{app:params}. 

To train the Neural ODEs we use combinations of three different methods denoted by $D$ for derivative matching, $C$ for the simultaneous Radau IIA collocation, and $S$ for single shooting. The sequential combinations D$\to$C and D$\to$S use derivative matching to initialize the second training stage. We report a set of metrics and interpret them in Appendix \ref{app:metrics}.

\subsection{Results}

We first examine whether improvements in trajectory fitting carry over to extrapolation. Holding the architecture fixed to StiffNet, Table~\ref{tab:training-ablation} reports the training and extrapolation errors of the run with the lowest training error for each procedure, alongside the corresponding medians across runs. No shooting run finished on POLLU within the eight hour time limit. D$\to$C gives lower minimum training error on all five remaining problems and lower median training error on four, with HIRES the exception. On five of six problems, its minimum training error is more than three orders of magnitude below that of predicting zero.

\begin{table}[!htbp]
\centering
\caption{StiffNet with D$\to$S and D$\to$C: trajectory errors on the training and extrapolation intervals over 50 seeds. Best: the run with the lowest training error, evaluated on both intervals. $u\equiv0$: error of predicting zero. \textbf{Bold}: lower of the two methods and below $u\equiv0$. `--': no run finished. See \ref{app:metrics} for metrics.}\label{tab:training-ablation}
\setlength{\tabcolsep}{3pt}
\resizebox{\columnwidth}{!}{%
\begin{tabular}{ll|ccc|ccc}
\toprule
 & & \multicolumn{3}{c|}{\textbf{Train}} & \multicolumn{3}{c}{\textbf{Extrapolation}} \\
\textbf{Problem} & & D$\to$S & D$\to$C & $u\equiv0$ & D$\to$S & D$\to$C & $u\equiv0$ \\
\midrule
\multirow{2}{*}{POLLU}  & Best   & --       & \textbf{3.434e-8} & \multirow{2}{*}{9.953e-1} & --       & \textbf{1.959e-2} & \multirow{2}{*}{9.956e-1} \\
                        & Median & --       & \textbf{6.241e-6} &                           & --       & \textbf{1.440e-2} & \\
\midrule
\multirow{2}{*}{ROBER}  & Best   & 1.000e-6 & \textbf{1.646e-8} & \multirow{2}{*}{9.961e-1} & 1.129e+0 & \textbf{7.718e-1} & \multirow{2}{*}{9.349e-1} \\
                        & Median & 2.179e-6 & \textbf{4.819e-8} &                           & 1.046e+1 & 9.999e-1          & \\
\midrule
\multirow{2}{*}{OREGO}  & Best   & 1.877e-1 & \textbf{1.907e-4} & \multirow{2}{*}{9.947e-1} & \textbf{9.156e-1} & 1.033e+0 & \multirow{2}{*}{9.868e-1} \\
                        & Median & 5.232e-1 & \textbf{4.592e-2} &                           & \textbf{9.691e-1} & 1.181e+0 & \\
\midrule
\multirow{2}{*}{VDPOL}  & Best   & 8.741e-1 & \textbf{3.514e-1} & \multirow{2}{*}{9.937e-1} & 5.791e-1 & \textbf{1.975e-3} & \multirow{2}{*}{5.120e-1} \\
                        & Median & 1.135e+0 & \textbf{5.476e-1} &                           & 1.191e+0 & \textbf{4.155e-1} & \\
\midrule
\multirow{2}{*}{HIRES}  & Best   & 1.948e-5 & \textbf{6.125e-7} & \multirow{2}{*}{9.959e-1} & 1.181e+5 & 3.433e+5 & \multirow{2}{*}{5.522e-1} \\
                        & Median & \textbf{8.773e-5} & 4.663e-3 &                           & 3.678e+3 & 1.794e+4 & \\
\midrule
\multirow{2}{*}{Davis--Skodje} & Best   & 7.252e-9 & \textbf{3.137e-13} & \multirow{2}{*}{9.970e-1} & 3.354e-7 & 2.895e-9 & \multirow{2}{*}{1.901e-9} \\
                               & Median & 8.442e-8 & \textbf{1.286e-11} &                           & 2.394e-3 & 7.843e-8 & \\
\bottomrule
\end{tabular}}
\end{table}
Collocation also gives lower extrapolation error on ROBER, VDPOL and Davis--Skodje, both for the runs selected by training error and at the median. Shooting gives lower errors by both measures on OREGO and HIRES. On VDPOL, collocation reduces the minimum training error by a factor of $2.5$ and the corresponding extrapolation error by a factor of $293$. On OREGO, training error falls nearly a thousandfold, yet extrapolation error rises from $0.916$ to $1.033$.
\begin{table*}[t]
\centering
\small
\caption{\textbf{Median} extrapolation errors (50 starts per
configuration). Traj., Spec.\ and VF denote trajectory,
spectral and vector-field errors
(Appendix~\ref{app:metrics}). Bold marks row minima below
the zero baseline. A dash means no run finished within
eight hours.}
\label{tab:main-results}

\setlength{\tabcolsep}{8pt}

\resizebox{\textwidth}{!}{%
\begin{tabular}{ll|ccc|ccc|c}
\toprule
& & \multicolumn{3}{c|}{$\mathbf{D\to S}$}
  & \multicolumn{3}{c|}{$\mathbf{D\to C}$} & \\
\textbf{Problem}
& \textbf{Metric}
& \textbf{MLP}
& \textbf{Kim21}
& \textbf{StiffNet}
& \textbf{MLP}
& \textbf{Kim21}
& \textbf{StiffNet}
& $u\equiv0$ \\
\midrule

VDPOL & Traj.
& 1.870e+02 & 8.944e-01 & 1.191e+00
& 1.413e+02 & 9.531e-01 & \textbf{4.155e-01}
& 5.120e-01 \\

& Spec.
& 2.557e-01 & 4.928e-01 & 1.311e-01
& 2.555e-01 & 3.880e-01 & \textbf{4.390e-02}
& 7.768e-01 \\

& VF
& 6.733e-04 & 1.585e-01 & 6.895e-04
& 3.720e-04 & 9.642e-04 & \textbf{4.549e-05}
& 1.323e-02 \\

\midrule

POLLU & Traj.
& -- & -- & --
& 7.821e+36 & 1.257e+02 & \textbf{1.440e-02}
& 9.956e-01 \\

& Spec.
& -- & -- & --
& 4.743e+04 & 9.936e-01 & 2.826e+01
& 9.936e-01 \\

& VF
& -- & -- & --
& 1.362e+06 & 4.282e-01 & \textbf{1.572e-01}
& 5.019e-01 \\

\midrule

ROBER & Traj.
& 3.408e+03 & 4.931e+20 & 1.046e+01
& 1.183e+11 & 2.078e+21 & 9.999e-01
& 9.349e-01 \\

& Spec.
& 1.339e+05 & 5.403e-01 & 4.979e+01
& 1.220e+05 & 5.403e-01 & 6.865e+01
& 5.403e-01 \\

& VF
& 3.649e+07 & 1.507e+02 & 6.742e-01
& 6.940e+05 & 3.963e+01 & 4.202e-01
& 5.306e-02 \\

\midrule

OREGO & Traj.
& 9.867e-01 & 9.851e-01 & \textbf{9.691e-01}
& 1.478e+02 & 5.414e+00 & 1.181e+00
& 9.868e-01 \\

& Spec.
& 3.521e+00 & 1.527e+01 & 1.083e+00
& 2.952e+00 & 5.548e+00 & \textbf{8.753e-01}
& 9.583e-01 \\

& VF
& 5.729e-01 & 5.266e+02 & 2.789e+00
& 5.521e-01 & 4.217e-01 & \textbf{4.730e-06}
& 7.513e-01 \\

\midrule

HIRES & Traj.
& 7.834e+03 & 2.033e+04 & 3.678e+03
& 4.678e+07 & 1.827e+05 & 1.794e+04
& 5.522e-01 \\

& Spec.
& \textbf{4.455e-01} & 9.843e-01 & 8.071e-01
& 7.246e-01 & 9.854e-01 & 7.974e-01
& 9.920e-01 \\

& VF
& 1.703e+04 & 1.225e+01 & 1.479e+01
& 1.592e+01 & 1.062e+01 & 9.383e+00
& 1.001e-01 \\

\midrule

Davis--Skodje & Traj.
& 1.672e-01 & 1.107e+00 & 2.394e-03
& 4.399e-06 & 2.150e-04 & 7.843e-08
& 1.901e-09 \\

& Spec.
& 2.623e+00 & 9.551e-01 & 4.914e-01
& 4.517e+00 & 9.540e-01 & \textbf{4.703e-01}
& 9.980e-01 \\

& VF
& 9.197e-01 & 6.560e-05 & 1.245e-05
& 1.196e-04 & 7.571e-08 & 8.791e-09
& 1.521e-09 \\

\bottomrule
\end{tabular}%
}
\end{table*}
\begin{figure}[t]
    \centering
    \includegraphics[width=\linewidth]
        {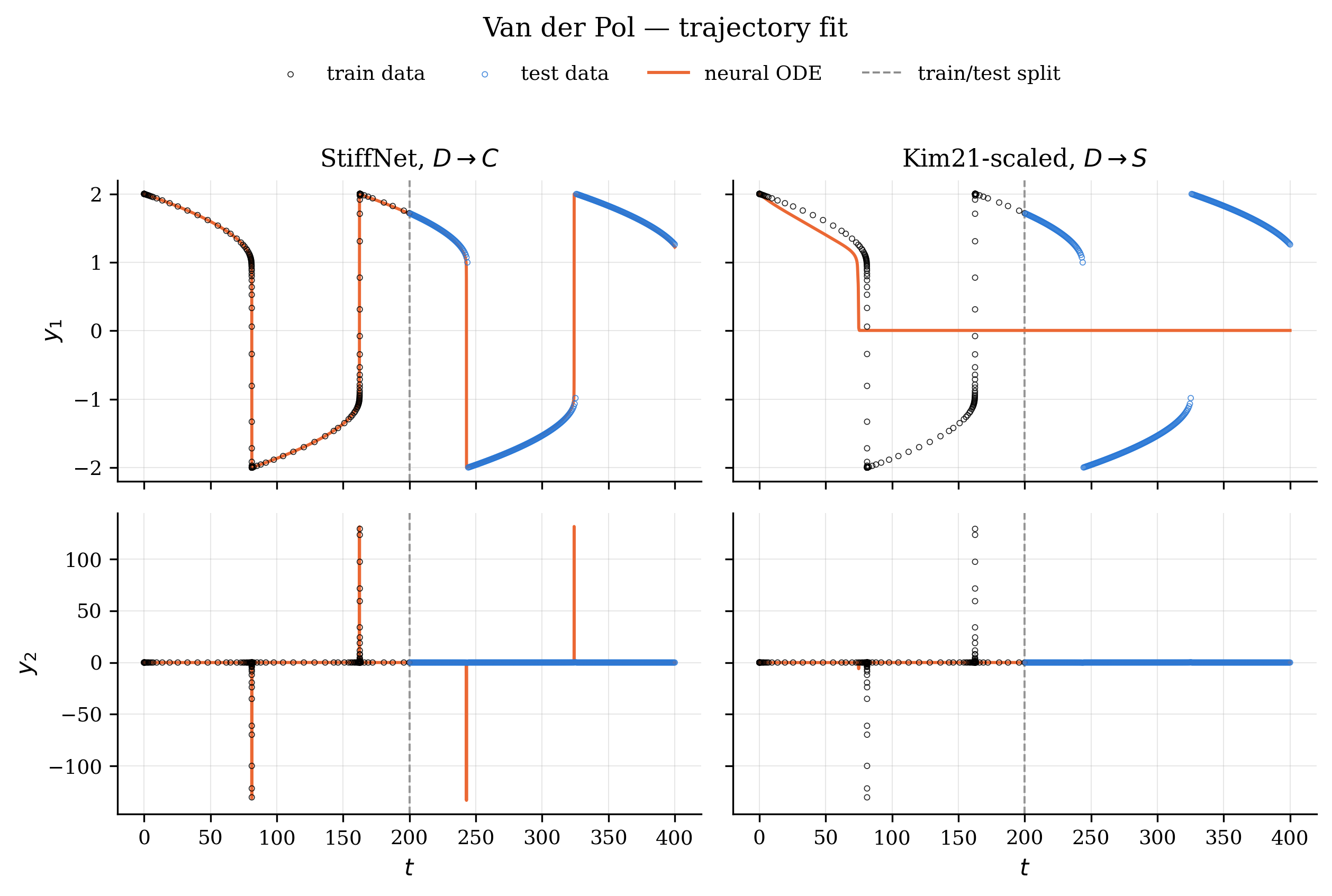}
    \caption{Van der Pol ($\mu = 100$) trajectory fits for
    StiffNet trained with derivative matching + collocation
    along with Kim21-scaled trained with derivative matching
    + shooting.}
    \label{fig:vdp-stiffnet-fits}
\end{figure}

{\clubpenalties 3 10000 10000 0\relax We next examine how trajectory reconstruction relates to recovery of the local dynamics. Figure \ref{fig:vdp-stiffnet-fits} shows a Van der Pol example in which the StiffNet trained with D$\to$C closely follows the observed \textit{and} extrapolated trajectory, while visible errors remain in the Jacobian eigenvalue magnitudes (see figure \ref{fig:vdp-stiffnet-fits-spectral} of Appendix \ref{app:additional-results}). A close trajectory fit therefore does not necessitate an equally accurate recovery of the local linearization. In the Kim21 D$\to$S example (Figure \ref{fig:vdp-stiffnet-fits}), the predicted trajectory approaches a nearly constant state after the first transition and fails to reproduce both subsequent training and extrapolation oscillations. \par}

\begin{table*}[t]
\centering
\small
\caption{\textbf{Minimum} extrapolation errors for the runs in Table~\ref{tab:main-results}. We minimize each metric independently, so the three minima may come from different runs. Bold marks row minima below the zero baseline. A dash means no run finished within eight hours.}
\label{tab:main-results-min}

\setlength{\tabcolsep}{8pt}

\resizebox{\textwidth}{!}{%
\begin{tabular}{ll|ccc|ccc|c}
\toprule
& & \multicolumn{3}{c|}{$\mathbf{D\to S}$}
  & \multicolumn{3}{c|}{$\mathbf{D\to C}$} & \\
\textbf{Problem}
& \textbf{Metric}
& \textbf{MLP}
& \textbf{Kim21}
& \textbf{StiffNet}
& \textbf{MLP}
& \textbf{Kim21}
& \textbf{StiffNet}
& $u\equiv0$ \\
\midrule

VDPOL & Traj.
& 5.587e-01 & 1.354e-01 & 1.064e-01
& 5.120e-01 & 1.354e-01 & \textbf{1.137e-03}
& 5.120e-01 \\

& Spec.
& 9.285e-02 & 1.129e-01 & 3.047e-02
& 1.031e-01 & 1.129e-01 & \textbf{4.804e-03}
& 7.768e-01 \\

& VF
& 7.495e-05 & 8.951e-05 & 7.603e-05
& 4.116e-05 & 8.645e-05 & \textbf{5.785e-06}
& 1.323e-02 \\

\midrule

POLLU & Traj.
& -- & -- & --
& 2.620e+25 & 5.262e+00 & \textbf{1.791e-04}
& 9.956e-01 \\

& Spec.
& -- & -- & --
& \textbf{9.934e-01} & 9.936e-01 & 1.948e+00
& 9.936e-01 \\

& VF
& -- & -- & --
& 2.728e+03 & 2.885e-02 & \textbf{1.663e-03}
& 5.019e-01 \\

\midrule

ROBER & Traj.
& 1.229e+00 & 3.391e+17 & 1.334e-01
& 1.429e+01 & 1.549e+17 & \textbf{3.828e-02}
& 9.349e-01 \\

& Spec.
& 1.510e+02 & 5.313e-01 & 5.582e-01
& 9.139e+02 & 5.269e-01 & \textbf{5.179e-01}
& 5.403e-01 \\

& VF
& 6.592e+05 & 6.538e-01 & 6.251e-02
& 6.686e+02 & 6.357e-02 & \textbf{1.570e-02}
& 5.306e-02 \\

\midrule

OREGO & Traj.
& 8.724e-01 & 8.574e-01 & 8.857e-01
& 9.126e-01 & 9.265e-01 & \textbf{1.921e-01}
& 9.868e-01 \\

& Spec.
& 9.609e-01 & 1.144e+00 & 8.427e-01
& 9.490e-01 & 9.546e-01 & \textbf{7.073e-01}
& 9.583e-01 \\

& VF
& 5.341e-01 & 4.494e-01 & 2.602e-04
& 5.045e-01 & 4.123e-02 & \textbf{2.209e-07}
& 7.513e-01 \\

\midrule

HIRES & Traj.
& 1.153e+02 & 4.129e+03 & 4.449e+01
& 8.985e+02 & 4.326e+03 & 1.986e+02
& 5.522e-01 \\

& Spec.
& \textbf{3.240e-01} & 9.354e-01 & 6.039e-01
& 5.308e-01 & 9.312e-01 & 5.388e-01
& 9.920e-01 \\

& VF
& 8.520e+02 & 1.974e+00 & 1.604e+00
& 3.158e+00 & 1.473e+00 & 2.569e-01
& 1.001e-01 \\

\midrule

Davis--Skodje & Traj.
& 4.293e-03 & 8.700e-04 & 9.831e-08
& 1.455e-08 & 2.534e-09 & \textbf{2.098e-10}
& 1.901e-09 \\

& Spec.
& 4.582e-02 & 2.876e-01 & 4.035e-01
& \textbf{1.431e-02} & 4.160e-01 & 3.862e-02
& 9.980e-01 \\

& VF
& 5.995e-03 & 2.344e-06 & 1.884e-08
& 8.676e-08 & 2.037e-11 & \textbf{2.619e-12}
& 1.521e-09 \\

\bottomrule
\end{tabular}%
}
\end{table*}

Among the neural models, StiffNet achieves the lowest median and minimum trajectory errors in extrapolation on each benchmark, though the better procedure varies (Tables~\ref{tab:main-results} and~\ref{tab:main-results-min}). With D$\to$C, at least one run beats the zero predictor on five of six problems. The run selected by training error beats zero on three (POLLU, ROBER and VDPOL), and the median beats zero on two (POLLU and VDPOL). No run beats zero on HIRES.

\begin{figure}[!ht]
    \centering
    \includegraphics[width=0.48\linewidth]
        {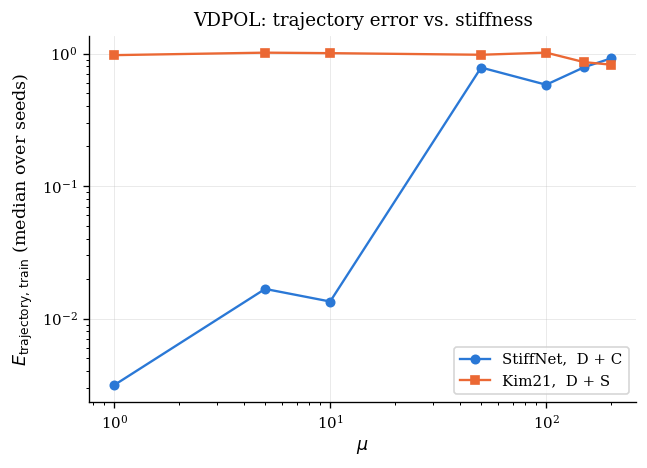}%
    \hfill
    \includegraphics[width=0.48\linewidth]
        {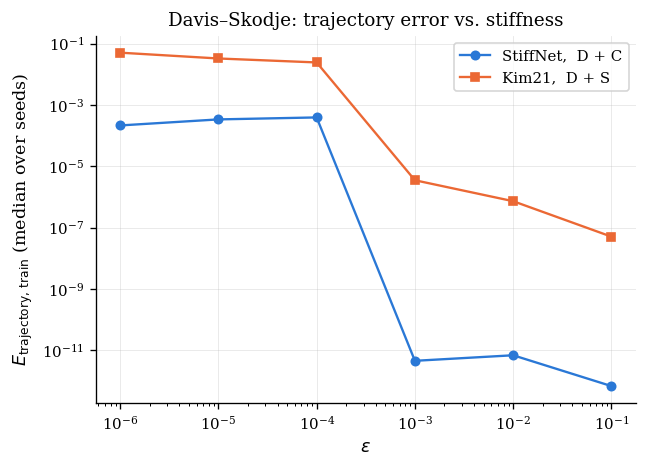}
    \caption{Trajectory error as stiffness varies for VDPOL
    (left) and Davis--Skodje (right). Stiffness increases
    with $\mu$ and with $1/\varepsilon$.}
    \label{fig:stiffness-sweeps}
\end{figure}

Figure~\ref{fig:stiffness-sweeps} examines median training error as stiffness varies. StiffNet with D$\to$C achieves lower error than Kim21 with D$\to$S throughout the Davis--Skodje sweep. On VDPOL, its advantage narrows and reverses at the largest $\mu$ tested.

\begin{table}[!htb]
\centering
\caption{Architecture--training ablation: number of the 50 seeds whose extrapolation trajectory error is below that of predicting zero. \textbf{Bold}: best in row. `--': no run finished.}\label{tab:ablation}
\setlength{\tabcolsep}{4pt}
\resizebox{\columnwidth}{!}{%
\begin{tabular}{l|ccc|ccc}
\toprule
 & \multicolumn{3}{c|}{\textbf{D$\to$S}} & \multicolumn{3}{c}{\textbf{D$\to$C}} \\
\textbf{Problem} & MLP & Kim21 & StiffNet & MLP & Kim21 & StiffNet \\
\midrule
VDPOL         & 0  & 1  & 5           & 0 & 1  & \textbf{26} \\
POLLU         & -- & -- & --          & 0 & 0  & \textbf{36} \\
ROBER         & 0  & 0  & 9           & 0 & 0  & \textbf{19} \\
OREGO         & 19 & 12 & \textbf{25} & 4 & 12 & 11 \\
HIRES         & 0  & 0  & 0           & 0 & 0  & 0  \\
Davis--Skodje & 0  & 0  & 0           & 0 & 0  & \textbf{5} \\
\bottomrule
\end{tabular}}
\end{table}

Table~\ref{tab:ablation} examines the effects of architecture and training procedure on extrapolation reliability. StiffNet with D$\to$C achieves the highest success rate on four of six problems. Across the five problems where both procedures finished, StiffNet succeeds in 61 of 250 runs with collocation and 39 of 250 with shooting. With collocation, Kim21 and the MLP succeed in 13 and 4 of 250 runs, respectively. On POLLU, 36 of 50 StiffNet collocation runs succeed.

StiffNet with D$\to$C also achieves the lowest median and minimum vector-field errors among the neural models on all six problems (Tables~\ref{tab:main-results} and~\ref{tab:main-results-min}). Spectral recovery is less consistent. On POLLU, its median trajectory error is $0.0144$ compared with $0.996$ for predicting zero, yet even its lowest spectral error exceeds that of the zero vector field ($1.948$ versus $0.994$).

{\interlinepenalty=10000
Additional trajectory plots are collected in Appendix \ref{app:problems}. Additional reliability and timing results are collected in Appendix \ref{app:additional-results}.
\par} 

\subsection{Fast rate correction}
\label{subsec:fast-rate-correction}

We examine whether derivative matching leaves fast rates overestimated, as in Section~\ref{sec:scalar-analysis}, and whether subsequent training corrects them. Table~\ref{tab:over-approx-under} classifies each run by the median of $\log_{10}(\widehat a/a)$ over visible training points, where $\widehat a$ and $a$ denote the learned and true fast-rate magnitudes, respectively (Appendix~\ref{app:fast-rate-training}).

\begin{table}[!t]
\centering
\caption{Run counts classified by log rate error over
visible points: over / $\approx 0$ / under.
The $\approx 0$ tolerance corresponds to rates within
a multiplicative factor of $10^{0.05} \approx 1.122$.}
\label{tab:over-approx-under}

\footnotesize
\renewcommand{\arraystretch}{1.05}
\setlength{\tabcolsep}{2pt}

\resizebox{0.98\linewidth}{!}{%
\begin{tabular}{@{}llccc@{}}
\toprule
model & problem
& D (warm start)
& D$\to$S
& D$\to$C \\
& & \multicolumn{3}{c}{over / $\approx 0$ / under} \\
\midrule

StiffNet & ROBER
& 49 / 1 / 0 & 49 / 1 / 0 & 17 / 30 / 3 \\
& VDPOL
& 44 / 6 / 0 & 36 / 7 / 0 & 6 / 43 / 1 \\
& Davis--Skodje
& 0 / 50 / 0 & 0 / 50 / 0 & 0 / 50 / 0 \\
& OREGO
& 50 / 0 / 0 & 10 / 3 / 26 & 11 / 39 / 0 \\
& HIRES
& 48 / 1 / 1 & 43 / 3 / 1 & 49 / 1 / 0 \\
& POLLU
& 10 / 26 / 14 & -- & 12 / 18 / 20 \\

\midrule

Kim21 & ROBER
& 0 / 0 / 50 & 0 / 0 / 50 & 10 / 0 / 40 \\
& VDPOL
& 18 / 31 / 1 & 26 / 19 / 4 & 15 / 33 / 2 \\
& Davis--Skodje
& 0 / 46 / 4 & 0 / 49 / 1 & 0 / 49 / 1 \\
& OREGO
& 6 / 6 / 38 & 11 / 2 / 22 & 7 / 5 / 38 \\
& HIRES
& 2 / 0 / 48 & 0 / 0 / 47 & 0 / 0 / 50 \\
& POLLU
& 0 / 0 / 50 & -- & 0 / 0 / 50 \\

\midrule

MLP & ROBER
& 0 / 0 / 50 & 0 / 0 / 50 & 28 / 1 / 21 \\
& VDPOL
& 0 / 0 / 50 & 0 / 0 / 40 & 0 / 0 / 50 \\
& Davis--Skodje
& 0 / 0 / 50 & 0 / 0 / 50 & 0 / 46 / 4 \\
& OREGO
& 0 / 0 / 50 & 0 / 0 / 38 & 0 / 0 / 50 \\
& HIRES
& 0 / 0 / 50 & 0 / 0 / 50 & 0 / 0 / 50 \\
& POLLU
& 0 / 0 / 50 & -- & 0 / 0 / 50 \\

\bottomrule
\end{tabular}%
}
\end{table}

For the StiffNet on ROBER, 49/50 runs are overestimated after both derivative matching and shooting, whereas 30/50 fall within tolerance after collocation. At visible points overestimated after derivative matching, collocation moves the estimate closer to the true rate at $88\%$ of points, compared with $45\%$ for shooting.

Collocation also improves the within tolerance counts of VDPOL and OREGO, but not HIRES or POLLU.

Observe that the starting regimes depend on the architecture. Indeed, every reported MLP warm start underestimates the rate, and Kim21 underestimates the majority of attempts after derivative matching.
\section{Discussion}\label{sec:discussion}

Does correcting an overestimated fast rate require a fundamentally new training method? For the Dahlquist equation, established methods suffice. Indeed, with exact targets, transformed derivative matching retains a restoring gradient. Even as shooting loses sensitivity \citep{fronk2025vanishing}, joint collocation retains a nonvanishing initial log-rate correction using the same Radau formula. On one interval, full joint steps from an interpolated trajectory converge to the discrete fit from every overestimate under sufficiently small damping (Proposition~\ref{prop:scalar-convergence}).

StiffNet often overestimates fast rates after derivative matching (Table~\ref{tab:over-approx-under}). On all five problems where both procedures finish, subsequent collocation yields lower minimum training error than shooting and takes less time on average (Table~\ref{tab:training-ablation} and Appendix~\ref{app:reliability-of-training}). Median extrapolation error improves on three of these five problems.

A harder problem is recognizing which fits will extrapolate. On OREGO, one StiffNet collocation run achieves an extrapolation error of $0.192$. The run with the lowest training error gives $1.033$, compared with $0.987$ for predicting zero (Tables~\ref{tab:training-ablation} and~\ref{tab:main-results-min}).

\paragraph{Limitations.}
Whether Proposition~\ref{prop:scalar-convergence} extends to neural vector fields with adaptive mesh refinement remains open. Our benchmark experiments pair collocation with LM and shooting with Adam, so we cannot separate the effects of the training objective and the optimizer. As the mesh is refined, the cost of dense linear solves may also limit the scalability of collocation (Appendix~\ref{app:collocation-complexity}).

Even perfect extrapolation along one trajectory can leave the decay rate of transverse perturbations undetermined (Appendix~\ref{app:theory-identification}). On ROBER, exposing the initial fast transient improves later estimates of the fast rate (Appendix~\ref{app:additional-results}). Our derivative filter can discard targets near precisely these rapid transitions. Therefore recovering fast modes may require more reliable derivative estimates during transients or additional trajectories that excite those modes.

\section*{AI Use Statement}
We used ChatGPT Astra to help formulate the Radau IIA convergence result, and  derive the iteration bound
(Appendix~\ref{app-theory:collocation}). Otherwise, use of Generative AI tools was limited to assisting with checking and polishing this document, producing \LaTeX-code for figures and tables, as well as with code development. The authors take responsibility for the content of the paper.

\section*{Impact Statement}
This paper presents work whose goal is to advance the field of machine learning. There are many potential societal consequences of our work, none of which we feel must be specifically highlighted here.

\bibliography{references}
\bibliographystyle{icml2027}

\newpage
\appendix
\onecolumn
\section*{Reproducibility Statement}

Supporting code for the numerical experiments is available at \url{https://anonymous.4open.science/r/StiffNet-1C66/}
\section{Analysis of Training}\label{app:theory}

When a candidate decay rate is severely overestimated, shooting-based training stalls. Indeed, one finds that the predicted transient vanishes before the observation times, leaving a persistent fitting error alongside a vanishing parameter sensitivity. This appendix formalizes the scalar analysis of Section~\ref{sec:scalar-analysis} and establishes how derivative matching and simultaneous Radau collocation retain restoring updates in this regime.

In Appendix~\ref{app:theory-shooting}, we connect the exact shooting gradient to the numerical stability-function analysis of \citet{fronk2025vanishing}. Appendix~\ref{app:theory-derivative} proves the strong-convexity and restoring-gradient bounds for transformed derivative matching and quantifies their robustness to finite-difference target error. Appendix~\ref{app-theory:collocation} analyzes simultaneous Radau IIA collocation, establishing first a nonvanishing initial log-rate correction for any fixed damping—in contrast to the vanishing shooting step—and then multi-step convergence, iteration complexity, and discretization bias under small damping. Finally, Appendix~\ref{app:theory-identification} separates optimization from identifiability via a two-dimensional counterexample, and Appendix~\ref{app:collocation-complexity} summarizes the per-iteration cost of collocation.

\subsection{The Fixed-Data Sensitivity Problem}\label{app:theory-shooting}

Following \citet{fronk2025vanishing}, consider the scalar test equation
\[
    u'=-au,\qquad a=\rho e^\beta,\qquad \rho>0.
\]
Distinguish\footnote{Increasing the candidate rate changes the model being evaluated while increasing the true rate changes the underlying estimation problem.} the candidate rate $a$ from a fixed true rate $a_* > 0$. Assume exact observations $y_i = u_0e^{-a_*t_i}$ at fixed times $t_i > 0$, with $u_0 \neq 0$. In the following, we will examine the training signal available at different candidate models of the same underlying scalar test system. 

For a fixed candidate log rate $\beta$, solving
$u'=-\rho e^\beta u$ with $u(0)=u_0$ gives
$u_\beta(t)=u_0e^{-\rho e^\beta t}$. The shooting loss measures how far these predictions are from the observations. 
\[
L_S(\beta) = \frac{1}{m} \sum_{i=1}^m (u_\beta(t_i) - y_i)^2.
\]
Gradient based training uses the derivative of $L_S(\beta)$ to change the parameter. The chain rule expresses that derivative as
\begin{equation}
    L_S'(\beta)
    =\frac2m\sum_{i=1}^m
       \underbrace{\bigl(u_\beta(t_i)-y_i\bigr)}
                   _{\text{signed prediction error}}
       \overbrace{\partial_\beta u_\beta(t_i)}
                   ^{\text{prediction sensitivity}}.
    \label{eq:app-shooting-gradient-factorization}
\end{equation} 
Note that the first factor records the error at the observation time while the second measures how the prediction changes under a small change in the log rate. 

For scalar decay, we can compute that sensitivity directly:
\[
\partial_\beta u_\beta(t) = u_0 e^{-\rho e^\beta t} \partial_\beta (-\rho e^\beta t) = -\rho e^\beta t u_\beta(t).
\]
Now examine the magnitude of that correction for overestimated candidates. For each fixed observation time $t_i > 0$, the quantity $\rho e^\beta t_i \to \infty$ as $\beta \to \infty$. Since both $e^{-x}$ and $xe^{-x}$ tend to zero as $x \to \infty$, we see that both $u_\beta(t_i) \to 0$ and $\partial_\beta u_\beta(t_i) \to 0$. Taking limits in the finite sums therefore gives
\begin{align}
    L_S(\beta)
    &\longrightarrow
      \frac{1}{m}\sum_i(0-y_i)^2
      =\frac{1}{m}\sum_i y_i^2>0,
      \label{eq:app-shooting-plateau}\\
    L_S'(\beta)
    &\longrightarrow \frac 2 m \sum_i (-y_i) \cdot 0 
       = 0.
      \label{eq:app-shooting-gradient-limit}
\end{align}
The limiting loss is positive because $u_0 \neq 0$ implies $y_i \neq 0$ for every $i$. Thus, the shooting gradient points toward the required reduction in rate, but its magnitude can be arbitrarily small. Moreover, for a fixed learning rate $\alpha > 0$, the gradient descent correction $-\alpha L_S'(\beta)$ becomes correspondingly small. Concretely, a persistent fitting error can coexist with a weak signal for correcting the parameter. We see that this plateau is already present in the \textit{exact} shooting objective. 

We ask, then, whether evaluating the predictions with a stable numerical solver changes this conclusion. A numerical solver changes the prediction map being differentiated, so we must examine the sensitivity of that numerical step. The stability function analysis \citep{fronk2025vanishing} provides a direct way to do this. 

For the comparison, use a fixed step size $h > 0$ and observations at fixed step indices, $t_i = n_i h$ with $n_i \geq 1$. Set $z_\beta := -h\rho e^\beta$. The exact and numerical updates are $u_\beta(t+h) = e^{-h\rho e^\beta}u_\beta(t)$ and $u_{n+1} = \gR(z_\beta)u_n$ respectively. Thus, we see that the stability function $\gR$ is our numerical replacement for the exact exponential multiplier. It therefore determines both the numerical prediction and its response to a parameter change. 

Define, as above, the numerical sensitivity $S_n := \partial_\beta u_n$. The numerical shooting loss and its derivative are
\begin{align}
    L_{S,h}(\beta) &= \frac{1}{m} \sum_i (u_{n_i} - y_i)^2, \label{eq:app-numerical-shooting-loss}
    \\
    L'_{S,h}(\beta) &= \frac{2}{m} \sum_i \underbrace{\bigl(u_{n_i}-y_i\bigr)}
                   _{\text{signed prediction error}} \quad  \underbrace{S_{n_i}}
                   _{\text{numerical sensitivity}}
        \label{eq:app-numerical-shooting-gradient}
\end{align}
The gradient has the same structure as the exact shooting gradient. The question is therefore whether the numerical sensitivities $S_{n_i}$ remain substantial for a large candidate rate. 

Holding $h$ fixed gives $\partial_\beta z_\beta = z_\beta$. Differentiating the update gives:
\begin{align}
    S_{n+1} &= \mathcal R(z_\beta) S_n + \mathcal R'(z_\beta) \partial_\beta z_\beta u_n \\
    &= \mathcal R(z_\beta) S_n + z_\beta \mathcal R'(z_\beta) u_n
    \label{eq:app-sensitivity-recurision}
\end{align}
Here $\mathcal R'$ is the differentiation with respect to the argument. Observe that the first term carries forward the present sensitivity and the second carries the additional sensitivity due to changing the rate at that step. The sensitivity at an observation time accumulates the contributions over the following steps. 

To obtain a concrete bound, consider an $A$-stable method with a rational stability function: e.g. an $A$-stable Runge Kutta method such as Radau IIA above. Here rational means $\mathcal{R} = P/Q$ where $P$ and $Q$ are polynomials. 

$A$-stability gives $|\gR(z_\beta) | \leq 1$. Boundedness as $z_\beta \to -\infty$ therefore requires $\deg P \leq \deg Q$. The quotient rule then gives
\[
\gR'(z_\beta) = \frac{(P'Q - PQ')(z_\beta)}{Q(z_\beta)^2} = O(|z_\beta|^{-2}).
\]
To see the last bound, if $\deg P \leq \deg Q$, the numerator has degree at least two below that of the denominator. If the degrees are equal, the leading terms in $P'Q$ and $PQ'$ cancel, giving the same bound. Consequently, $z_\beta \gR'(z_\beta) = O(|z_\beta|^{-1}) \to 0$ as $\beta \to \infty$. 

We can now compute the prediction sensitivity direction. Repeated application of the numerical update gives:
\[
u_n = \gR(z_\beta)^n u_0.
\]
Since $u_0$ is independent of $\beta$ and $\partial_\beta z_\beta = z_\beta$, differentiation yields, for $n \geq 1$,
\[
S_n = n\mathcal{R}(z_\beta)^{n-1}z_\beta \gR'(z_\beta)u_0
\]
Using $|\mathcal{R}(z_\beta)| \leq 1$ implies
\[
|S_n| \leq n|u_0| |z_\beta \gR'(z_\beta)| = O(|z_\beta|^{-1}) \to 0
\]
for fixed $n$. $A$-stability also gives $|u_{n_i} - y_i| \leq |u_0| + |y_i|$, so the prediction error factors in \eqref{eq:app-numerical-shooting-gradient} remain bounded. Thus
\[
|L'_{S,h}(\beta)| \leq \frac{2}{m} \sum_i (|u_0| + |y_i|) n_i |u_0| \, |z_\beta \gR'(z_\beta)| \to 0.
\]
Thus stable numerical methods can still supply a vanishing sensitivity to the training gradient. Indeed, for an $L$-stable method, we additionally have $\gR(z_\beta) \to 0$. Since every observation index is positive, 
\[
u_{n_i} = \gR(z_\beta)^{n_i} u_0 \to 0.
\]
Thus, similarly, 
\[
L_{S,h} \to \frac{1}{m} \sum_i y_i^2 > 0, \qquad L_{S,h}'(\beta) \to 0.
\]
Thus the numerical shooting objective approaches the same positive plateau as exact shooting, and its gradient again vanishes.

\subsection{Derivative Matching}\label{app:theory-derivative}
Both shooting calculations vanish for the same structural reason. The exact sensitivity $\partial_\beta u_\beta(t_i) = -at_i u_\beta(t_i)$ is proportional to the prediction itself, and the growing factor $at_i$ does not compensate for the exponential decay of $u_\beta(t_i)$. The numerical sensitivity carries the factor $z_\beta \gR'(z_\beta)$ which the stability function drives to zero. In each case, the candidate meets the data at a state it generated by propagating from $u_0$ across the whole interval $[0, t_i]$, and an overestimated rate erases its own imprint during that propagation. We therefore ask what training signal survives if the comparison is made at states that the observations supply. 

Derivative matching makes exactly this comparison. It evaluates the candidate vector-field $f_\beta(y) = -\rho e^\beta y$ at each observed state and compares the value with a slope $d_i$ estimated from the data. To examine what this changes, keep the observations fixed and take exact targets $d_i = -a_*y_i$, with at least one $y_i \neq 0$. The local discrepancy is 
\[
f_\beta(y_i) - d_i = -\rho e^\beta y_i + a_* y_i = -(a-a_*)y_i.
\]
The observed state enters as a fixed multiplier, so at any nonzero $y_i$ the discrepancy grows linearly with the excess rate. Observe that nothing here is propagated, so the decay that flattened shooting does not reach this residual. 

Training updates the log rate: $a = \rho e^\beta$, so a step of $\Delta \beta$ multiplies the candidate rate by $e^{\Delta \beta}$. In this coordinate the raw discrepancy is the wrong quantity to square. Its squared average has gradient
\[
\partial_\beta \Bigl(\frac1m \sum_i (a-a_*)^2 y_i^2 \Bigr) = \frac2m \sum_i a(a-a_*)y_i^2 =O(e^{2\beta}),
\]
so a learning rate that is stable near the true rate produces a divergent step at a large candidate rate. We want a comparison that keeps the discrepancy visible at large rates without growing exponentially in the coordinate being optimized. 

The warm start therefore compares the slopes after an $\operatorname{asinh}$ transformation:
\begin{equation}
    r_i(\beta)=
    \operatorname{asinh}\!\left(\frac{-\rho e^\beta y_i}{\kappa}\right)
    -\operatorname{asinh}\!\left(\frac{d_i}{\kappa}\right),
    \qquad
    L_D(\beta)=\frac1m\sum_{i=1}^m r_i(\beta)^2.
    \label{eq:app-derivative-loss}
\end{equation}
Here $\kappa > 0$ sets the slope magnitude at which the transformation changes from approximately linear to approximately logarithmic. Slopes well below $\kappa$ are compared as they stand, and slopes well above it are compared through their logarithms. Both $\kappa$ and the rate scale $\rho >0$ stay fixed throughout, and the normalization agrees with the derivative loss in the main text. 

Write $\beta_* = \log(a_*/\rho)$ for the true log rate. The transformation and the coordinate then fit together. When both $a|y_i|$ and $a_*|y_i|$ are large relative to $\kappa$, 
\[
r_i(\beta) \approx -\operatorname{sign}(y_i) \log(a/a_*) = -\operatorname{sign}(y_i)(\beta-\beta_*)
\]
The residual measures an error in the coordinate the optimizer actually updates, and the squared residual behaves like a squared log rate error. The exponential growth above becomes linear growth. 

Differentiating the residual shows where the parameterization enters its sensitivity. By the chain rule, 
\begin{equation}
    r_i'(\beta)
    =a\,\partial_a r_i
    =-\frac{ay_i}{\sqrt{\kappa^2+a^2y_i^2}},
    \label{eq:app-derivative-sensitivity}
\end{equation}
so $|r_i'(\beta)| \to 1$ as $\beta \to \infty$ for every fixed nonzero state. Two opposing factors balance exactly. The sensitivity with respect to the physical rate, $|\partial_a r_i| = |y_i| / \sqrt{\kappa^2 + a^2y_i^2}$, decays like $1/a$, and the factor $\partial_\beta a = a$ contributed by the exponential parameterization cancels that decay. A head producing the rate directly would inherit the decaying version.

The gradient of the derivative loss has the same two-factor structure as the
shooting gradient \eqref{eq:app-shooting-gradient-factorization},
\[
    L_D'(\beta)
    =\frac2m\sum_i
      \underbrace{r_i(\beta)}_{\text{transformed slope error}}
      \overbrace{r_i'(\beta)}^{\text{log-rate sensitivity}},
\]
with the difference that neither factor decays. The error grows like
$|\beta-\beta_*|$ and the sensitivity tends to one. For $\beta>\beta_*$ the two have the same sign at every nonzero state, both negative when $y_i>0$ and both positive when $y_i<0$. Every observation therefore contributes positively and gradient descent reduces the candidate rate.

How strongly it does so depends on the size of the target slopes relative to $\kappa$. Define
\[
    \eta=\frac1m\sum_{i=1}^m\frac{d_i^2}{\kappa^2+d_i^2}.
\]
With exact targets and assuming $y_i \neq 0$ for each retained $i$,
$\eta>0$.
\begin{prop}
\label{prop:app-derivative}
Let $d_i=-a_*y_i$. For $\beta\ge\beta_*$,
\begin{equation}
    L_D''(\beta)\ge2\eta,
    \qquad
    L_D'(\beta)\ge2\eta(\beta-\beta_*).
    \label{eq:app-derivative-bound}
\end{equation}
\end{prop}

\begin{proof}
For each $y_i\ne0$, use the oddness of $\operatorname{asinh}$ to write
\[
    g_i(\beta)
    := -\operatorname{sign}(y_i)r_i(\beta)
    =\operatorname{asinh}(q_i)
     -\operatorname{asinh}(q_{i,*}),
\]
with $
    q_i=\frac{a|y_i|}{\kappa},$ and $q_{i,*}=\frac{a_*|y_i|}{\kappa}.$
This preserves the squared residual. Terms with $y_i=0$ vanish
identically. Since $q_i'=q_i$,
\[
    g_i'=\frac{q_i}{\sqrt{1+q_i^2}},
    \qquad
    g_i''=\frac{q_i}{(1+q_i^2)^{3/2}}.
\]
For $\beta\ge\beta_*$, we have $q_i\ge q_{i,*}$ and $g_i\ge0$.
Consequently,
\[
    L_D''(\beta)
    =\frac2m\sum_i\bigl((g_i')^2+g_i g_i''\bigr)
    \ge\frac2m\sum_i\frac{q_{i,*}^2}{1+q_{i,*}^2}
    =2\eta.
\]
Since $L_D'(\beta_*)=0$, integrating this bound over
$[\beta_*,\beta]$ gives the gradient inequality.
\end{proof}

The proposition answers our initial question. While the shooting gradient decays to zero as the candidate rate grows, the derivative gradient grows at least linearly in the excess log rate, on a loss whose curvature never falls below $2 \eta$. A gradient step of fixed size $\alpha$ therefore moves $\beta$ down by at least $2 \alpha \eta(\beta - \beta_*)$ (a fixed fraction of the excess) provided the step does not carry $\beta$ past $\beta_*$. Shooting, by $\eqref{eq:app-shooting-gradient-limit}$, takes steps that shrink to nothing in the same limit. 

How large that fraction is depends on the size of the target slopes relative to $\kappa$. Indeed, if a fraction $p$ of the observations satisfy $|d_i| \ge c \kappa$ for some $c > 0$, then $\eta \ge p c^2/(1+c^2)$. This becomes concrete because both scales come from the data. Section \ref{sec:architecture} sets $\kappa= 10^{-3}s$ and $\rho = s / y_{\mathrm{scale}}$ from the same observed slope scale $s$, so $\kappa = 10^{-3} \rho y_{\mathrm{scale}}$ and 
\[
    \frac{|d_i|}{\kappa}
    =10^{3}e^{\beta_*}\frac{|y_i|}{y_{\mathrm{scale}}}.
\]
Observe, then, that an observation contributes at least $1/2$ to $\eta$ whenever $|y_i| \ge 10^{-3} e^{-\beta_*}y_{\mathrm{scale}}$. For a true rate comparable to the reference rate $\rho$, where $\beta_* \approx 0$, this covers every state within three orders of magnitude of the observed ranges, and $\eta$ is close to the fraction of retained observations lying there. The floor weakens only once the retained states have decayed well below that. It is also conservative in the regime of interest. In fact, at large candidate rates every fixed nonzero state has $a|y_i| \gg \kappa$, and $L_D''(\beta) \to 2p_0$ where $p_0$ is the fraction of nonzero observed states. States whose targets fall below $\kappa$ still contribute fully once the candidate rate is large enough. 

We remark that the correction is not symmetric about $\beta_*$. For $\beta < \beta_*$ the residual and its sensitivity have opposite signs at every nonzero state, so $L_D'(\beta) < 0$. With $\eqref{eq:app-derivative-bound}$ this makes $\beta_*$ the unique stationary point and the global minimizer. But the gradient weakens as the rate falls, because the factor $\partial_\beta a = a$ that rescued the sensitivity at large rates now works against us. Indeed, expanding the residuals about $a = 0$ gives
\begin{align}
    L_D(\beta)
    &\longrightarrow
       \frac1m\sum_i\operatorname{asinh}(d_i/\kappa)^2,
       \notag\\
    L_D'(\beta)
    &=-\frac{2a}{m\kappa}
       \sum_i |y_i|\operatorname{asinh}(|d_i|/\kappa)
       +O(a^2),
       \label{eq:app-underestimated-rate}
\end{align}
and $L_D''$ has the same leading term, so the loss is nearly flat and locally concave there even though its gradient still points towards $\beta_*$. This half line is where the implemented warm start begins. The rate head is initialized with bias $-6$ in the guaranteed damping form (cf. Appendix \ref{app:init}), giving $\beta_0 \approx -6$ and a strong underestimate. The same scale relation puts $a|y_i| / \kappa \approx 2.5 |y_i|/y_{\mathrm{scale}}$ at that initialization, so the starting point sits near the transition rather than deep in the flat region. 

Note that the targets $d_i$ are not observed. The warm start estimates them from the data, and fitting estimated slopes recovers whatever rate those slopes imply rather than $a_*$. This is important, and the size of the discrepancy is computable for the scalar problem. For exact observations on a uniform grid of spacing $\Delta$, substituting $y_{i \pm 1} = y_i e^{\mp a_*\Delta}$ into the centered difference gives
\begin{equation}
    \widehat{d_i} = \frac{y_{i+1} - y_{i-1}}{2 \Delta} = -a_{\rm CD} y_i
    \label{eq:app-relative-target-error}
\end{equation}

where $a_{\rm CD} = \frac{\sinh{a_*\Delta}}{\Delta}$. This is the uniform grid version of the stencil used in the implementation. Every target is proportional to its own state, so the estimated targets are the exact targets of a different rate! Moreover, fitting them exactly returns $a_\mathrm{CD}$ in place of $a_*$. Thus, the relative bias is:
\[
    \frac{a_{\rm CD}-a_*}{a_*}
    =\frac{\sinh(a_*\Delta)}{a_*\Delta}-1
    =\frac{(a_*\Delta)^2}{6}+O((a_*\Delta)^4),
\]
which is small on a resolved interval and large otherwise. Its direction, of course, depends on the stencil. For example, a forward difference gives $a_\mathrm{FD} = (1-e^{-a_*\Delta})/\Delta < a_*$ instead. 

Unfortunately, a general stiff problem has no single $a_* \Delta$, so rather than track a particular stencil, we ask what any target accuracy buys. Let $\widehat{L}_D$ denote \eqref{eq:app-derivative-loss} with fixed estimates $\widehat{d}_i$ in place of $d_i$, with the states and scales unchanged. Moreover, suppose the retained targets are accurate in relative terms. Namely, 
\begin{equation}
    |\widehat{d_i} - d_i| \leq \varepsilon|d_i| \label{eq:relative-accuracy-d}
\end{equation}
for every retained $i$ with $0 \leq \varepsilon < 1$. The centered difference calculation satisfies this with $ \varepsilon = \sinh(a_*\Delta)/(a_*\Delta) - 1$ on a uniform grid. The condition asks for no more than a bound on the relative error, and it makes no independence or zero mean assumptions, so it admits the correlated errors that finite differences produce.

\begin{prop}
\label{prop:app-target-error}
Under \eqref{eq:relative-accuracy-d}, the loss $\widehat L_D$ attains
its global minimum, and every finite stationary point satisfies
\begin{equation}
    (1-\varepsilon)a_*\le a\le(1+\varepsilon)a_*.
    \label{eq:app-rate-localization}
\end{equation}
\end{prop}
\begin{proof}
Fix a nonzero state and let $a_i=-\widehat d_i/y_i$ be the rate its
estimated target implies. Since $a_*=-d_i/y_i$,
\[
    a_i-a_*=-\frac{\widehat d_i-d_i}{y_i},
    \qquad
    |a_i-a_*|
    \le\frac{\varepsilon|d_i|}{|y_i|}
    =\varepsilon a_*,
\]
using \eqref{eq:relative-accuracy-d} and $|d_i|=a_*|y_i|$. The state
cancels, so $a_i\in[(1-\varepsilon)a_*,(1+\varepsilon)a_*]$ and, because
$\varepsilon<1$, $a_i>0$. Each observation is therefore an exact target for
its own positive apparent rate, and the argument of
Proposition~\ref{prop:app-derivative} applies to it individually: after
multiplication by $-\operatorname{sign}(y_i)$ its residual is
\[
    \operatorname{asinh}(a|y_i|/\kappa)
    -\operatorname{asinh}(a_i|y_i|/\kappa),
\]
which has the sign of $a-a_i$ and increases in $\beta$, so its contribution
to $\widehat L_D'$ has the sign of $a-a_i$.

Let $\beta_{\min}\le\beta_{\max}$ be the smallest and largest apparent log
rates. For $\beta<\beta_{\min}$ every contribution is negative and for
$\beta>\beta_{\max}$ every one is positive, so all stationary points lie in
the compact interval $[\beta_{\min},\beta_{\max}]$, where a minimum is
attained; the sign pattern outside makes it global. The bound on the rates gives
\eqref{eq:app-rate-localization}.
\end{proof}

Reading the loss term by term also extends
Proposition~\ref{prop:app-derivative} to estimated targets. Above every
apparent rate each observation is in its own overestimated-rate regime, so
the curvature bound of that proposition applies to each term, and for
$\beta\ge\beta_{\max}$,
\begin{equation}
    \widehat L_D''(\beta)\ge2\widehat\eta,
    \qquad
    \widehat\eta
    =\frac1m\sum_i\frac{\widehat d_i^2}{\kappa^2+\widehat d_i^2}
    \ge(1-\varepsilon)^2\eta,
    \label{eq:app-perturbed-curvature}
\end{equation}
the last inequality because $t\mapsto t^2/(\kappa^2+t^2)$ increases in
$|t|$ and $|\widehat d_i|\ge(1-\varepsilon)|d_i|$. The estimated targets
simply replace the exact ones in the curvature constant, and a relative
target error of $\varepsilon$ costs at most a factor $(1-\varepsilon)^2$.

Relative accuracy in the targets thus transfers directly to relative
accuracy in the fitted rate, at any rate magnitude, and the strong
convexity of Proposition~\ref{prop:app-derivative} survives with a
proportionally weakened constant. This is part of why derivative matching becomes such a useful warm start. The targets need only to be accurate in proportion to the slopes they estimate.

The relative error assumption turns out to be stronger than the guarantee supplied by the target filter. For noiseless scalar decay on a uniform grid, the ratio of adjacent slope magnitudes is $e^{a_* \Delta}$. The filter threshold of \(100\) therefore permits centered-difference targets with \(a_{\mathrm{CD}}/a_*\approx10.9\), so a retained target doesn't necessarily satisfy the proposition's accuracy requirement.

However, we can still bound the effect of the target errors without a relative guarantee. Keep the states, scales and target indices fixed, and define
\[
e_i = \operatorname{asinh}(\widehat d_i / \kappa) - \operatorname{asinh} (d_i / \kappa), \qquad E = \frac{1}{m} \sum_i |e_i|.
\]
The perturbed residual is $r_i - e_i$. Since $e_i$ is independent of $\beta$ and \eqref{eq:app-derivative-sensitivity} gives $|r_i'| \leq 1$, 
\[
\left| \widehat L_D'(\beta) - L_D'(\beta) \right| = \left|-\frac2m\sum_i e_i r_i'(\beta)\right|
\leq2E.
\]
Combining this estimate with Proposition \ref{prop:app-derivative} gives 
\begin{equation}
\widehat L_D'(\beta)
\geq2\eta(\beta-\beta_*)-2E,
\label{eq:app-noisy-gradient}
\end{equation}
for $\beta \geq \beta_*$. Thus, a restoring gradient is guaranteed whenever $\beta>\beta_*+E/\eta$.
The estimate is deterministic and allows correlated target errors. Moreover, the mean value theorem gives
\[
E\leq\frac{1}{m\kappa}
\sum_i|\widehat d_i-d_i|.
\]
Thus, fixed target errors perturb the log-rate gradient by
an amount bounded independently of the candidate rate.
The exact-target gradient grows at least linearly with the
excess log rate, so sufficiently overestimated rates retain
a restoring gradient even when the relative-error condition
fails, and moreover the correction mechanism is preserved even
where shooting becomes insensitive.

\subsection{Joint Collocation} \label{app-theory:collocation}

Derivative matching holds the states fixed at the observations while collocation makes them variables. Indeed, all of the mesh states, the stage increments, and the network parameters are optimized together, so the trajectory that the residual sees is chosen to sit near the data rather than propagated from $u_0$ by the candidate. The rate is therefore compared against that trajectory instead and it stays there as the candidate rate changes. 

Unfortunately, free states also create a different opportunity for the gradient information to go missing. In particular, an optimizer presented with a large dynamics residual can reduce it by moving the states instead of the rate, and whether it can do so completely depends on whether the change the rate makes to the residual is one the states can make as well. Two things must therefore hold. The residual must be sensitive to the rate at a state that the candidate did not produce, and a step of the joint problem must deliver some of that sensitivity to $\beta$ rather than spend it on the states. 

The first is a question about a derivative, and in the two objectives so far the answer came from a single quantity: the sensitivity. Namely, the prediction sensitivity $\partial_\beta u_\beta(t_i)$ in \eqref{eq:app-shooting-gradient-factorization}, which decayed, and the residual sensitivity $r_i'(\beta) $ in \eqref{eq:app-derivative-sensitivity}, which did not. Here, the corresponding quantity is the derivative of the dynamics residual with respect to the parameters $\theta$.

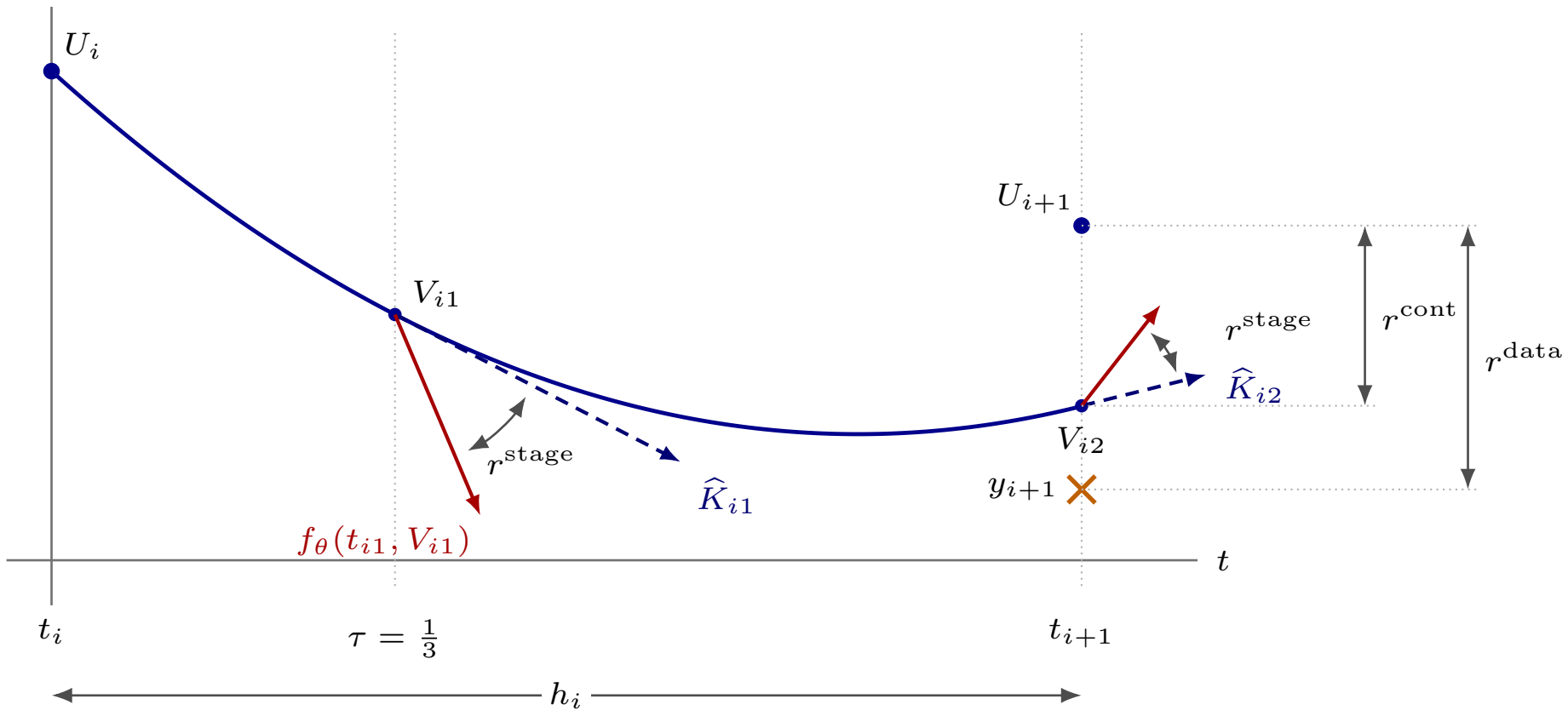
\begin{figure}[t]
\centering
\begin{tikzpicture}[
    x=1.0cm, y=1.0cm, font=\footnotesize,
    >={Latex[length=1.6mm]},
    axisline/.style={draw=black!55, line width=0.5pt},
    curve/.style={draw=blue!55!black, line width=0.9pt},
    node0/.style={circle, fill=blue!55!black, inner sep=1.3pt},
    obs/.style={cross out, draw=orange!75!black, line width=1pt,
                minimum size=5pt, inner sep=0pt},
    demand/.style={->, draw=red!65!black, line width=0.8pt},
    actual/.style={->, draw=blue!45!black, line width=0.8pt, densely dashed},
    gap/.style={<->, draw=black!70, line width=0.5pt},
    guide/.style={draw=black!30, line width=0.4pt, densely dotted},
    lbl/.style={font=\scriptsize, inner sep=1.5pt}
]
\def\pA{3.8} \def\pB{-0.9006} \def\pC{0.0719}

\draw[curve] plot[domain=0:8, samples=80, smooth]
     (\x, {\pA + \pB*\x + \pC*\x*\x});

\draw[axisline] (0,-0.35) -- (0,4.3);
\draw[axisline] (-0.35,0) -- (8.9,0);
\node[lbl] at (9.1,0) {$t$};
\node[lbl, below] at (0,-0.4) {$t_i$};
\node[lbl, below] at (8,-0.4) {$t_{i+1}$};
\node[lbl, below] at (2.667,-0.4) {$\tau=\tfrac13$};
\draw[guide] (2.667,-0.2) -- (2.667,4.1);
\draw[guide] (8,-0.2) -- (8,4.1);

\draw[gap] (0,-1.05) -- (8,-1.05)
    node[midway, fill=white, inner sep=1.5pt, lbl] {$h_i$};

\node[node0] at (0,3.8) {};
\node[lbl, above right=1pt and 1pt] at (0,3.8) {$U_i$};

\node[node0, scale=0.8] at (2.667,1.909) {};
\node[lbl, above right=0pt and 2pt] at (2.667,1.909) {$V_{i1}$};
\draw[actual] (2.667,1.909) -- ++(-27.3:2.5);
\node[lbl, anchor=north west, text=blue!45!black] at (4.95,0.70)
     {$\widehat K_{i1}$};
\draw[demand] (2.667,1.909) -- ++(-67:1.7);
\node[lbl, anchor=north east, text=red!65!black] at (3.32,0.33)
     {$f_\theta(t_{i1},V_{i1})$};
\draw[gap] (2.667,1.909) ++(-32:1.2) arc (-32:-62:1.2);
\node[lbl] at ({2.667+1.55*cos(-47)},{1.909+1.55*sin(-47)})
     {$r^{\mathrm{stage}}$};

\node[node0, scale=0.8] at (8,1.2) {};
\node[lbl, below=3pt] at (8,1.2) {$V_{i2}$};
\draw[actual] (8,1.2) -- ++(14:1.0);
\draw[demand] (8,1.2) -- ++(52:1.0);
\node[lbl, anchor=west, text=blue!45!black] at (9.05,1.36) {$\widehat K_{i2}$};
\draw[gap] (8,1.2) ++(19:0.78) arc (19:47:0.78);
\node[lbl, anchor=west] at (9.05,1.82) {$r^{\mathrm{stage}}$};

\node[node0] at (8,2.6) {};
\node[lbl, above left=1pt and 0pt] at (8,2.6) {$U_{i+1}$};
\node[obs] at (8,0.55) {};
\node[lbl, anchor=east] at (7.88,0.55) {$y_{i+1}$};

\draw[guide] (8,2.6) -- (11.1,2.6);
\draw[guide] (8,1.2) -- (10.3,1.2);
\draw[guide] (8,0.55) -- (11.1,0.55);
\draw[gap] (10.2,2.6) -- (10.2,1.2);
\node[lbl, anchor=west] at (10.27,1.90) {$r^{\mathrm{cont}}$};
\draw[gap] (11.0,2.6) -- (11.0,0.55);
\node[lbl, anchor=west] at (11.07,1.58) {$r^{\mathrm{data}}$};
\end{tikzpicture}
\caption{One collocation interval, with its unknowns and three residuals.}
\label{fig:app-radau-interval}
\end{figure}

Write $r^{\rm stage}_{i\ell, c}$ for the stage residuals in Appendix \ref{app:radau-residuals} on interval $i$, at Radau stage $\ell$, in state coordinate $c$, and write $r^{\rm cont}, r^{\rm data}$ for the continuity and data residuals respectively. Let $D = \diag(y_{\rm scale})$ be the fixed state scale, $\widehat U_i$ the normalized mesh state, $\widehat K_{i \ell}$ the normalized stage increments, $\widehat{k}_c$ the per coordinate residual scale of Appendix \ref{app:collocation-init}, and
\[
V_{i\ell} = D(\widehat U_i + \sum_j A_{\ell j}\widehat K_{ij})
\]
the physical stage state. The three residual blocks of Appendix \ref{app:radau-residuals} are
\begin{align}
    r^{\rm stage}_{i \ell, c} &= \frac{1}{\widehat k_c} \Bigl(\widehat K_{i \ell, c} - \frac{h_i}{y_{\mathrm{scale},c}}f_{\theta, c}(t_{i\ell}, V_{i\ell})\Bigr),
    \label{eq:app-stage-residual}
    \\
    r^{\rm cont}_{i,c}
      &=\widehat U_{i+1,c}-\widehat U_{i,c}
        -\sum_\ell b_\ell\widehat K_{i\ell,c},
      \label{eq:app-cont-residual}
    \\
    r^{\rm data}_{n,c}
      &=\widehat U_{n,c}-\frac{y_{n,c}}{y_{{\rm scale},c}},
      \label{eq:app-data-residual}
\end{align}
the last at the mesh point carrying observation $n$. These are the three gaps of the scalar case illustrated by Figure \ref{fig:app-radau-interval}. 

Observe that only \eqref{eq:app-stage-residual} contains $f_\theta$, so $J_\theta$ is the Jacobian of the stage rows, and differentiating one of them with the mesh variables held fixed gives:
\begin{equation}
    \partial_\theta r^{\rm stage}_{i\ell, c} = -\frac{h_i}{y_{\mathrm{scale}, c}\widehat k_c} \partial_\theta f_{\theta,c}(t_{i\ell}, V_{i\ell}).
    \label{eq:app-local-collocation-jacobian}
\end{equation}
Compared against the derivative matching Jacobian,
\[
\partial_\theta r^{\rm deriv}_{i,c} = \frac{\partial_\theta f_{\theta, c}(t_i, y_i)}{\sqrt{{\kappa_c^2 + f_{\theta, c}(t_i, y_i)^2}}}.
\]
we see that both are the local parameter derivative of the vector-field at a state but rescaled. Neither contains $\partial_\beta u_\beta(t_i)$ or its numerical counterpart $S_{n_i}$, so the attenuation established in Appendix \ref{app:theory-shooting} does not enter either one. We therefore meet the first requirement. The quantity in $\eqref{eq:app-local-collocation-jacobian}$ is the parameter derivative of the vector-field at the stage state, scaled by fixed constants. It doesn't decay with the candidate rate and doesn't pass through a stability function. 

The second requirement is a different question, because \eqref{eq:app-local-collocation-jacobian} holds the mesh variables fixed and a step does not. A LM step moves $\widehat U$, $\widehat K$ and $\theta$ simultaneously and the stage residual responds to all three. If the change that $\delta \theta$ makes to that residual is one that some $\delta X$ also makes, then the two are interchangeable in the linearized problem which doesn't determine which one is used. We thus should check how much of the parameter sensitivity survives once the state variables have absorbed whatever they can. 

Absorb the fixed residual weights into $r$, collect the mesh states and stage increments into $X$, and write the linearization as $r + J_X \delta X + J_\theta \delta \theta$, where the rows of $J_\theta$ are the derivatives \eqref{eq:app-local-collocation-jacobian}. Minimizing over $\delta X$ with no damping and substituting back leaves the parameter curvature
\begin{equation}
    J_\theta^\top(I-J_XJ_X^\dagger)J_\theta,
    \label{eq:app-state-projection}
\end{equation}
with $J_X^\dagger$ the Moore--Penrose pseudoinverse. Observe that the middle factor projects onto the directions that no state change can reproduce, which is exactly the previous concern. Along any $d$ with $J_\theta d \in \operatorname{range}(J_X)$ the reduced curvature vanishes and the linearized problem does not determine the step there. Observe that a large $J_\theta d$ lying in that range contributes nothing, so the question is then about the position of $J_\theta$ relative to the span of the state columns. 

Damping improves this problem but does not resolve it. Indeed, with positive definite damping $M_X$ on the state block, the same elimination gives:
\begin{equation}
    P_M=I-J_X(J_X^\top J_X+M_X)^{-1}J_X^\top,
    \qquad
    (J_\theta^\top P_MJ_\theta+M_\theta)\,\delta\theta=-J_\theta^\top P_Mr,
    \label{eq:app-damped-elimination}
\end{equation}
and $P_M$ is now positive definite rather than a projection, so no parameter direction is annihilated outright. However, the smallest eigenvalue of $P_M$ may tend to zero as the candidate rate grows, and $J_\theta ^\top P_Mr$ may vanish with it, so positive definiteness at each rate supplies no uniform bound in the rate. How much reaches $\theta$ depends on the damping and the residual weights via quantities that must be evaluated. So, next, we evaluate them on the scalar problem. 

One interval suffices. In fact, the sensitivity is local to a stage, so the competition in \eqref{eq:app-damped-elimination} is between one rate column and the state columns, and both live inside a single interval. So take $u' = -au$ on an interval of width $h$ in normalized units. Begin at $u_0$ and carry an endpoint observation $y$ with $u_0 > y > 0$. The two stage Radau IIA coefficients are
\[
    A=\begin{pmatrix}5/12&-1/12\\3/4&1/4\end{pmatrix},
    \qquad
    b=\begin{pmatrix}3/4\\1/4\end{pmatrix},
\]
and with $s=ha$, stage increments $k\in\mathbb R^2$, endpoint variable $x$,
and stage states $V=u_0\mathbf1+Ak$, the residual and objective are
\[
    r_C(k,x,\beta)=
    \begin{pmatrix}
        W(k+sV)\\
        \sqrt{w_c}\,(x-u_0-b^\top k)\\
        \sqrt{w_d}\,(x-y)
    \end{pmatrix},
    \qquad
    F_C=\tfrac12\|r_C\|^2,
\]
the three blocks of \eqref{eq:app-stage-residual}--\eqref{eq:app-data-residual} with $W$ a fixed positive diagonal stage weight and $w_c, w_d > 0$ fixed. Here, $k$, $x$, and $\beta$ play the roles of $\widehat  K$, $\widehat U_{i+1}$ and $\theta$, and are optimized together.

Starting where the implementation starts, Appendix~\ref{app:collocation-init} initializes the mesh states by interpolating the observations and the stage increments by the change between surrounding nodes, which here is $x_0=y$ and $k_0=(y-u_0)\mathbf1$. The continuity and data residuals vanish there and only the dynamics residual is nonzero: the interpolated trajectory passes through the data, and an overestimated candidate rate disagrees with it. This is the configuration of Figure~\ref{fig:app-radau-interval} with its two right-hand gaps closed. Write $V_0=u_0\mathbf1+Ak_0$ for the stage states there and
\[
    v=A^{-1}V_0=\begin{pmatrix}u_0+y\\y-3u_0\end{pmatrix}.
\]

Fix $\mu>0$ and $\rho > 0$. For each $s > 0$, write 
\[
\beta_s = \log \left(\frac{s}{h\rho}\right) \qquad w_s^0 = (k_0, y, \beta_s)
\]
so that $s = h \rho e^{\beta_s}$. We examine the proposed LM step of Section~\ref{sec:collocation}, with fixed identity damping:
\begin{equation}
    \delta_s =(\delta k_s,\delta x_s,\delta\beta_s)
      =\mathop{\arg\min}_p\bigl\{\|r_C(w_s^0)+J_Cp\|^2+\mu\|p\|^2\bigr\},
    \qquad J_C=\partial_{(k,x,\beta)}r_C,
    \label{eq:app-lm-step}
\end{equation}
taken at the initialization above. The index $s$ identifies the starting rate so that each step is computed from the same observation based initialization of the trajectory variables. 

A correction bounded away from zero removes a fixed proportion of the rate however large the overestimate. The question is thus what fraction of that correction the step takes, and whether that fraction survives as $s \to \infty$. It turns out to be 
\begin{align}
c &=\frac{q_\mu}{q_\mu+\mu}\in(0,1),
\\
q_\mu &=\mu\|v\|^2+\frac{w_c(w_d+\mu)}{w_c+w_d+\mu}\,y^2>0
    \label{eq:app-q-mu}
\end{align}
where $q_\mu$ is the coefficient left after the state variables are eliminated.

\begin{prop}
    \label{prop:app-radau-step}
    Assume $u_0 > y > 0$, $h, \rho, w_c, w_d, \mu > 0$ and that $W$ is positive diagonal. Hold these quantities fixed. At the initialized points $w_s^0$, the proposed steps satisfy
    \begin{equation}
    \delta\beta\longrightarrow-c
    \label{eq:app-radau-limit1}
\end{equation}
as $s \to \infty$. For the proposed update, let $a_s = \rho e^{\beta_s} = \frac{s}{h}$ and $a_s^+ = \rho e^{\beta_s + \delta \beta_s}$. Then
\begin{equation}
    \frac{a_s^+}{a_s}
    =e^{\delta\beta_s}
    \longrightarrow e^{-c}<1.
    \label{eq:app-radau-limit}
\end{equation}
Shooting with the same Radau formula, initial value, endpoint observation, observation weight, log-rate coordinate, and damping instead gives $\delta\beta_S=O(s^{-1})$. 
\end{prop}

\begin{proof}
Write $p = (p_k, p_x, p_\beta)$, and let $\delta_s$ denote the minimizing step at rate $s$. Since $V = u_0 \mathbf{1} + Ak$, the derivatives of $k+ sV$ with respect to $k$ and $\beta$ are $I+sA$ and $sV$ respectively. The continuity and data residual vanish at that initialization. The LM objective therefore takes the form
\[
\mathcal{Q}_s(p) = \| W[k_0 + (I + sA)p_k + sV_0(1+p_\beta)]\|^2 + \Psi(p),
\]
where 
\[
\Psi(p) = w_c(p_x-b^\top p_k)^2 +w_d p_x^2 +\mu\|p\|^2.
\]
Here $\Psi$ collects the continuity, data, and damping terms which are independent of $s$. First bound the minimizing steps uniformly in $s$. For the trial step $p = (0, 0, -1)$, observe that the term proportional to $s$ disappears from the linearized dynamics residual, leaving $W k_0$. Consequently,
\[
\mu \|\delta_s\|^2 \leq \mathcal{Q}_s(\delta_s) \leq \mathcal{Q}_s(0, 0, -1) = \|Wk_0\|^2 + \mu =: C
\]
The constant $C$ is independent of $s$. Moreover, since $\mu > 0$, the steps are bounded so this inequality also bounds their linearized dynamics residuals. Dividing those residuals by $s$ gives
\[
\left\| \frac{k_0 +\delta k_s}{s} + A\delta k_s + V_0(1+\delta \beta_s)\right\| \leq \frac{\|W^{-1}\|\sqrt{C}}{s} \to 0.
\]
Every limit point $\bar\delta=(\bar\delta_k,\bar\delta_x,\bar\delta_\beta)$ therefore satisfies
\[
A\Bar{\delta}_k + V_0(1+\Bar{\delta}_\beta) = 0
\]
where $\Bar{\delta}_k = -v(1+\Bar{\delta}_\beta).$ Thus bounded objective values force a relation between stage correction and the rate correction.

To determine which step satisfying this relation is selected, we must also establish that limit points minimize $\Psi$ subject to it. Fix any step $p$ satisfying
\[
Ap_k + V_0(1+p_\beta) = 0.
\]
Construct comparison steps by keeping $p_x,p_\beta$ unchanged and choosing
\[
\widetilde p_{k,s}
=-(I+sA)^{-1}\left[k_0+sV_0(1+p_\beta)\right].
\]
Their linearized dynamics residual is exactly zero:
\[
k_0+(I+sA)\widetilde p_{k,s}
+sV_0(1+p_\beta)=0.
\]
Moreover, since $A$ is invertible,
\[
\begin{aligned}
\widetilde p_{k,s}
&=-(A+s^{-1}I)^{-1}
  \left[s^{-1}k_0+V_0(1+p_\beta)\right]\\
&\longrightarrow -A^{-1}V_0(1+p_\beta)
=p_k.
\end{aligned}
\]
Hence $\widetilde p_s\to p$. The minimizing property of $\delta_s$
now gives
\[
\Psi(\delta_s)
\le \mathcal Q_s(\delta_s)
\le \mathcal Q_s(\widetilde p_s)
=\Psi(\widetilde p_s).
\]
Along any subsequence converging to $\bar\delta$, continuity yields
\[
\Psi(\bar\delta)\le\Psi(p).
\]
Since $p$ was arbitrary, every limit point minimizes $\Psi$ subject to the limiting constraint. The term $\mu\|p\|^2$ makes $\Psi$ strictly convex, so this constrained minimizer is unique. Boundedness and uniqueness of the limit point then imply
convergence of the entire family $\delta_s$.

It remains to compute this minimizer. Substituting
$p_k=-v(1+p_\beta)$ and using $b^\top v=y$ gives
\[
\begin{aligned}
\Psi(p)
={}&w_c\bigl(p_x+y(1+p_\beta)\bigr)^2
+(w_d+\mu)p_x^2\\
&+\mu\|v\|^2(1+p_\beta)^2+\mu p_\beta^2.
\end{aligned}
\]
Completing the square in $p_x$ rewrites this expression as
\[
\begin{aligned}
\Psi(p)
={}&(w_c+w_d+\mu)
\left(
p_x+\frac{w_cy}{w_c+w_d+\mu}(1+p_\beta)
\right)^2\\
&+q_\mu(1+p_\beta)^2+\mu p_\beta^2.
\end{aligned}
\]
For each $p_\beta$, the first square is minimized by setting it to
zero. The remaining scalar quadratic has derivative
\[
2q_\mu(1+p_\beta)+2\mu p_\beta.
\]
Its unique minimizer is
\[
p_\beta=-\frac{q_\mu}{q_\mu+\mu}=-c.
\]
The convergence established above therefore gives
\begin{equation}
\begin{aligned}
    \delta\beta_s
    &\longrightarrow -c,\\
    \delta k_s
    &\longrightarrow -(1-c)v,\\
    \delta x_s
    &\longrightarrow
    -\frac{w_cy}{w_c+w_d+\mu}(1-c).
\end{aligned}
\label{eq:app-radau-step-limits}
\end{equation}
The latter two limits follow from the limiting constraint and the minimizing value of \(p_x\), respectively. The rate ratio in \eqref{eq:app-radau-limit} follows by exponentiating the first limit.

For shooting, the stage equations are solved at each candidate rate:
\[
(I+sA)k=-su_0\mathbf{1}.
\]
The resulting endpoint prediction is $u_0R_s$, where
\[
R_s
=1-sb^\top(I+sA)^{-1}\mathbf{1}
=\frac{1-s/3}{1+2s/3+s^2/6}
=-\frac{2}{s}+O(s^{-2}).
\]
With the same observation weight, define
\[
r_S=\sqrt{w_d}(u_0R_s-y),
\qquad
j_S=\partial_\beta r_S
=\sqrt{w_d}\,u_0s\,\frac{dR_s}{ds}.
\]
The rational expression for $R_s$ gives
\[
r_S=-\sqrt{w_d}\,y+O(s^{-1}),
\qquad
j_S=\frac{2\sqrt{w_d}\,u_0}{s}+O(s^{-2}).
\]
Minimizing $(r_S+j_Sp_\beta)^2+\mu p_\beta^2$ therefore yields
\[
\delta \beta_S
=-\frac{j_Sr_S}{j_S^2+\mu}
=\frac{2w_du_0y}{\mu s}+O(s^{-2}).
\]
Thus proving the shooting step comparison. 
\end{proof}

We have the following immediate corollary. 

\begin{cor}
\label{cor:app-radau-decrease}
Under the assumptions of Proposition~\ref{prop:app-radau-step},
let $w_s^+=w_s^0+\delta_s$ denote the full proposed update. Then
\begin{equation}
    \frac{F_C(w_s^+)}{F_C(w_s^0)}
    \longrightarrow
    c^2e^{-2c}<1
    \label{eq:app-radau-decrease}
\end{equation}
as $s \to \infty$. Consequently,
\(F_C(w_s^+)<F_C(w_s^0)\)
for all sufficiently large \(s\).
\end{cor}

\begin{proof}
    Write 
    \[
    k_s^+ = k_0 + \delta k_s, \qquad V_s^+ = u_0 \mathbf{1} + Ak_s^+.
    \]
    By \eqref{eq:app-radau-step-limits} and $Av = V_0$,
    \[
    V_s^+ = V_0 + A\delta k_s \to cV_0 \qquad e^{\delta \beta_s} \to e^{-c}.
    \]
    The updated dimensionless rate is thus $se^{\delta \beta_s}$. Hence the stage residual after the full update, divided by the starting rate $s$ satisfies
    \[
    \frac{1}{s} W \left(k_s^+ + se^{\delta \beta_s}V_s^+ \right) = W\left(\frac{k_s^+}{s} + e^{\delta \beta_s} V_s^+ \right) \to ce^{-c}WV_0.
    \]
    The continuity and data residuals remain bounded because $\delta k_s$ and $\delta x_s$ converge. Therefore
\[
\frac{r_C(w_s^0)}{s} \to \begin{pmatrix} WV_0\\0\\0 \end{pmatrix},
\qquad \frac{r_C(w_s^+)}{s} \to \begin{pmatrix} ce^{-c}WV_0\\0\\0 \end{pmatrix}.
\]
Since \(WV_0\ne0\) and
\(F_C=\tfrac12\|r_C\|^2\), taking the ratio of squared norms
proves \eqref{eq:app-radau-decrease}.
The strict inequality follows from \(0<c<1\).
\end{proof}

Proposition~\ref{prop:app-radau-step} shows that for fixed $\mu>0$ the first joint step removes a fixed proportion of a sufficiently large rate overestimate. Corollary~\ref{cor:app-radau-decrease} shows that the loss decreases. Can we keep correcting the rate as the trajectory moves?

Recall that the first step starts with the two right-hand gaps in Figure~\ref{fig:app-radau-interval} closed. Write the stage states as
\[
    V=u_0\mathbf{1}+Ak=(\xi,z)^\top.
\]
Here $\xi$ is the state one third of the way through the interval. The second stage lies at the right endpoint. Since the second row of $A$ is $b^\top$, its state is $z=u_0+b^\top k$. The two gaps are therefore $x-z$ and $x-y$, and both vanish when $x=z=y$.

At initialization $x_0=z_0=y$. After one step, Proposition~\ref{prop:app-radau-step} and \eqref{eq:app-radau-step-limits} give $s_1/s_0\to e^{-c}$ and $z_1\to cy$ as $s_0\to\infty$. The rate can still be arbitrarily large, but $c<1$ so the endpoint stage has moved away from the observation. We cannot simply apply Proposition~\ref{prop:app-radau-step} again. We will show that one damping bound suffices for convergence from every overestimate. We first set the damping to zero so that both gaps stay closed.

What rate should we expect to recover? On one Radau interval the predicted endpoint is $u_0R_s$, where
\[
    R_s=\frac{1-s/3}{1+2s/3+s^2/6},\qquad s=ha.
\]
Since $R_s$ decreases from one to zero on $[0,3]$ and is negative thereafter, there is a unique $\sigma\in(0,3)$ with $u_0R_\sigma=y$. Write $\xi_*$ for the interior stage at this fit, $\tilde r=k+sV$ for the unweighted stage residual and $+$ for a full update.

\begin{lm}
\label{lem:radau-undamped}
On $\mathcal D=\{s\ge\sigma,\ \xi\ge\xi_*,\ x=z=y\}$, the undamped joint step is uniquely defined and preserves $\mathcal D$. Moreover,
\[
    \sigma\le s^+\le s,\qquad
    \xi_*\le\xi^+\le\xi,\qquad
    \|\tilde r^+\|\le (1-e^{-1})\|\tilde r\|.
\]
From every point in $\mathcal D$, $s_n$ and $\xi_n$ decrease monotonically to $\sigma$ and $\xi_*$, respectively.
\end{lm}

\begin{proof}
There are four linearized residual equations and four components of the step. We solve the equations in turn. The continuity and data equations are affine, so setting their linearizations to zero gives $x^+=z^+=y$ exactly. Using $k=A^{-1}(V-u_0\mathbf 1)$, the two remaining rows are
\[
    \tilde r_1=(s+3/2)\xi+z/2-2u_0,\qquad
    \tilde r_2=-9\xi/2+(s+5/2)z+2u_0.
\]
In particular, setting the second row to zero at the fit gives
\[
    \xi_*=m(\sigma)>y,\qquad m(v)=\frac{2u_0+(v+5/2)y}{9/2}.
\]

Write $\tau=-p_\beta$. Since $\partial_\beta s=s$, the rate used in the linearization and the rate obtained by taking the step are
\[
    \widehat s=s(1-\tau),\qquad s^+=s e^{-\tau}.
\]
The linearization replaces $sV$ by $sV^+-s\tau V$. In the second component $z^+=z=y$, so this expression reduces to $\widehat s y$.
The two linearized stage equations therefore give
\[
    (s+3/2)\xi^++(\widehat s-s)\xi=2u_0-y/2,\qquad
    \xi^+=m(\widehat s).
\]
Subtracting the equations at the fit and using the slope
$\alpha=2y/9$ of $m$ gives
\[
    \widehat s-\sigma=(s-\sigma)
      \frac{\xi-\xi_*}{\xi+\alpha(s+3/2)},\qquad
    \xi^+-\xi_*=\alpha(\widehat s-\sigma).
\]
The denominator is positive, so the solution is unique. The fraction lies in $[0,1)$, whence $\sigma\le\widehat s\le s$ and $0\le\tau<1$. As $e^{-\tau}\ge1-\tau$, the actual rate also stays above the fit. The second identity gives $\xi_*\le\xi^+\le\xi$ because
$\alpha(s-\sigma)<\xi+\alpha(s+3/2)$.

It remains to see how much of the stage residual survives the step. The linearized residual vanishes, so subtracting it from the updated residual leaves
\[
    \tilde r^+=s^+V^+-sV^++s\tau V.
\]
Set $q=\xi-\xi^+\ge0$ and $g(\tau)=e^{-\tau}-1+\tau$. The first linearized equation and the preceding identity give
\[
    \tilde r_1=s\tau\xi+(s+3/2)q,\qquad
    \tilde r^+=sg(\tau)\binom{\xi}{y}
                +s(1-e^{-\tau})\binom{q}{0}.
\]
Both contributions to $\tilde r^+$ can be bounded by the corresponding terms in $\tilde r_1$. Indeed, $g$ is convex with $g(0)=g'(0)=0$ and $g(1)=e^{-1}$, so $0\le g(\tau)\le\tau e^{-1}$. Since $\xi\ge\xi_*>y$ and $\sqrt{2}e^{-1}<1-e^{-1}$,
\[
    \|\tilde r^+\|
    \le \sqrt{2}e^{-1}s\tau\xi+(1-e^{-1})sq
    \le (1-e^{-1})\tilde r_1
    \le (1-e^{-1})\|\tilde r\|.
\]
The bounded monotone sequences $s_n$ and $\xi_n$ converge. At the limit $\tilde r=0$ and $z=y$, so $u_0R_s=y$ and $\xi=m(\sigma)$.
\end{proof}

Why introduce damping if the undamped iteration already converges? Recall that in the neural problem a change in the trajectory can have nearly the same effect on the residual as a change in the parameters. Penalizing the size of the step regularizes this solve. In return for a smaller step, the optimizer can now leave some of the linearized residual uncanceled. In particular, the endpoint gaps can reopen.

Write $w=(k,x,\beta)$ and let $w_{\mathrm{fit}}$ denote the discrete fit. For a step $p$ at $w$, write
\[
    \ell=r_C(w)+J_C(w)p
\]
for the residual left in the linearized problem. Wherever $J_C$ is invertible, we can bound $\ell$ by comparing the LM step to the undamped step $p_{\mathrm N}=-J_C^{-1}r_C$. The latter cancels the linearized residual exactly, so the minimizing property in \eqref{eq:app-lm-step} gives
\[
    \|\ell\|^2+\mu\|p\|^2\le\mu\|p_{\mathrm N}\|^2.
\]
In particular $\|p\|\le\|p_{\mathrm N}\|$, with equality at $\mu=0$. The normal equations $J_C^\top\ell=-\mu p$ now give
\begin{equation}
    \|\ell\|\le\mu\|J_C^{-1}\|\,\|p_{\mathrm N}\|.
    \label{eq:radau-linear-remainder}
\end{equation}
Thus we can control the effect of damping wherever we can bound the inverse Jacobian and the undamped step.

To compare with Lemma~\ref{lem:radau-undamped}, measure progress by
\[
    E(w)=\tfrac12\left(
      \|W\|_2^2\|\tilde r\|^2+w_c(x-z)^2+w_d(x-y)^2
    \right).
\]
The LM step still uses the original weights $W$. For a common stage scale $W=\omega I$, $E$ is exactly $F_C$. On $\mathcal D$ the endpoint gaps vanish, so the undamped estimate gives
\[
    E^+\le(1-e^{-1})^2E,\qquad (1-e^{-1})^2<1/2.
\]
Away from the fit this gives $E^+<E/2$, leaving room for a small change in the step. At the fit both sides vanish. We therefore first control the iteration near the fit, then ask how it gets there.

\begin{lm}
\label{lem:radau-bounded}
For every compact $K\subset\mathcal D$ there are a neighborhood $\mathcal U_K$ of $K$ in the full space of $(k,x,\beta)$ and constants $\mu_K>0$ and $C_K<\infty$ such that every full joint iteration starting in $\mathcal U_K$ with $0\le\mu_n\le\mu_K$ satisfies
\[
    E_{n+1}\le E_n/2,\qquad
    \|w_n-w_{\mathrm{fit}}\|\le C_K\,2^{-n/2}.
\]
\end{lm}

\begin{proof}
First consider a point close to the fit. Put $d=w-w_{\mathrm{fit}}$. Since $J_C$ is invertible at the fit by Lemma~\ref{lem:radau-undamped}, its inverse stays bounded nearby. The residual vanishes at the fit, so $\|r_C(w)\|=O(\|d\|)$ and hence $\|p_{\mathrm N}\|=O(\|d\|)$.

The exact correction from $w$ to the fit is $-d$. What residual would this correction leave in the linearized problem? Taylor expansion at $w$ gives
\[
    0=r_C(w_{\mathrm{fit}})
      =r_C(w)-J_C(w)d+O(\|d\|^2).
\]
The LM correction leaves $\ell$ instead. Subtracting the two linearized residuals gives
\[
    J_C(w)(d+p)=\ell+O(\|d\|^2).
\]
Using \eqref{eq:radau-linear-remainder} and the bound on the inverse, we obtain
\[
    \|w^+-w_{\mathrm{fit}}\|
      \le C\bigl(\mu+\|d\|\bigr)\|d\|.
\]
Thus the fraction of the error left after one step can be made as small as desired by taking the damping and the starting error small.

Near the fit, $\sqrt E$ and $\|d\|$ bound each other up to fixed factors. Indeed, the residual defining $E$ differs from $r_C$ only by an invertible rescaling of its first two rows, so its Jacobian at the fit is also invertible. Choose $0<c_1\le c_2$ such that
\[
    c_1\|d\|\le\sqrt{E(w)}\le c_2\|d\|
\]
on a small ball about the fit. Shrink the ball and the damping bound until $C(\mu+\|d\|)\le c_1/(\sqrt{2}c_2)$ there. A step then stays in the ball and gives $E^+\le E/2$. The same holds at every subsequent step.

Now start at any $w\in K$. By Lemma~\ref{lem:radau-undamped} the undamped iteration enters the interior of this ball after some finite number $m$ of steps. Before the first such entry each step satisfies $E^+<E/2$.

These are finitely many strict inequalities, including the requirement that the last iterate lie inside the ball. Each iterate depends continuously on the starting point and the damping parameters used so far, since $J_C$ is invertible along the undamped path. Consequently, all these inequalities still hold for starts sufficiently close to $w$ and all sufficiently small choices of the first $m$ damping parameters.

By the same continuity argument we may bound the distance to the fit through step $m$ by some $B_w$. Inside the ball each step leaves at most $1/\sqrt{2}$ of the previous distance. Thus $2^{n/2}\|w_n-w_{\mathrm{fit}}\|\le 2^{m/2}B_w$ for every $n$. Take a finite cover of $K$ by these neighborhoods. Their union gives $\mathcal U_K$, the largest of these bounds gives $C_K$, and the smallest damping bound, including the one for the ball, gives $\mu_K$.
\end{proof}

For $\sigma\le s_0\le S$ with $S$ fixed, the interpolated starting points form a compact subset of $\mathcal D$. Indeed, $x_0=z_0=y$ and
\[
    \xi_0=\frac{2u_0+y}{3},\qquad
    \xi_0-\xi_*=\frac{u_0-(1+\sigma)y}{9/2}>0,
\]
where the inequality follows from $y=u_0R_\sigma$. Lemma~\ref{lem:radau-bounded} therefore gives convergence for each fixed $S$. The difficulty is that $\mu_K$ could decrease as $S$ increases. We want to choose the damping without knowing how large the overestimate will be.

Recall what happened to the two stages in the proof of Corollary~\ref{cor:app-radau-decrease}. The first step multiplied both stage states by the same factor in the large-rate limit. Thus the ratio of the two stage states was unchanged, even though neither stage stayed fixed. We examine this ratio at a general step near the initial trajectory.

\begin{lm}
\label{lem:radau-large}
There is a closed box $\mathcal B$ centered at $(\xi_0/y,y,y)$ in the coordinates $(\xi/z,z,x)$, with $z>0$ and $\xi>\xi_*$ throughout, such that the following estimates hold for all sufficiently large $s$ and sufficiently small $\mu\ge0$. For a full step starting in $\mathcal B$, with $\tau=-p_\beta$,
\[
    |x^+-y|+|z^+-y|\le C\mu,\qquad
    \left|\frac{\xi^+}{z^+}-\frac{\xi}{z}\right|\le\frac{C}{s}.
\]
Moreover,
\[
    \frac12\le\tau\le2,\qquad
    \frac{z^+}{z}=\tau+O(1/s),\qquad E^+\le E/2 .
\]
The bounds are uniform over the box.
\end{lm}

\begin{proof}
To apply \eqref{eq:radau-linear-remainder} we need bounds on $J_C^{-1}$ and $p_{\mathrm N}$. Both the stage residual and its Jacobian grow with $s$. As in the initial step calculation, divide the stage rows by $s$ and remove their fixed weights. With $D_s=\operatorname{diag}(s^{-1}W^{-1},1/\sqrt{w_c},1/\sqrt{w_d})$ this gives
\[
    D_s r_C=
    \begin{pmatrix} V+k/s\\ x-z\\ x-y\end{pmatrix},
    \qquad
    D_sJ_C=
    \begin{pmatrix}
        A+I/s & 0 & V\\
        -b^\top & 1 & 0\\
        0 & 1 & 0
    \end{pmatrix}.
\]
We use this scaling only to bound the inverse and the Newton step.

The scaled Jacobian has a nonsingular limit whenever $z>0$. To see this, suppose $(p_k,p_x,p_\beta)$ is in the nullspace at $1/s=0$. The last two rows give $p_x=0$ and $b^\top p_k=0$. The second component of $Ap_k+Vp_\beta=0$ therefore reads
\[
    0=b^\top p_k+zp_\beta=zp_\beta.
\]
It follows that $p_\beta=0$ and then $p_k=0$ since $A$ is invertible.

Choose a small closed box $\mathcal B$ as in the statement. By compactness, $(D_sJ_C)^{-1}$ stays bounded on this box for large $s$. The same holds for $D_s$ and $D_s r_C$, hence for
\[
    J_C^{-1}=(D_sJ_C)^{-1}D_s,\qquad
    p_{\mathrm N}=-(D_sJ_C)^{-1}D_s r_C.
\]
We conclude that $p$ is bounded and $\ell=O(\mu)$.

The endpoint equations are affine. Thus the last two components of $\ell$ are the actual new endpoint residuals,
\[
    \ell_c=\sqrt{w_c}(x^+-z^+),\qquad
    \ell_d=\sqrt{w_d}(x^+-y).
\]
This proves the first bound. In particular $z^+$ stays bounded away from zero. For the stage rows, the same linearization used in Lemma~\ref{lem:radau-undamped} now gives
\[
    W[k^++s(V^+-\tau V)]=\ell_k,\qquad
    V^+=\tau V+\frac{W^{-1}\ell_k-k^+}{s}=\tau V+O(1/s).
\]
The second component gives $z^+/z=\tau+O(1/s)$. Since $z$ is close to $y$ and $z^+=y+O(\mu)$, we can arrange $1/2\le\tau\le2$ by choosing the box small, $s$ large and $\mu$ small. Subtracting $(\xi/z)z^+$ from $\xi^+$ cancels the common factor $\tau$. Dividing by $z^+$ proves the bound on the change in $\xi/z$.

Finally, $s^+=s e^{-\tau}$, so the old and new stage residuals divided by $s$ are $V+O(1/s)$ and $\tau e^{-\tau}V+O(1/s)$. The endpoint terms stay bounded and $\|V\|\ge z$ is bounded away from zero. Hence
\[
    \frac{E^+}{E}=\tau^2e^{-2\tau}+O(1/s)
       \le e^{-2}+O(1/s)<\frac12
\]
for all sufficiently large $s$.
\end{proof}

We can now see which errors could accumulate. Each step puts $x$ and $z$ within $O(\mu)$ of the observation, regardless of their previous errors in the box. For $\xi/z$ we only know how much the ratio changes in one step. If the initial rate is very large, we may have to add up many such changes. The point is that the same steps that change this ratio also reduce the rate.

\begin{prop}
\label{prop:radau-continued}
In the one-interval problem above, initialize $x_0=y$, $k_0=(y-u_0)\mathbf 1$ and $s_0\ge\sigma$. Take full joint LM steps with damping $\mu_n I$ without resetting the trajectory variables. There exists $\bar\mu>0$, depending only on $u_0,y,W,w_c,w_d$, such that for every sequence $0\le\mu_n\le\bar\mu$,
\[
    (k_n,x_n,s_n)\longrightarrow
    \bigl(-\sigma(I+\sigma A)^{-1}u_0\mathbf 1,\ y,\ \sigma\bigr).
\]
Moreover, when $W=\omega I$, each step satisfies
$F_{C,n+1}\le F_{C,n}/2$.
\end{prop}

\begin{proof}
Let $S$ be large enough for Lemma~\ref{lem:radau-large} to apply. Suppose we start with $s_0\ge S$. For as long as the stage and endpoint variables stay in $\mathcal B$ and the rate stays above the threshold, we have
\[
    \frac1{s_{n+1}}=\frac{e^{\tau_n}}{s_n}
       \ge\frac{e^{1/2}}{s_n}.
\]
Thus the last step taken above the threshold contributes the largest bound on the change in $\xi/z$. For any such first $N$ steps, summing backwards from $1/s_{N-1}\le1/S$ gives
\begin{equation}
    \sum_{n=0}^{N-1}\frac1{s_n}
    \le \frac1S\sum_{j=0}^{N-1}e^{-j/2}
    \le \frac{1}{S(1-e^{-1/2})}.
    \label{eq:radau-sum-rates}
\end{equation}
In particular,
\[
    \left|\frac{\xi_N}{z_N}-\frac{\xi_0}{y}\right|
    \le\frac{C}{S(1-e^{-1/2})}.
\]
The right-hand side is independent of both $N$ and $s_0$.

Increase $S$ if necessary so that $S > e^2\sigma$ and this last bound is smaller than the half-width of $\mathcal{B}$ in $\xi/z$. Choose $\bar\mu$ small enough for Lemma~\ref{lem:radau-large} to apply and for $C\bar\mu$ to be smaller than the half-widths in $z$ and $x$. Since we start at the center of the box, these estimates keep the iterates inside it by induction up to and including the first iterate with $s<S$. We reach such an iterate in finite time since each preceding step reduces the log rate by at least $1/2$.

Where do we enter the bounded region? The last step reduces the log rate by at most two, so the rate on entry satisfies
\[
    \sigma<Se^{-2}\le s<S.
\]
Also $\xi>\xi_*$ throughout the box. Choose $B$ larger than all values of $\xi$ in the box and consider
\[
    K=\{\sigma\le s\le S,\quad \xi_*\le\xi\le B,\quad x=z=y\}
       \subset\mathcal D.
\]
Keeping $s,\xi$ fixed and replacing $x,z$ by $y$ places the entry point in $K$ at a cost of $O(\bar\mu)$ in the joint variables, since $k=A^{-1}(V-u_0\mathbf 1)$. If $s_0<S$, the initialization itself already belongs to $K$.

Now $K$ is fixed. By Lemma~\ref{lem:radau-bounded} it has a neighborhood $\mathcal U_K$ on which convergence holds.
By compactness  we may reduce $\bar\mu$ so that every entry point lies in $\mathcal U_K$ and $\bar\mu\le\mu_K$ (since $K$ is compact and $\mathcal{U}_K$ is open, their boundary separation is positive). This proves convergence from every permitted initialization. Both lemmas give $E_{n+1}\le E_n/2$, which is the stated loss bound when $W=\omega I$.
\end{proof}

For general positive diagonal $W$, the comparison
$F_C\le E\le\operatorname{cond}_2(W)^2F_C$ gives
\[
    F_{C,n}\le\operatorname{cond}_2(W)^2\,2^{-n}F_{C,0}.
\]
The same damping bound works for arbitrarily large initial overestimates.
Here we hold the observation and weights fixed. Under this assumption, changing $h$ or $\rho$ only translates the log rate
$\beta=\log s-\log(h\rho)$ and leaves the step unchanged. Refining the mesh can change the observation at the end of the interval, so the argument gives no uniform bound across refinements.

How many steps does it take to correct the initial overestimate? The bound $\tau_n\ge1/2$ used above already gives at most $1+2\log(s_0/S)$ steps to reach $s<S$ when $s_0\ge S$. We can improve the coefficient by accounting for the motion of the endpoint stage. Recall that the initial log-rate error relative to the discrete fit is $\beta_0-\beta_{\mathrm{fit}}=\log(s_0/\sigma)$.

\begin{cor}
\label{cor:radau-iterations}
Under the assumptions of Proposition~\ref{prop:radau-continued}, let $N_\delta$ be the least $N$ such that $\|w_n-w_{\mathrm{fit}}\|\le\delta$ for all $n\ge N$, where $0<\delta\le1$. Then
\[
    N_\delta\le\log(s_0/\sigma)+2\log_2(1/\delta)+C,
\]
where $C$ is independent of $s_0$, $\delta$ and the damping sequence. For fixed $\delta$, the coefficient of $\log(s_0/\sigma)$ cannot be reduced in a bound valid for all admissible damping sequences.
\end{cor}

\begin{proof}
Suppose $s_0\ge S$ and let $T$ be the first index with $s_T<S$. Each preceding step multiplies the rate by $e^{-\tau}$ and, by Lemma~\ref{lem:radau-large}, multiplies the endpoint stage by $\tau+O(1/s)$. To see how much progress the two changes give together, apply $\log r\le r-1$ to $r=z^+/z$. This gives
\[
    \log\frac{s^+z^+}{sz}
       =-\tau+\log\frac{z^+}{z}
       \le-\tau+\frac{z^+}{z}-1
       =-1+O(1/s).
\]
The terms in $\tau$ cancel. Summing the inequality and using
\eqref{eq:radau-sum-rates} gives
\[
    T\le\log\frac{s_0y}{s_Tz_T}
       +O\left(\sum_{n=0}^{T-1}\frac1{s_n}\right)
      \le\log(s_0/\sigma)+O(1),
\]
since $s_T>\sigma$ and $z_T$ stays bounded away from zero.
For $s_0<S$ take $T=0$.

In both cases $w_T\in\mathcal U_K$. Lemma~\ref{lem:radau-bounded} now gives $\|w_{T+j}-w_{\mathrm{fit}}\|\le C_K2^{-j/2}$.
Thus $2\log_2(1/\delta)+O(1)$ further steps suffice.

To see why the first coefficient cannot be improved, consider the undamped iteration. Lemma~\ref{lem:radau-undamped} gives $\tau_n\le1$, so a step removes at most one unit of log-rate error. Consequently
\[
    N_\delta\ge\beta_0-\beta_{\mathrm{fit}}-\delta
           =\log(s_0/\sigma)-\delta.
\]
\end{proof}

Corollary~\ref{cor:radau-iterations} measures error relative to the discrete fit. How close is this fit to the rate that generated the observation? For exact data $y=u_0e^{-s_*}$ with $s_*=ha_*$, we have
\[
    \frac{d}{ds}(\log R_s+s)
       =-\frac{s^3}{(3-s)(s^2+4s+6)}<0\qquad(0<s<3).
\]
Hence $\sigma<s_*$, so every physical overestimate $a_0\ge a_*$ satisfies $s_0\ge\sigma$. Writing $a_n=s_n/h$ and $a_{\mathrm{fit}}=\sigma/h$ gives
\[
    |a_n-a_*|\le
    \underbrace{|a_n-a_{\mathrm{fit}}|}_{\text{optimization error}}+
    \underbrace{|a_{\mathrm{fit}}-a_*|}_{\text{discretization error}}.
\]
For each fixed $h$ the optimization error vanishes as $n\to\infty$. To evaluate the remaining error, hold $a_*$ fixed and let $h\to0$. Expanding $\log R_\sigma=-s_*$ gives $\sigma=s_*-s_*^4/72+O(s_*^5)$, so
\begin{equation}
    \lim_{n\to\infty}|a_n-a_*|
    =\frac{s_*-\sigma}{h}
    =\frac{a_*^4}{72}h^3+O(h^4)
    \qquad(h\to0).
    \label{eq:app-radau-discretization-error}
\end{equation}
Thus, further optimization at fixed $h$ cannot remove the bias introduced by fitting the exact observation with a single Radau IIA step.

\subsection{Identifying Fast Modes}\label{app:theory-identification}

Even perfect state and derivative fits can leave a fast eigenvalue undetermined. The issue can arise inside the production rate form itself. Indeed for $a > 1$, consider the following example two dimensional family of systems
\[
x' = -x, \qquad y' = (a-1)x - ay, 
\]
with $x(0) = y(0) = 1$. The production and rate terms are
\[
P(x,y) = \begin{pmatrix} 0 \\ (a-1)x \end{pmatrix}, \qquad R(x,y) = \begin{pmatrix} -1 \\ -a \end{pmatrix}
\]
Writing \(z=y-x\) gives \(z'=-az\) with \(z(0)=0\). Hence every member of the family produces the same trajectory \(x(t)=y(t)=e^{-t}\) and the same derivatives along it. The Jacobian is
\[
J_a=
\begin{pmatrix}
-1&0\\
a-1&-a
\end{pmatrix},
\]
with eigenvalues \(-1\) and \(-a\). Along the observed line \(x=y\), the \(a\)-dependent production and destruction terms cancel exactly. The observations therefore leave the transverse decay rate \(a\) entirely undetermined.

To see what information is missing, perturb the initial condition to \(y(0)=1+q\), keeping \(x(0)=1\). Then
\[
y(t)=e^{-t}+qe^{-at},
\qquad
\partial_{\log a}y(t)=-atqe^{-at}.
\]
For known \(q\ne0\), an exact observation at any \(t>0\) determines \(a\). The sensitivity has maximal magnitude \(|q|/e\) at \(t=1/a\) and decays thereafter, so small excitation or observations taken after the fast transient make recovery sensitive to noise. Thus we see that agreement with the vector-field along an observed trajectory does not determine its derivatives in transverse directions. Consequently, even perfect trajectory and derivative fits provide no general guarantee of spectral recovery. 

\subsection{Training Complexity}\label{app:collocation-complexity}

Let $d$ be the state dimension, $M$ the number of mesh intervals, $N$ the number of observation times, and $p$ the number of network parameters. With two Radau stages per interval, the collocation problem has $d(M+1) + 2dM + p = 3dM + d + p$ unknowns and $3dM + dN$ residuals. Since the mesh contains every observation time, $N \le M+1$, so the number of residuals is $O(dM)$. Each LM iteration evaluates the residual Jacobian and performs a linear solve; with a dense solver this costs $O((dM+p)^3)$ per iteration. Mesh refinement increases $M$, by up to a factor of $48$ over the observation intervals, so the per-iteration cost grows across refinement rounds.

\section{Problems}\label{app:problems}
\subsection{VDPOL}
\citep{pol1926lxxxviii}, with $(u_1,u_2) = (x,\dot{x})$, named VDPOL in \citet{Hairer96}:
\begin{equation}
  \dot{u}_1 = u_2, \qquad
  \dot{u}_2 = \mu\,(1-u_1^2)\,u_2 - u_1 ,
\end{equation}
$\mathbf{u}(0) = (2,\,0)^\top$, $t \in [0,\,200]$. We use $\mu = 100$.

This problem models an oscillator. For large $\mu$ and when $|u_1| > 1$, $\mu(1-u_1^2)$ is negative and of order $\mu$, so perturbations of $u_2$ decay within a time of order $1/\mu$. However, the solution varies on a time scale of order $\mu$. Therefore, these time scales differ by a factor of order $\mu^2$, making the problem stiff. 

\begin{figure}[!htbp]
  \centering
  \includegraphics[width=0.7\linewidth,height=0.3\textheight,keepaspectratio]{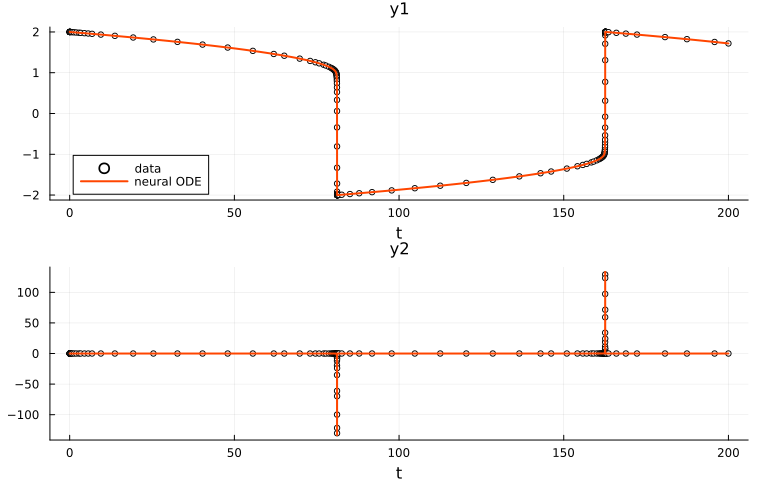}
  \caption{VDPOL: observed data and neural ODE fit for both state components. (StiffNet + Derivative Matching + Collocation)}
  \label{fig:app-vanderpol}
\end{figure}

\subsection{ROBER}
\citep{robertson1966}, named ROBER in \citet{Hairer96}:
\begin{equation}
  \begin{aligned}
    \dot{y}_1 &= -k_1 y_1 + k_3 y_2 y_3, \\
    \dot{y}_2 &= \phantom{-}k_1 y_1 - k_2 y_2^2 - k_3 y_2 y_3, \\
    \dot{y}_3 &= \phantom{-}k_2 y_2^2 ,
  \end{aligned}
\end{equation}
$(k_1,k_2,k_3) = (0.04,\ 3\times10^7,\ 10^4)$,
$\mathbf{y}(0) = (1,0,0)^\top$, $t \in [10^{-6},\,10^{3}]$.
The rate constants span nine orders of magnitude. The production rate $k_1 y_1$ is small compared to $y_1$ and $y_3$, so these species change slowly, but it is large compared with $y_2$ itself. Therefore, $y_2$ changes many orders of magnitude faster than the other species, which makes the
problem stiff. 

\begin{figure}[!htbp]
  \centering
  \includegraphics[width=0.7\linewidth,height=0.35\textheight,keepaspectratio]{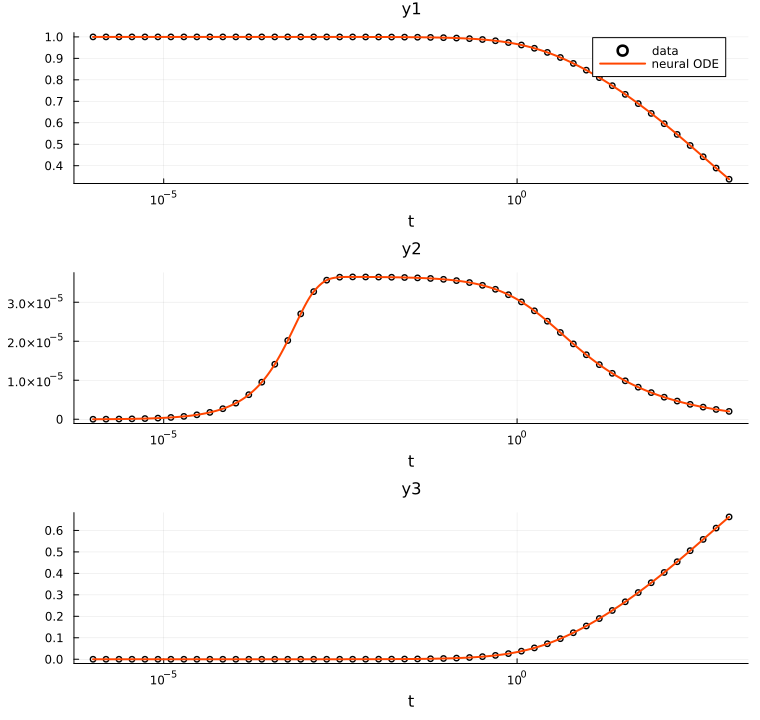}
  \caption{ROBER: observed data and neural ODE fit for all three species on a logarithmic time axis. (StiffNet + Derivative Matching + Collocation)}
  \label{fig:app-rober}
\end{figure}

\subsection{OREGO}
Oregonator \citep{field1974oscillations}, in the scaled form of
\citet{Hairer96}:
\begin{equation}
  \begin{aligned}
    \dot{y}_1 &= s\,\bigl(y_2 + y_1(1 - q\,y_1 - y_2)\bigr), \\
    \dot{y}_2 &= \tfrac{1}{s}\,\bigl(y_3 - (1+y_1)\,y_2\bigr), \\
    \dot{y}_3 &= w\,(y_1 - y_3),
  \end{aligned}
\end{equation}
$s = 77.27$, $q = 8.375\times10^{-6}$, $w = 0.161$,
$\mathbf{y}(0) = (1,2,3)^\top$, $t \in [0,\,180]$.
The factor $s$ in the first equation makes perturbations of $y_1$ decay quickly, while $y_2$ and $y_3$, scaled by $1/s$ and $w$ evolve slowly. This separation of time scales makes the problem stiff. 

\begin{figure}[!h]
  \centering
  \includegraphics[width=0.7\linewidth,height=0.35\textheight,keepaspectratio]{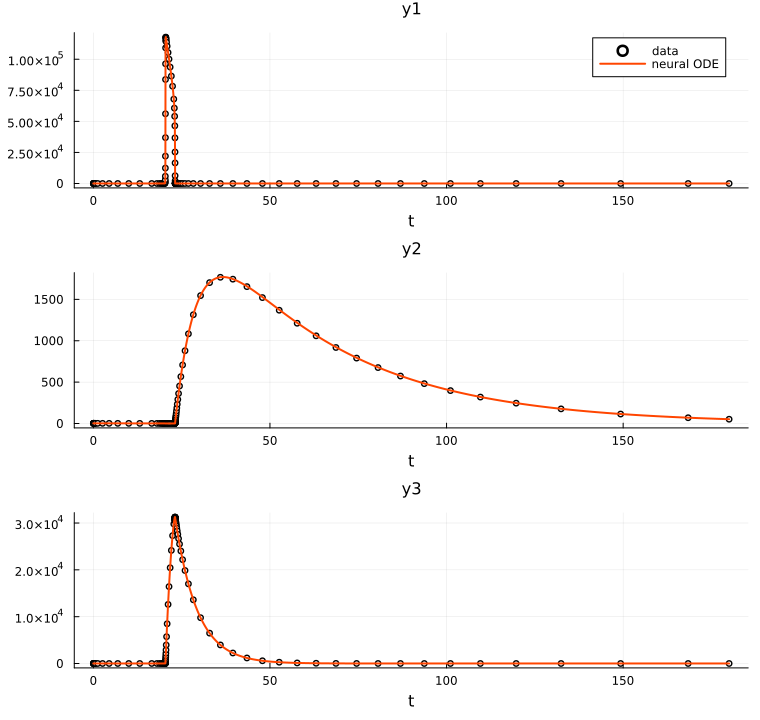}
  \caption{OREGO: observed data and neural ODE fit for all three species. (StiffNet + Derivative Matching + Collocation)}
  \label{fig:app-orego}
\end{figure}

\subsection{HIRES}
\citep{schfer1975approach}, with parameters and name from \citet{Hairer96}:
\begin{equation}
  \begin{aligned}
    \dot{y}_1 &= -1.71\,y_1 + 0.43\,y_2 + 8.32\,y_3 + 0.0007, \\
    \dot{y}_2 &= \phantom{-}1.71\,y_1 - 8.75\,y_2, \\
    \dot{y}_3 &= -10.03\,y_3 + 0.43\,y_4 + 0.035\,y_5, \\
    \dot{y}_4 &= \phantom{-}8.32\,y_2 + 1.71\,y_3 - 1.12\,y_4, \\
    \dot{y}_5 &= -1.745\,y_5 + 0.43\,y_6 + 0.43\,y_7, \\
    \dot{y}_6 &= -280\,y_6 y_8 + 0.69\,y_4 + 1.71\,y_5 - 0.43\,y_6 + 0.69\,y_7, \\
    \dot{y}_7 &= \phantom{-}280\,y_6 y_8 - 1.81\,y_7, \\
    \dot{y}_8 &= -280\,y_6 y_8 + 1.81\,y_7 ,
  \end{aligned}
\end{equation}
$\mathbf{y}(0) = (1,\,0,\,0,\,0,\,0,\,0,\,0,\,0.0057)^\top$,
$t \in [0,\,321.8122]$.
This system of 8 species contains reactions that act on time scales far shorter than the interval length, and this mismatch is the source of its stiffness. 

\begin{figure}[!b]
  \centering
  \includegraphics[width=0.6\linewidth,height=0.6\textheight,keepaspectratio]{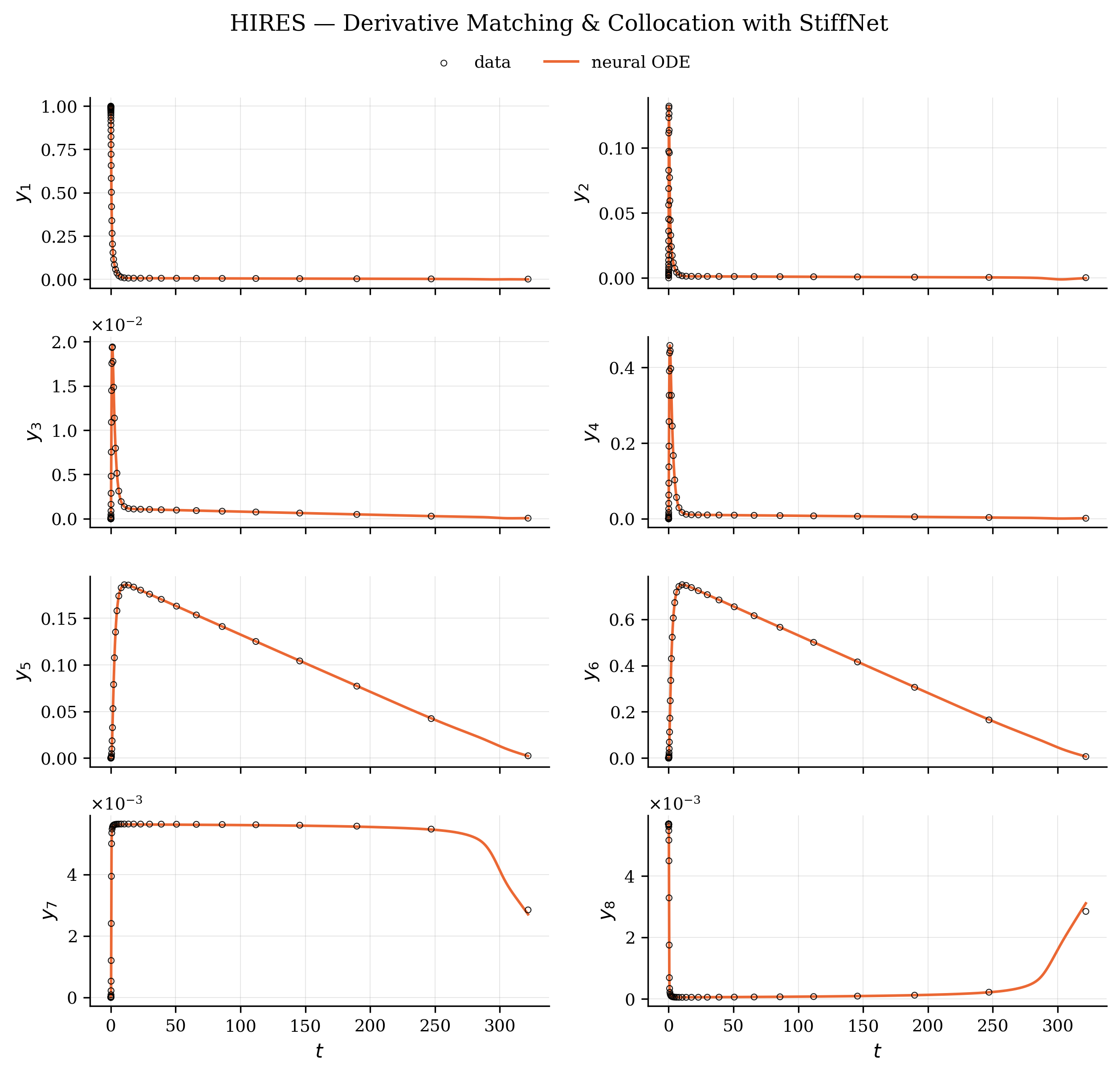}
  \caption{HIRES: observed data and neural ODE fit for all eight species. (StiffNet + Derivative Matching + Collocation)}
  \label{fig:app-hires}
\end{figure}

\subsection{Davis--Skodje}
\citep{davis1999geometric}:
\begin{equation}
  \dot{y}_1 = -y_1,
  \qquad
  \dot{y}_2 = -\gamma\, y_2
    + \frac{(\gamma-1)\,y_1 + \gamma\, y_1^2}{(1+y_1)^2},
  \qquad \gamma = \varepsilon^{-1} .
\end{equation}
$\varepsilon$ can be varied for stiffness, $\mathbf{y}(0) = (1,2)^\top$, $t \in [0,\,15]$. We use $\epsilon = 0.01$.
This classic example is stiff for small $\varepsilon$ because the second coordinate decays at rate $1/\varepsilon$, while the first decays at rate 1. 

\begin{figure}[!htbp]
  \centering
  \includegraphics[width=0.7\linewidth,height=0.3\textheight,keepaspectratio]{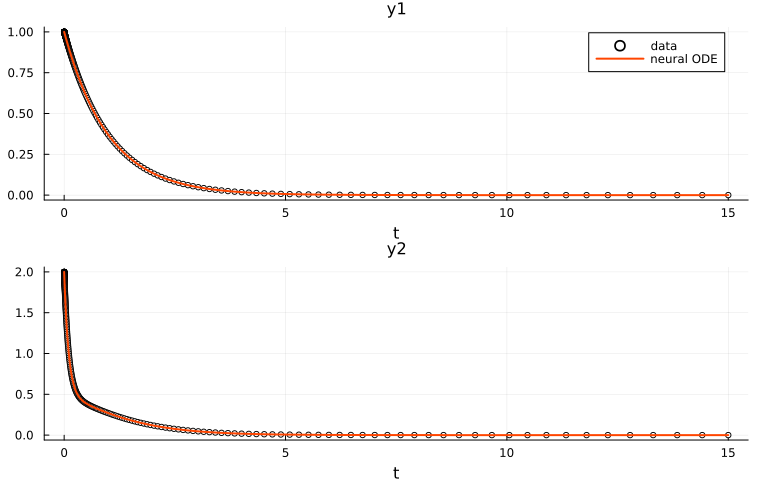}
  \caption{Davis--Skodje: observed data and neural ODE fit for both state components. (StiffNet + Derivative Matching + Collocation)}
  \label{fig:app-davis-skodje}
\end{figure}

\subsection{POLLU}
\citep{verwer1994gaussseidel}, with $r_j$ in Table~\ref{tab:pollu-rates}
and $k_j$ in Table~\ref{tab:pollu-k}:
\begin{equation}
  \begin{aligned}
    \dot{y}_{1}  &= -r_1 - r_{10} - r_{14} - r_{23} - r_{24}
                    + r_2 + r_3 + r_9 + r_{11} + r_{12} + r_{22} + r_{25}, \\
    \dot{y}_{2}  &= -r_2 - r_3 - r_9 - r_{12} + r_1 + r_{21}, \\
    \dot{y}_{3}  &= -r_{15} + r_1 + r_{17} + r_{19} + r_{22}, \\
    \dot{y}_{4}  &= -r_2 - r_{16} - r_{17} - r_{23} + r_{15}, \\
    \dot{y}_{5}  &= -r_3 + 2r_4 + r_6 + r_7 + r_{13} + r_{20}, \\
    \dot{y}_{6}  &= -r_6 - r_8 - r_{14} - r_{20} + r_3 + 2r_{18}, \\
    \dot{y}_{7}  &= -r_4 - r_5 - r_6 + r_{13}, \\
    \dot{y}_{8}  &= \phantom{-}r_4 + r_5 + r_6 + r_7, \\
    \dot{y}_{9}  &= -r_7 - r_8, \\
    \dot{y}_{10} &= -r_{12} + r_7 + r_9, \\
    \dot{y}_{11} &= -r_9 - r_{10} + r_8 + r_{11}, \\
    \dot{y}_{12} &= \phantom{-}r_9, \\
    \dot{y}_{13} &= -r_{11} + r_{10}, \\
    \dot{y}_{14} &= -r_{13} + r_{12}, \\
    \dot{y}_{15} &= \phantom{-}r_{14}, \\
    \dot{y}_{16} &= -r_{18} - r_{19} + r_{16}, \\
    \dot{y}_{17} &= -r_{20}, \\
    \dot{y}_{18} &= \phantom{-}r_{20}, \\
    \dot{y}_{19} &= -r_{21} - r_{22} - r_{24} + r_{23} + r_{25}, \\
    \dot{y}_{20} &= -r_{25} + r_{24} .
  \end{aligned}
\end{equation}
$\mathbf{y}(0) = \mathbf{0}$ except
$y_2 = 0.2$, $y_4 = 0.04$, $y_7 = 0.1$, $y_8 = 0.3$,
$y_9 = 0.01$, $y_{17} = 0.007$; $t \in [0,\,60]$.
Species such as $y_3$ and $y_{16}$ are removed at rates up to order $10^{12}$ while others evolve over the full interval. 
\begin{table}[t]
  \centering
  \caption{Reaction rates for the POLLU problem.}
  \label{tab:pollu-rates}
  \begin{tabular}{@{}llll@{}}
    \toprule
    $r_1 = k_1 y_1$        & $r_8  = k_8 y_9 y_6$      & $r_{15} = k_{15} y_3$        & $r_{22} = k_{22} y_{19}$      \\
    $r_2 = k_2 y_2 y_4$    & $r_9  = k_9 y_{11} y_2$   & $r_{16} = k_{16} y_4$        & $r_{23} = k_{23} y_1 y_4$     \\
    $r_3 = k_3 y_5 y_2$    & $r_{10} = k_{10} y_{11} y_1$ & $r_{17} = k_{17} y_4$     & $r_{24} = k_{24} y_{19} y_1$  \\
    $r_4 = k_4 y_7$        & $r_{11} = k_{11} y_{13}$  & $r_{18} = k_{18} y_{16}$     & $r_{25} = k_{25} y_{20}$      \\
    $r_5 = k_5 y_7$        & $r_{12} = k_{12} y_{10} y_2$ & $r_{19} = k_{19} y_{16}$  &                               \\
    $r_6 = k_6 y_7 y_6$    & $r_{13} = k_{13} y_{14}$  & $r_{20} = k_{20} y_{17} y_6$ &                               \\
    $r_7 = k_7 y_9$        & $r_{14} = k_{14} y_1 y_6$ & $r_{21} = k_{21} y_{19}$     &                               \\
    \bottomrule
  \end{tabular}
\end{table}

\begin{table}[t]
  \centering
  \caption{Rate constants for the POLLU problem.}
  \label{tab:pollu-k}
  \begin{tabular}{@{}lllll@{}}
    \toprule
    $k_1 = 0.35$              & $k_6    = 1.5\times10^{4}$   & $k_{11} = 2.2\times10^{-2}$  & $k_{16} = 3.5\times10^{-4}$  & $k_{21} = 2.1$                \\
    $k_2 = 26.6$              & $k_7    = 1.3\times10^{-4}$  & $k_{12} = 1.2\times10^{4}$   & $k_{17} = 1.75\times10^{-2}$ & $k_{22} = 5.78$               \\
    $k_3 = 1.23\times10^{4}$  & $k_8    = 2.4\times10^{4}$   & $k_{13} = 1.88$              & $k_{18} = 1.0\times10^{8}$   & $k_{23} = 4.74\times10^{-2}$  \\
    $k_4 = 8.6\times10^{-4}$  & $k_9    = 1.65\times10^{4}$  & $k_{14} = 1.63\times10^{4}$  & $k_{19} = 4.44\times10^{11}$ & $k_{24} = 1.78\times10^{3}$   \\
    $k_5 = 8.2\times10^{-4}$  & $k_{10} = 9.0\times10^{3}$   & $k_{15} = 4.8\times10^{6}$   & $k_{20} = 1.24\times10^{3}$  & $k_{25} = 3.12$               \\
    \bottomrule
  \end{tabular}
\end{table}

\begin{figure}[!htbp]
  \centering
  \includegraphics[width=\linewidth,height=0.45\textheight,keepaspectratio]{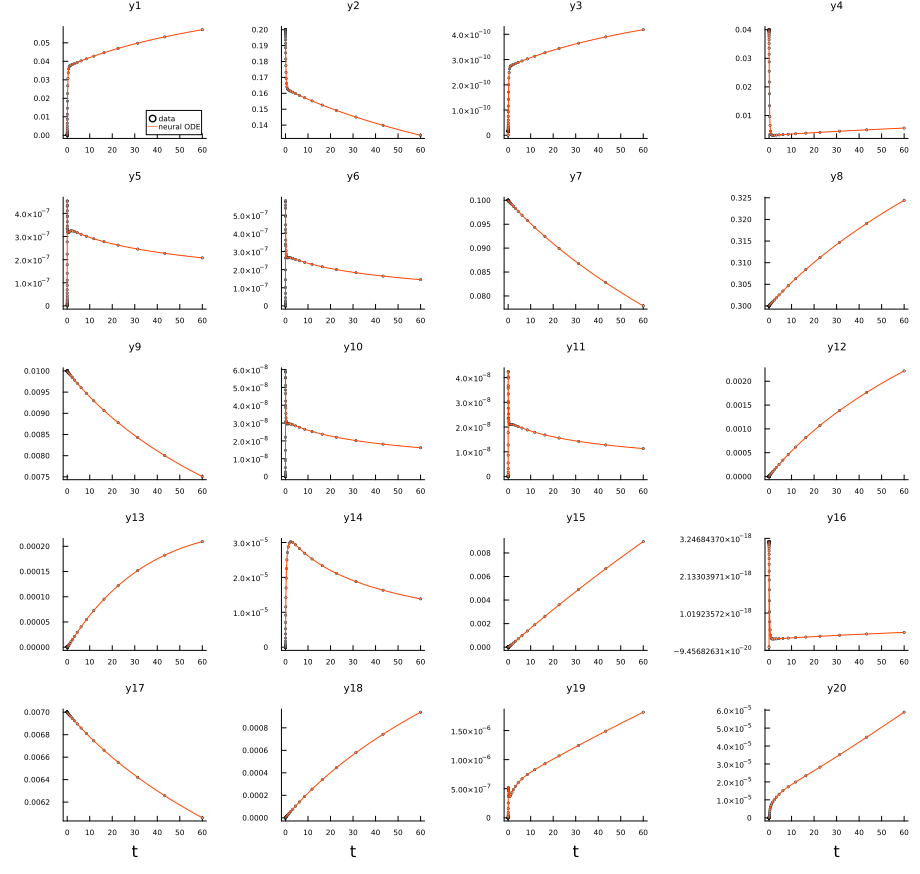}
  \caption{POLLU: observed data and neural ODE fit for all twenty species. (StiffNet + Derivative Matching + Collocation)}
  \label{fig:app-pollu}
\end{figure}

\subsection{Quantifying stiffness}\label{app:stiffness}

To measure how stiff each benchmark is, we compute the stiffness indicator of
\citet{sderlind2014stiffness} along its solution. For the Jacobian $J$ of
the vector-field, let $m_2[J]$ and $M_2[J]$ be the smallest and largest eigenvalues of
$(J+J^\top)/2$, and set $\sigma[J]=(m_2[J]+M_2[J])/2$. When $\sigma<0$, an explicit
method generally cannot take steps much longer than $\Delta t=-1/\sigma$ while remaining stable. The stiffness factor $T/\Delta t$ compares this limit with the length $T$ of the integration interval, and $T/\Delta t\gg 1$ implies stiffness.
Table~\ref{tab:stiffness} reports these quantities at the stiffest point of each
solution.

\begin{table}[h]
\caption{Stiffness indicator at the stiffest point of each reference solution
\citep{sderlind2014stiffness}, with $\Delta t=-1/\sigma_{\min}$ and unscaled states.}
\label{tab:stiffness}
\centering
\begin{tabular}{lcc}
\toprule
Problem & $\sigma_{\min}$ & $T/\Delta t$ \\
\midrule
Van der Pol ($\mu=100$) & $-150$ & $3.01 \times 10^{4}$ \\
ROBER & $-3.38 \times 10^{3}$ & $3.38 \times 10^{6}$ \\
OREGO & $-6.83 \times 10^{4}$ & $1.23 \times 10^{7}$ \\
HIRES & $-106$ & $3.40 \times 10^{4}$ \\
Davis--Skodje ($\varepsilon=0.01$) & $-50.5$ & $758$ \\
POLLU & $-2.22 \times 10^{11}$ & $1.33 \times 10^{13}$ \\
\bottomrule
\end{tabular}
\end{table}

All benchmarks have $T/\Delta t \gg 1$, so all are substantially stiff. 

\section{Architecture Details}\label{app:architecture}
\subsection{Complete parameterization}\label{app:complete-param}
We don't pass in raw state values $u$ directly into the neural network. Rather, we pass in normalized and scaled inputs:
\[
    \hat{u} = \frac{u - y_{mid}}{y_{scale}}
\]
Note that we include the following safeguard 
\[
y_{\mathrm{scale}}
=
\max\left(
y_{\max}-y_{\min},
10^{-12}\max(|y_{\max}|,|y_{\min}|),
\operatorname{floatmin}()
\right).
\]

We additionally construct a second representation that helps compress large orders of magnitude
\[
    z = \frac{\operatorname{asinh}(u/\chi)}{Z_{norm}}
\]
where
\[
u_{\max}
=
\max\left(
\max_i |y_i|,
10^{-30}
\right),
\]
and
\[
\chi = 10^{-3}u_{\max},
\qquad
Z_{\mathrm{norm}}=\operatorname{asinh}(10^3).
\]
The input to the network is the concatenation
\[
\phi(u)
=
\begin{bmatrix}
\hat{u}\\
z
\end{bmatrix},
\]

We pass the resulting vector into our neural network, which uses $\operatorname{tanh}$ activation functions and has two output heads. 

Although our architecture is 
\[
    \underbrace{\kappa\ast\sinh(\alpha)}_{\text{production}} -
    \underbrace{
    \rho\ast\exp(\beta)\ast u}_{\text{state-proportional}}.
\]
$\alpha$ and $\beta$ are not the raw outputs of the network, but they are bounded.
Define
\[
s
=
\max\left(
\max_i
\left|
\frac{y_{i+1}-y_i}{t_{i+1}-t_i}
\right|,
10^{-30}
\right).
\]
Also define
\[
\kappa = 10^{-3}s,
\qquad
a_{\max}=\operatorname{asinh}(3\times10^5).
\]
The raw output of the production head, $p_{\alpha}$ is bounded according to
\[
\alpha
=
a_{\max}
\tanh\left(
\frac{p_{\alpha}}{a_{\max}}
\right),
\]
and the resulting production term is
\[
P(u)
=
\kappa\sinh(\alpha).
\]
Note that since $\operatorname{tanh}$ $\in (-1,1)$, $\alpha \in (-a_{max}, a_{max})$, so this term serves as a bound for what can be passed into the $\operatorname{sinh}$ function so that large magnitudes do not explode. 

For the state-proportional term, we define the following scaling term:
\[
\rho
=
\frac{s}{
\max\left(
y_{\mathrm{scale}},
10^{-12}u_{\max},
\operatorname{floatmin}()
\right)
}.
\]
We define a maximum rate from the observed time points so that we don't output arbitrarily large rates that are not justified in the data
\[
r_{\max}
=
\frac{10}{
\min_i(t_{i+1}-t_i)
},
\]
and we also provide a bound for the state-proportional head
\[
g_{\max}
=
\operatorname{clamp}\left(
\operatorname{asinh}\left(\frac{r_{\max}}{\rho}\right),
1,
\operatorname{asinh}(10^6)
\right).
\]
Note that we want to bound $p_{\mathrm{rate}}$ so that the state-proportional head can only move by the maximum allowed rate. Therefore, the $g_{\mathrm{max}}$ stems from the fact that we want $\rho\operatorname{sinh}(g_{\mathrm{max}}) = r_{\mathrm{max}}$, so we reach $g_{\mathrm{max}} = \operatorname{asinh}(\frac{r_{\mathrm{max}}}{\rho})$, before the numerical clamp.  

The raw output of the state-proportional head, $p_{\mathrm{rate}}$ is bounded according to
\[
c
=
g_{\max}
\tanh\left(
\frac{p_{\mathrm{rate}}}{g_{\max}}
\right).
\]

For the guaranteed-damping form we set \(\beta=c\), and for the signed
form we set \(\gamma=c\). Thus,
\[
f_\theta(u)
=
P(u)-\rho\exp(\beta(u))u
\]
for the guaranteed form, and
\[
f_\theta(u)
=
P(u)+\rho\sinh(\gamma(u))u
\]
for the signed form. (see below for description of signed vs guaranteed). 

\subsection{Signed vs. Guaranteed form}\label{app:signed-guaranteed}
The state-proportional arm can take either of the following forms (the neural network outputs either $\gamma$ or $\beta$ depending on the form):
\[
\text{signed:}
\qquad
\rho\ast\sinh(\gamma(u))\ast u,
\]
\[
\text{guaranteed damping:}
\qquad
-\rho\ast\exp(\beta(u))\ast u.
\]

For all problems except VDPOL, we use the guaranteed form
\[
-\rho\ast\exp(\beta(u))\ast u,
\]
because $\rho>0$ and $\exp(\beta)>0$. This term therefore always points toward zero, damping the system and helping prevent divergence during rollout. For VDPOL, both damping and amplification are needed, so we instead use the signed form
\[
\rho\ast\sinh(\gamma(u))\ast u.
\]

\subsection{Initialization}\label{app:init}

For the rate head of the neural network, we overwrite the bias to $-1$ for the signed form and $-6$ for the guaranteed form, initially biasing the state-proportional term toward damping.
We also included a Glorot~\cite{glorot2010understanding} uniform initialization, which samples each dense-layer weight from
\[
W\sim
\mathcal{U}\left(
-\sqrt{\frac{6}{n_{\mathrm{in}}+n_{\mathrm{out}}}},
\sqrt{\frac{6}{n_{\mathrm{in}}+n_{\mathrm{out}}}}
\right),
\]
with biases initialized to zero. When not using Glorot initialization, our model uses Lux's~\cite{pal2023efficient,pal2023lux} default initializer. We use the Xoshiro random-number generator to initialize our model, which takes in an experiment seed that we vary across runs. 

\subsection{Network dimensions and parameter counts}
\label{app:params}

The StiffNet's width is set per problem, and the MLP and Kim21-scaled widths are then chosen so
their parameter counts match StiffNet's as closely as the integer width allows. Depth is fixed per architecture: the Kim21 follows \cite{Kim21}, using the recommended deeper network.

\begin{table}[h]
\centering
\caption{Trainable parameter count $P$ for each architecture. Width is the number of
nodes per hidden layer and $d$ is the dimension of each system.}
\begin{tabular}{lc rr rr rr}
\toprule
& & \multicolumn{2}{c}{StiffNet} & \multicolumn{2}{c}{MLP}
  & \multicolumn{2}{c}{Kim21} \\
\cmidrule(lr){3-4}\cmidrule(lr){5-6}\cmidrule(lr){7-8}
Problem & States $d$ & width & $P$ & width & $P$ & width & $P$ \\
\midrule
Van der Pol   & 2  & 12 &  268 & 14 &  282 &  7 &  317 \\
Davis--Skodje & 2  & 12 &  268 & 14 &  282 &  7 &  317 \\
ROBER         & 3  & 12 &  318 & 15 &  348 &  7 &  332 \\
OREGO         & 3  & 16 &  486 & 19 &  516 &  9 &  516 \\
HIRES         & 8  & 16 &  816 & 21 &  827 & 11 &  855 \\
POLLU         & 20 & 32 & 4744 & 40 & 4940 & 40 & 4940 \\
\midrule
Hidden layers & & \multicolumn{2}{c}{2 (POLLU: 3)} & \multicolumn{2}{c}{2 (POLLU: 3)}
                & \multicolumn{2}{c}{6 (POLLU: 3)} \\
\bottomrule
\end{tabular}
\end{table}


\subsection{Sampling Details} 
\label{app:sampling}

\begin{table}[h]
\caption{Number of observations across problems. Adaptive observations are the steps of a stiff solver on the reference solution. Test observations extend the training interval for extrapolation.}
\label{tab:sampling}
\centering
\begin{tabular}{llcrcr}
\toprule
& & \multicolumn{2}{c}{Training} & \multicolumn{2}{c}{Test} \\
\cmidrule(lr){3-4}\cmidrule(lr){5-6}
Problem & Sampling & Interval & Points & Interval & Points \\
\midrule
VDPOL ($\mu=100$) & adaptive (Kvaerno5) & $[0,\,200]$ & 151 & $(200,\,400]$ & 302 \\
ROBER & log-spaced & $[10^{-6},\,10^{3}]$ & 50 & $(10^{3},\,10^{12}]$ & 100 \\
OREGO & adaptive (Rodas5) & $[0,\,180]$ & 112 & $(180,\,360]$ & 224 \\
HIRES & log-spaced & $[0,\,321.8]$ & 50 & $(321.8,\,643.6]$ & 100 \\
Davis--Skodje ($\varepsilon=0.01$) & log-spaced & $[0,\,15]$ & 300 & $(15,\,30]$ & 600 \\
POLLU & log-spaced & $[0,\,60]$ & 50 & $(60,\,120]$ & 100 \\
\bottomrule
\end{tabular}
\end{table}

\section{Training Details}\label{app:training}
\subsection{Derivative-matching details}\label{app:deriv-matching}

Before the derivative matching stage, we estimate target derivatives directly from the observed data using a three-point finite-difference formula. 

We also mask extremely sharp derivatives to prevent divergence. For each data point, let
\[
a
=
\left|
\frac{Y_{j}-Y_{j-1}}{t_j-t_{j-1}}
\right|,
\qquad
b
=
\left|
\frac{Y_{j+1}-Y_j}{t_{j+1}-t_j}
\right|.
\]
We exclude the derivative from the objective when
\[
\frac{\max(a,b)}
{\max(\min(a,b),10^{-300})}
>100.
\]
This prevents bad finite-difference estimates from ruining the objective. 

We run derivative matching using the Adam optimizer for a fixed $30000$ iterations for POLLU and $10000$ iterations on all other benchmarks. The learning rate is defined as follows: $10^{-2}$ for the first $34\%$ of iterations, $3\times10^{-3}$ for the next $25\%$, $10^{-3}$ for the next $25\%$, and $3\times10^{-4}$ for the final $16\%$ of iterations. 

\subsection{Radau IIA discretization and residuals}\label{app:radau-residuals}
We include a normalized version of the states during optimization
\[
    \hat{U} = \frac{U}{y_{scale}}
\]
As opposed to the traditional method of including collocation stage derivatives in the optimization problem, we include normalized state increments. Specifically, for collocation intervals of width $h$,
\[
    \hat{K} \approx \frac{h}{y_{scale}}f_{\theta}
\]
Intuitively, $\hat{K}$ can be thought of as the fraction of each coordinate's range covered within that interval. Comparing normalized increments is fit for stiff systems because different coordinates can have derivatives on different orders of magnitude within an interval. 
Therefore, for each coordinate $j$, the first set of expressions in our collocation residual is
\[
\hat{K}_j
-
\frac{h}{y_{\mathrm{scale},j}}
f_{\theta,j}
, \forall j
\]
The next set of expressions we include in the collocation residual ensure continuity; we require that the change between adjacent collocation nodes must agree with the change predicted by the Radau stages
\[
\hat{U}_{i+1}
-
\hat{U}_{i}
-
\sum_{s=1}^{2} b_s \hat{K}_{i,s}
\]
where $b_s$ are the Radau IIA weights. 

The final set of expressions in the residual enforces our predicted trajectory to equal normalized observations 
\[
\hat{U}(t_r)
-
\frac{y_r}{y_{\mathrm{scale}}}
=
0,
\qquad \forall r.
\]
where $y_r$ are the true data.
\subsection{Collocation initialization}\label{app:collocation-init}

To initialize our mesh, for each observation interval \(j\), we compute the largest normalized change in state
\[
J
=
\max_c
\frac{|y_{c,j+1}-y_{c,j}|}{y_{\mathrm{scale},c}}.
\]
We then create $n_j$ subdivisions in that interval, where 
\[
n_j
=
\operatorname{clamp}
\left(
10J,
1,
8
\right).
\]
Therefore, intervals with larger changes in state receive a larger initial mesh.

We arrive at an initial guess for the state values, $U_0$, through linear interpolation of the data points. 

We initialize the Radau stage increments on the intervals using the normalized change between its surrounding nodes state values,
\[
K^0_i
=
\frac{U_{0,i+1}-U_{0,i}}
{y_{\mathrm{scale}}}.
\]

Finally, we scale the stage residuals separately for each state coordinate. We define
\[
\hat{k}_c
=
\max\left(
10^{-2}\max_i |K^0_{c,i}|,
10^{-12}
\right).
\]
If the unscaled stage residual for coordinate \(c\) is
\[
R_c
=
\hat{K}_c
-
\frac{h}{y_{\mathrm{scale},c}}f_{\theta,c},
\]
we instead use
\[
\frac{R_c}{\hat{k}_c}.
\]
Therefore, all coordinates contribute appropriately to the loss in the residual.

\subsection{Adaptive mesh refinement and selection}\label{app:refinement}
After each nonlinear least squares solve of the collocation residual, we sum the squared errors of the continuity and the stage residuals within each interval. (Note, we don't include observation residuals in this error). Let this error be \(E_j\), and we refine all intervals such that
\[
E_j > 0.4\max_k E_k.
\]
For each selected interval, we double its number of subdivisions, up to a maximum of \(48\). Each Levenberg-Marquardt solve is capped at $150$ iterations. 

After this refinement process, we again repeat the collocation process by interpolating the original observations, constructing stage increments, and reusing network parameters from the previous refinement round. 

Note, after all the rounds of refinement, we return the parameters with the lowest rollout error, and this is not always those from the final collocation round.

\subsection{Shooting Details}
We train single shooting with Adam (learning rate $5\times10^{-3}$) for $1000$ iterations, differentiating through the solver with forward-mode automatic differentiation. Solvers and tolerances are given in Table \ref{tab:shooting-solvers}. 
\begin{table*}[h]
\centering
\caption{Solvers and tolerances used for single-shooting training.}
\label{tab:shooting-solvers}
\begin{tabular}{llcc}
\toprule
Problem & Solver & Absolute tol. & Relative tol. \\
\midrule
VDPOL ($\mu = 100$)          & Kvaerno5 & $10^{-7}$  & $10^{-7}$  \\
ROBER                        & Rodas5   & $10^{-10}$ & $10^{-10}$ \\
OREGO                        & Rodas5   & $10^{-10}$ & $10^{-8}$  \\
HIRES                        & Rodas5   & $10^{-10}$ & $10^{-8}$  \\
Davis--Skodje ($\varepsilon = 0.01$) & Rodas5P  & $10^{-10}$ & $10^{-8}$  \\
POLLU                        & Rodas5   & $10^{-25}$ & $10^{-10}$ \\
\bottomrule
\end{tabular}
\end{table*}

\section{Additional Experimental Results}\label{app:additional-results}

\subsection{Spectral Fits}

\begin{figure}[H]
    \centering
    \includegraphics[width=0.80\linewidth]
        {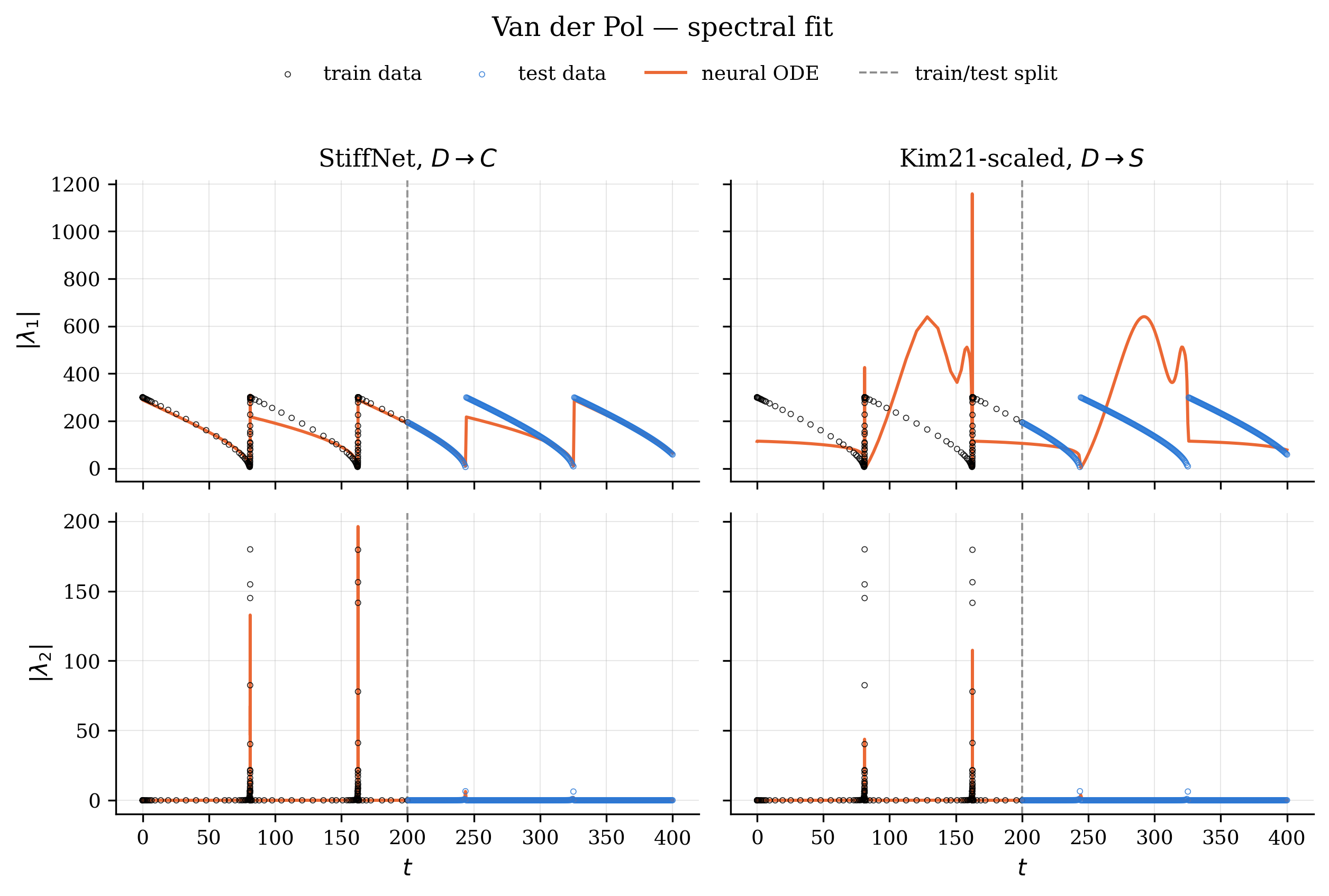}
    \caption{Van der Pol spectral fits for StiffNet trained with derivative matching + collocation along with Kim21-scaled trained with derivative matching + shooting.}
    \label{fig:vdp-stiffnet-fits-spectral}
\end{figure}

\begin{figure}[p]
    \centering
    \includegraphics[width=0.80\linewidth]
        {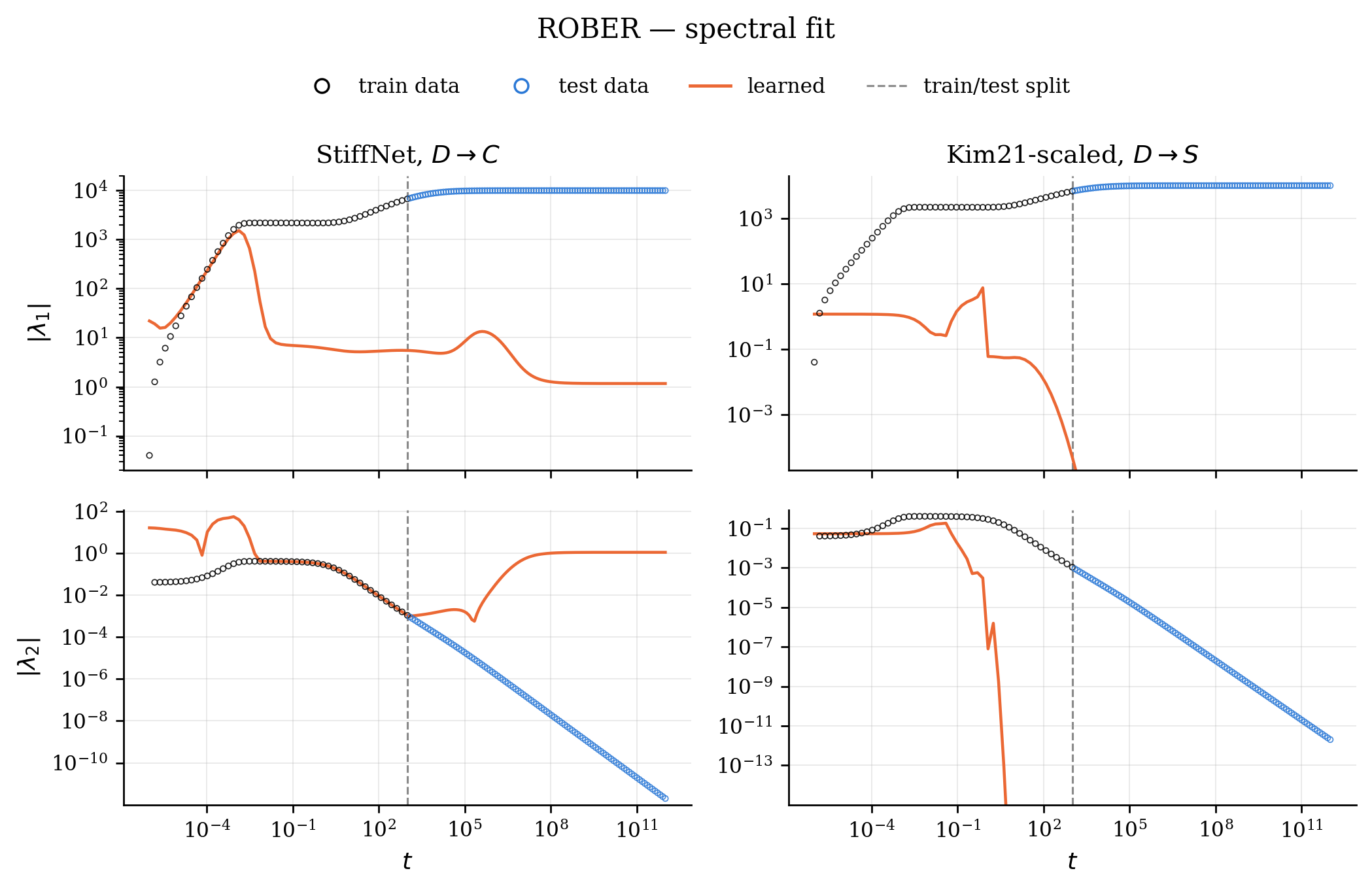}
    \caption{ROBER spectral fits for StiffNet trained with derivative matching + collocation along with Kim21-scaled trained with derivative matching + shooting.}
    \label{fig:rober-fits-spectral}
\end{figure}

\begin{figure}[p]
    \centering
    \includegraphics[width=0.65\linewidth]
        {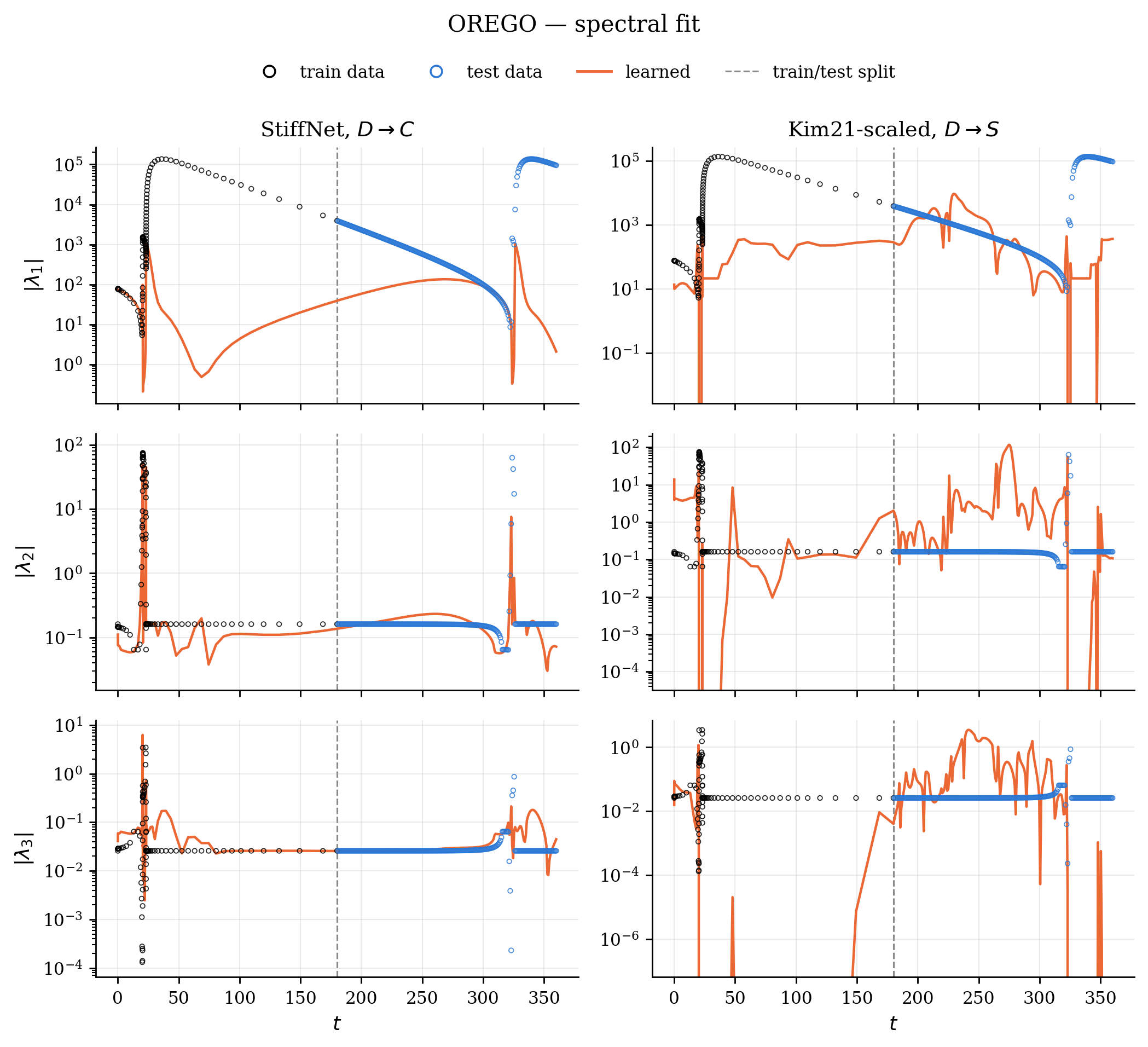}
    \caption{OREGO spectral fits for StiffNet trained with derivative matching + collocation along with Kim21-scaled trained with derivative matching + shooting.}
    \label{fig:orego-fits-spectral}
\end{figure}

\begin{figure}[p]
    \centering
    \includegraphics[width=0.80\linewidth]
        {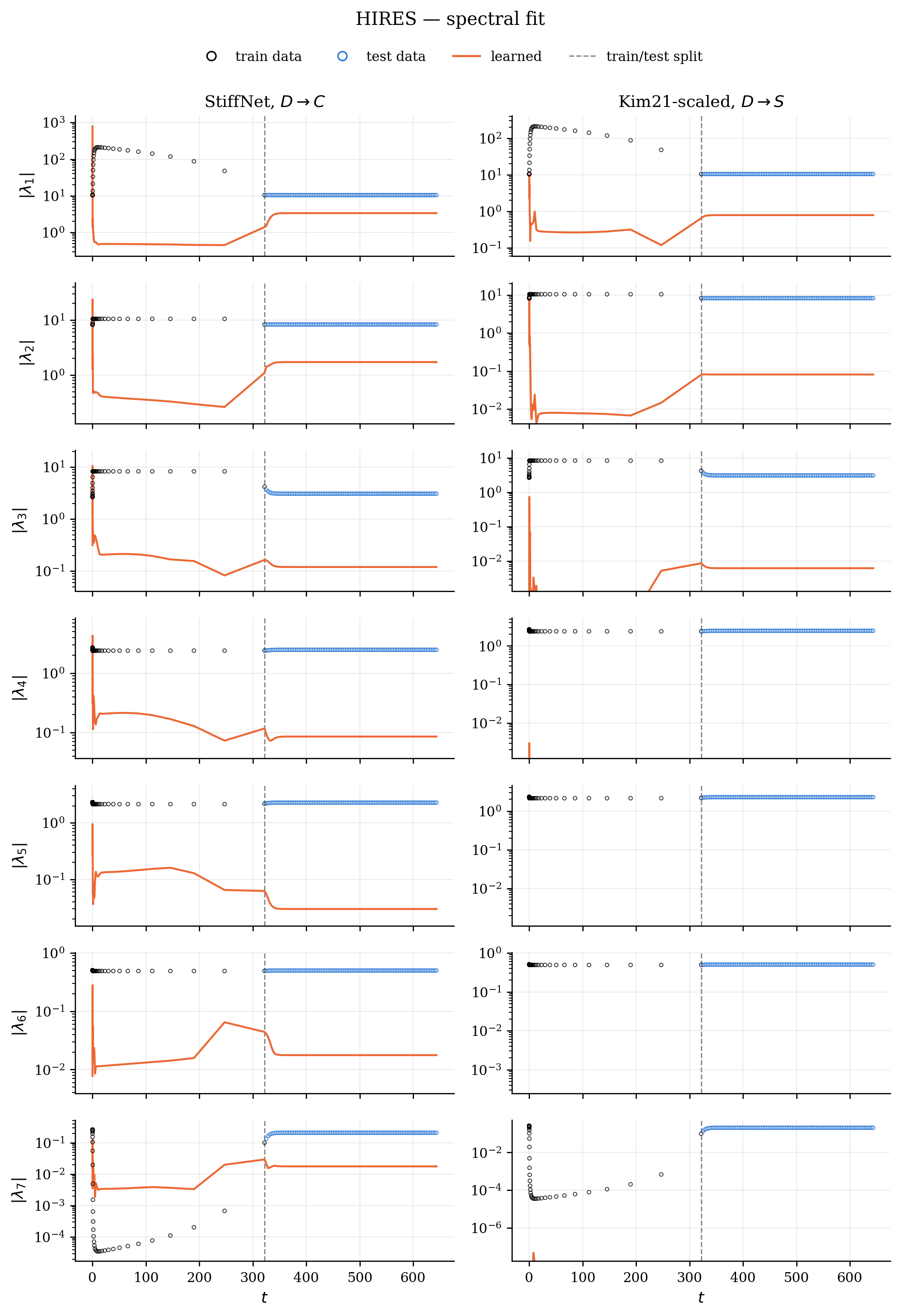}
    \caption{HIRES spectral fits for StiffNet trained with derivative matching + collocation along with Kim21-scaled trained with derivative matching + shooting.}
    \label{fig:hires-fits-spectral}
\end{figure}

\begin{figure}[p]
    \centering
    \includegraphics[width=0.80\linewidth]
        {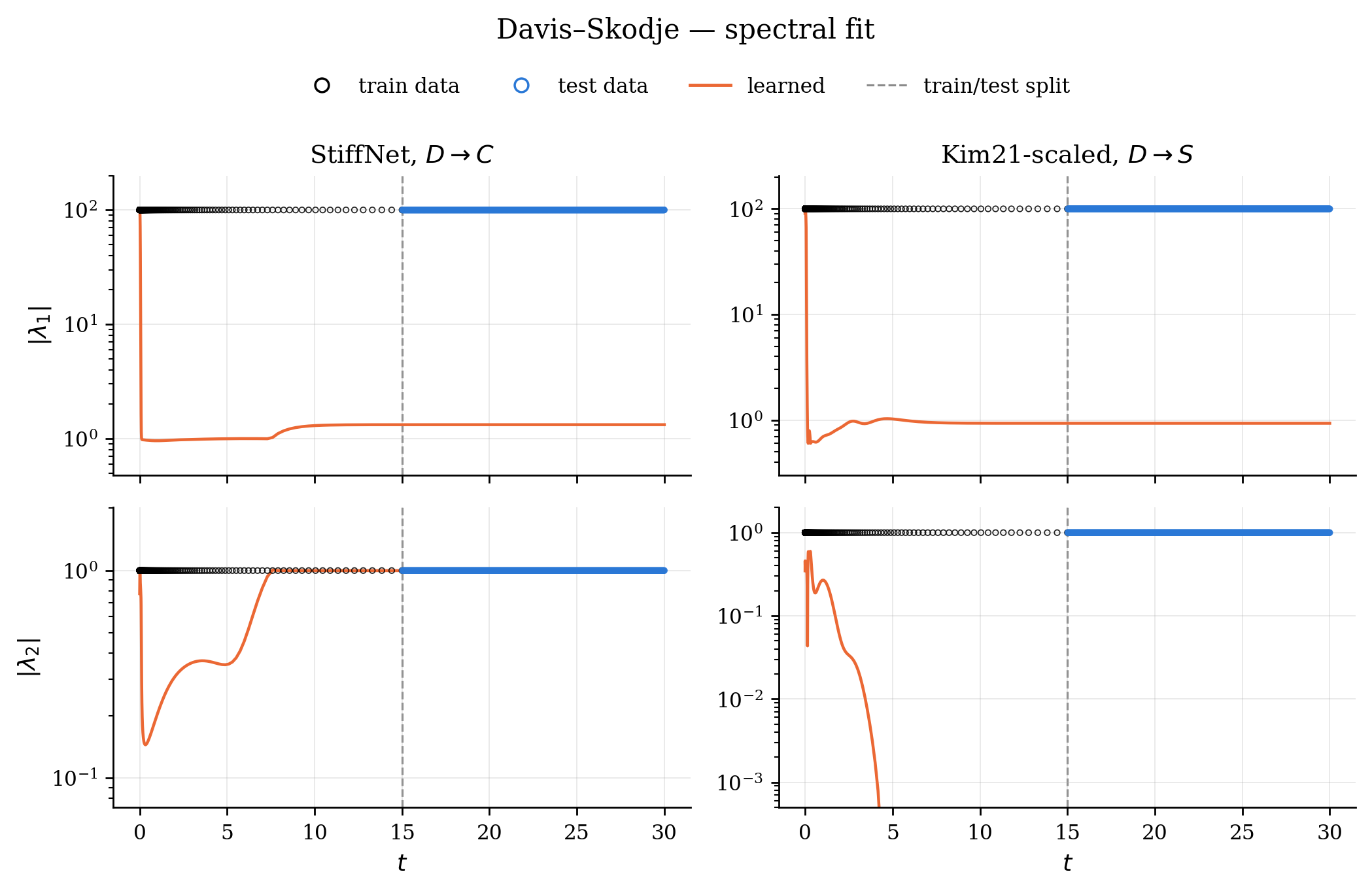}
    \caption{Davis--Skodje spectral fits for StiffNet trained with derivative matching + collocation along with Kim21-scaled trained with derivative matching + shooting.}
    \label{fig:davis-skodje-fits-spectral}
\end{figure}

\begin{figure}[p]
    \centering
    \includegraphics[width=0.80\linewidth]
        {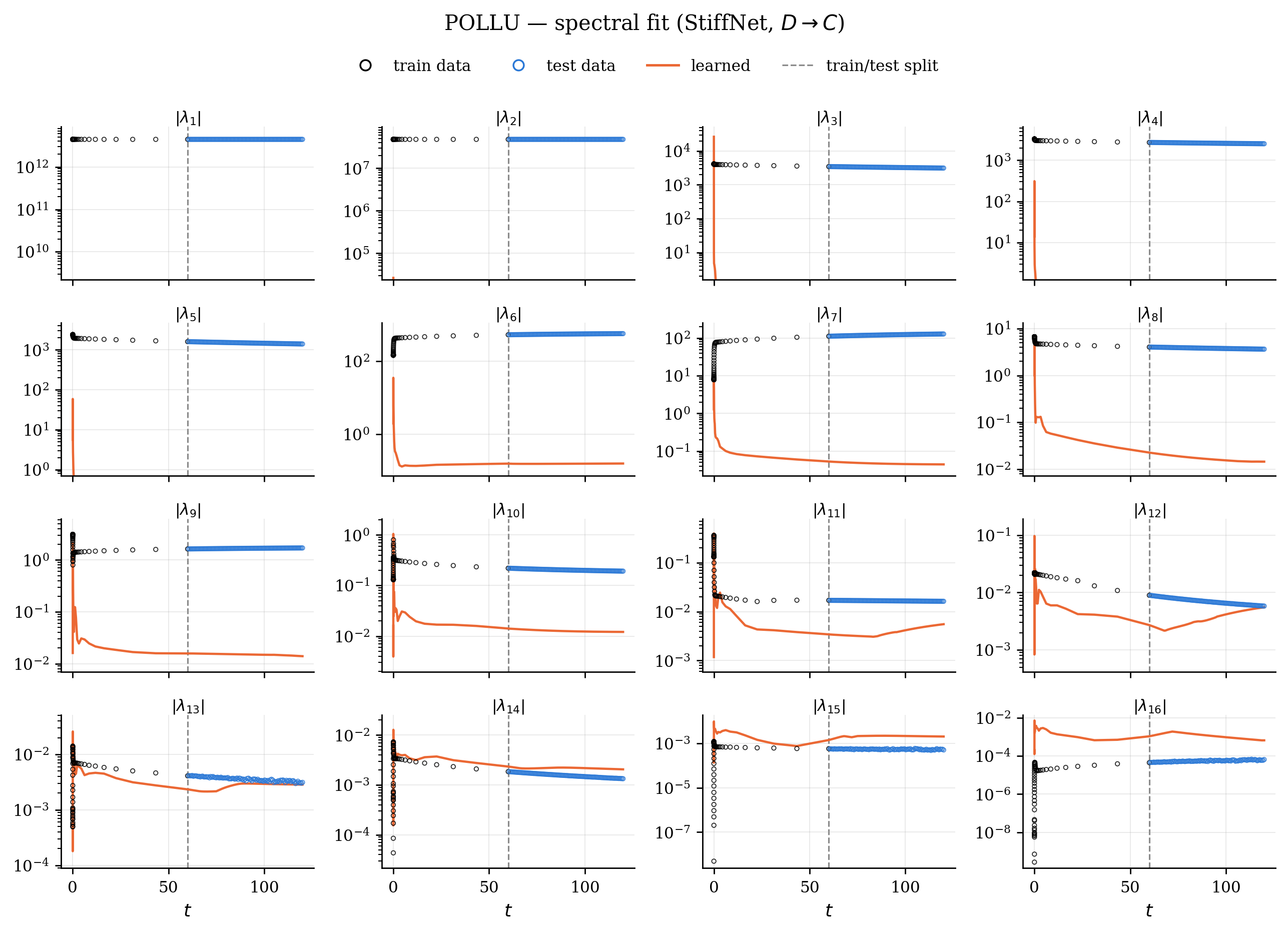}
    \caption{POLLU spectral fits for StiffNet trained with derivative matching + collocation.}
    \label{fig:pollu-fits-spectral}
\end{figure}

Figures~\ref{fig:vdp-stiffnet-fits-spectral}--\ref{fig:pollu-fits-spectral} compare the learned and true Jacobian eigenvalue magnitudes. StiffNet with D$\to$C fits the training trajectory closely on all problems (Table~\ref{tab:training-ablation}), yet on these same problems, the fast eigenvalues are underestimated by orders of magnitude over much of the training interval. These results are consistent with the example in Section~\ref{sec:scalar-analysis}: a close trajectory fit does not imply spectral recovery. 

\pagebreak
\clearpage
\subsection{Metrics}\label{app:metrics}
To quantify the correctness of the learned neural ODEs we have used three different metrics that we present here. For all metrics we consider a differential equation with $d$ species, discretized on a temporal grid with $N$ points in the domain $[T_0,T_1]$. We denote by $y_j(t)$ the true value of the trajectory for species $j$ at time $t$, and $\hat{y}_j(t)$ the equivalent Neural ODE approximation. Similarly, we let $f:\mathbb{R}^d\to \mathbb{R}^d$ be the right hand side of the differential equation, and $\hat{f}_{\theta}:\mathbb{R}^d\to \mathbb{R}^d$ the neural network. Lastly, we let $\lambda_j(t)$ and $\hat{\lambda}_j(t)$ refer to the absolute value of the eigenvalues of $J_f(t)$ and $J_{\hat{f}_{\theta}}(t)$, respectively, where $J$ refers to the Jacobian. 

For a true quantity $q_j(t)$ and its approximation $\hat{q}_j(t)$, all three metrics take the form
\begin{equation}
    E(\hat{q}, q) = \frac1d \sum_{j=1}^d \left(\frac{\sum_{i=1}^N |\hat{q}_j(t_i) - q_j(t_i)|^2}{\left(\sqrt{\sum_{i=1}^N |q_j(t_i)|^2} + \sqrt{N}\,a_j\right)^2}\right),
    \qquad a_j = 10^{-3}\max_{t\in[T_0,T_1]} |q_j(t)|,
    \label{eq:general-error}
\end{equation}
where the maximum is taken over the true solution on the training interval. The term $a_j$ acts as an absolute tolerance: where $|q_j|$ is large the error reduces to the relative error, and where the true values decay towards zero it becomes an absolute error rather than dividing by a vanishing quantity. Setting $a_j = 0$ recovers the purely relative error.

\textbf{Trajectory error}
\begin{equation}
    E_{traj} = E(\hat{y}, y)
    \label{eq:trajectory-error}
\end{equation}

\textbf{Vector-Field Error}
\begin{equation}
    E_{VF} = E\big(\hat{f}_{\theta}(y), f(y)\big)
    \label{eq:velocity-field-error}
\end{equation}

\textbf{Spectral Error}
\begin{equation}
    E_{spectral} = E(\hat{\lambda}, \lambda)
    \label{eq:spectral-error}
\end{equation}
Eigenvalues that vanish identically because of conservation laws are excluded from the spectral error.

The trajectory error measures how closely the model reproduces the observed trajectory. The vector-field error measures the discrepancy between the learned and true vector-fields along the trajectory. The spectral error measures whether the learned model successfully recovers the local rates of the dynamics, which are often closely related to stiffness. There is no clear correlation between these three metrics; often, a model is able to produce small trajectory errors with large vector-field errors, or vice versa. 

The error computed on the same temporal domain as that of the training data, i.e. $[T_0, T_1]$, is referred to as the \textit{training} error. The error computed on an extrapolated temporal domain, $[T_1,T_2]$, is referred to as the \textit{test} error. We refer to table \ref{tab:sampling} for an overview over these domains.

\subsection{Reliability of extrapolation}\label{app:reliability-of-training}

Table \ref{tab:reliability-ablation} reports how often each test achieves a normalized error lower than that of predicting zero. See table \ref{tab:main-results} for the errors achieved by predicting zero. Standard deviation of trajectory error is computed over the subset of successful runs, and training time, which includes the $D$ stage, is averaged over all runs.

The reported training times also vary substantially. On Van der Pol, StiffNet with collocation takes an average of 63 seconds, compared with $20.9$ minutes for Kim21 with shooting. On OREGO, the corresponding times are 96 seconds and 1.65 hours, although the shooting configuration meets the accuracy criterion more often.

All experiments were implemented in Julia \cite{juliaLang}. Numerical integration for shooting-based training and trajectory evaluation was performed using DifferentialEquations.jl \cite{rackauckas2017differentialequations}.
Experiments were run on a shared HPC cluster using one CPU core and 8 GB of memory per task. Jobs were scheduled across heterogeneous AMD EPYC nodes, so individual runs may have used different CPU models.

\begin{table*}[h]
\centering
\caption{Reliability of extrapolation. A run succeeds if its Traj.\ error is below that of predicting zero. Best results are in \textbf{bold}.}
\label{tab:reliability-ablation}
\resizebox{\textwidth}{!}{%
\begin{tabular}{ll|ccc}
\toprule
\textbf{Training Method} & \textbf{Problem} & \textbf{\# Successful Runs} & \textbf{Std. Traj. Error} & \textbf{Avg. Training Time} \\
\midrule
StiffNet + D$\to$C & VDPOL        & \textbf{26/50} & \textbf{1.396e-01} & \textbf{63s} \\
                   & POLLU        & \textbf{36/50} & \textbf{4.608e-02} & \textbf{1.57 h} \\
                   & ROBER        & \textbf{19/50} & \textbf{2.299e-01} & 49s \\
                   & OREGO        & 11/50 & 2.909e-01 & 96s \\
                   & HIRES        & 0/50  & --        & \textbf{3.0 min} \\
                   & Davis--Skodje & \textbf{5/50} & \textbf{6.875e-10} & \textbf{2.9 min} \\
\midrule
StiffNet + D$\to$S & VDPOL        & 5/50  & 1.945e-01 & 12.5 min \\
                   & POLLU        & 0/50  & --        & -- \\
                   & ROBER        & 9/50  & 3.034e-01 & 9.8 min \\
                   & OREGO        & \textbf{25/50} & 2.601e-02 & 1.39 h \\
                   & HIRES        & 0/50  & --        & 2.00 h \\
                   & Davis--Skodje & 0/50 & --        & 6.7 min \\
\midrule
Kim21 + D$\to$S    & VDPOL        & 1/50  & --        & 20.9 min \\
                   & POLLU        & 0/50  & --        & -- \\
                   & ROBER        & 0/50  & --        & 9.5 min \\
                   & OREGO        & 12/50 & 4.286e-02 & 1.65 h \\
                   & HIRES        & 0/50  & --        & 2.13 h \\
                   & Davis--Skodje & 0/50 & --        & 10.4 min \\
\midrule
Kim21 + D$\to$C    & VDPOL        & 1/50  & --        & 71s \\
                   & POLLU        & 0/50  & --        & 1.85 h \\
                   & ROBER        & 0/50  & --        & \textbf{45s} \\
                   & OREGO        & 12/50 & \textbf{2.257e-02} & \textbf{94s} \\
                   & HIRES        & 0/50  & --        & 3.5 min \\
                   & Davis--Skodje & 0/50 & --        & 4.0 min \\
\bottomrule
\end{tabular}}
\end{table*}

\subsection{Multiple shooting}
\label{app:multiple-shooting}

Multiple shooting (MS) provides an additional comparison between single
shooting and simultaneous collocation. It shortens the integration intervals while retaining differentiation through the flow on each interval. For scalar decay $\dot u=-au$, a segment of length $H>0$ with initial state $z$ has flow $\Phi_H(z)=ze^{-aH}$. Writing $\beta=\log (a/\rho)$ gives
\begin{equation}
    \partial_\beta\Phi_H(z)=-aHze^{-aH}\longrightarrow 0
    \label{eq:ms-segment-sensitivity}
\end{equation}
as $aH \to \infty$ for fixed $z$. Shorter segments can therefore mitigate attenuation, but do not automatically remove it when the segment duration remains long relative to the candidate decay timescale.

We evaluate MS directly and after derivative matching (D$\to$MS), using MLP, Kim21, and StiffNet with the original network sizes and default benchmark initial conditions. Each configuration uses the same 50 network initialization seeds. 

The training grid is divided into $M_{\mathrm{MS}}$ segments of at most ten sampling intervals. For each segment $k\geq2$, let $b_k$ denote the index of its first observation. The first segment starts from the known initial condition. Each later segment starts from a free physical state $U_k\in\mathbb{R}^d$, initialized as $U_k^{(0)}=y_{b_k}$ and optimized jointly with the network parameters $\theta$. We denote the rollout on segment $k$ by $\hat y^{(k)}$, so that $\hat y^{(k)}(t_{b_k})=U_k$ for $k\geq2$.

The objective uses the same observation misfit as single shooting, evaluated on the segment rollouts, plus the soft continuity penalty
\begin{equation}
    \frac{1}{dN}
    \sum_{k=2}^{M_{\mathrm{MS}}}\sum_{j=1}^{d}
    \frac{
        \left|
        \hat y_j^{(k-1)}(t_{b_k})-U_{k,j}
        \right|
    }{y_{\mathrm{scale},j}}.
    \label{eq:ms-continuity-penalty}
\end{equation}
 Here $N$ is the number of training observations and $y_{\mathrm{scale},j}$ is the species scale defined in Appendix B.1. 

The MS stage runs Adam (learning rate $5\times10^{-3}$) for 1,000 iterations with forward-mode gradients through the solver and, as in single shooting, returns the lowest-loss iterate; D$\to$MS starts it from the derivative-matching parameters. Each segment is integrated with the same solver and tolerances as single shooting. The segment length was selected in a small pilot using training-window error only, and held fixed across problems. At evaluation the segment states are discarded and the model is rolled out from the initial condition, as for all other methods. POLLU is omitted from this additional comparison due to computational time constraints.

Tables~\ref{tab:ms-median} and~\ref{tab:ms-minimum} report extrapolation errors using the metrics in Section~\ref{app:metrics}. StiffNet D$\to$C is included as a reference. Bold entries mark the lowest error among the displayed learned models when it is also below the zero baseline.

Table~\ref{tab:ms-reliability} reports completion and extrapolation success. Similar to Table \ref{tab:reliability-ablation} run succeeds if its trajectory error is below that of predicting zero. Unfinished runs are excluded from the error summaries but count as failures in the below-zero counts. 

Together with the main-text results, the expanded comparison shows that StiffNet D$\to$C retains the lowest median and minimum vector-field errors among the tested configurations on all five benchmarks. It also achieves the lowest median trajectory error on VDPOL, ROBER, and Davis--Skodje, and the lowest minimum trajectory error on these three problems and OREGO. D$\to$S with StiffNet has the lowest median trajectory error on OREGO, whereas MS with StiffNet has the lowest median and minimum trajectory errors on HIRES. 

We note that OREGO illustrates the distinction between the frequency and magnitude of improvement. MS improves on zero in 48/50 MLP runs and 43/50 StiffNet runs, but none satisfies $E_{\mathrm{traj}}<0.99E_{\mathrm{traj}}^{u\equiv0}$. In particular, the MS runs on MLP and StiffNet both seem to be learning something close to the zero estimate. 

Spectral rankings differ. For example, D$\to$MS with MLP achieves the lowest median spectral errors on Davis--Skodje and HIRES. This is consistent with the distinction between fitting trajectories and vector-field values and recovering the local Jacobian spectrum. Multiple shooting improves on single shooting in several settings, but the tested configurations do not consistently reproduce the trajectory and vector-field improvements of StiffNet D$\to$C. These comparisons do not isolate sensitivity attenuation as the cause of the observed performance differences.

\begin{table}[t]
\centering
\small
\caption{Median extrapolation errors with multiple shooting.}
\label{tab:ms-median}
\setlength{\tabcolsep}{3pt}
\resizebox{\linewidth}{!}{%
\begin{tabular}{ll|ccc|ccc|c|c}
\toprule
& & \multicolumn{3}{c|}{MS} & \multicolumn{3}{c|}{D$\to$MS} & D$\to$C & \\
\textbf{Problem} & \textbf{Metric} & MLP & Kim21 & StiffNet & MLP & Kim21 & StiffNet & StiffNet & $u\equiv0$ \\
\midrule
VDPOL & Traj. & 1.071e+01 & 8.753e+00 & 9.333e-01 & 1.177e+02 & 1.081e+00 & 1.178e+00 & \textbf{4.155e-01} & 5.120e-01 \\
 & Spec. & 7.661e-01 & 7.719e-01 & 3.740e+01 & 2.442e-01 & 5.131e-01 & 1.574e-01 & \textbf{4.390e-02} & 7.768e-01 \\
 & VF & 8.347e-02 & 8.986e-03 & 4.375e+02 & 6.477e-04 & 8.828e-02 & 8.859e-04 & \textbf{4.549e-05} & 1.323e-02 \\
\midrule
ROBER & Traj. & 2.094e+04 & 2.863e+18 & 3.127e+00 & 4.529e+03 & 8.518e+20 & 4.449e+00 & 9.999e-01 & 9.349e-01 \\
 & Spec. & 4.997e+05 & \textbf{5.398e-01} & 3.531e+01 & 1.283e+05 & 5.403e-01 & 5.503e+01 & 6.865e+01 & 5.403e-01 \\
 & VF & 1.073e+08 & 1.968e+00 & 6.624e+00 & 3.523e+07 & 4.245e+01 & 7.060e-01 & 4.202e-01 & 5.306e-02 \\
\midrule
Davis--Skodje & Traj. & 1.921e-01 & 5.355e+05 & 6.872e-04 & 6.159e-02 & 1.701e+00 & 1.627e-03 & 7.843e-08 & 1.901e-09 \\
 & Spec. & 4.795e-01 & 9.875e-01 & 3.925e-01 & \textbf{2.878e-01} & 9.698e-01 & 4.808e-01 & 4.703e-01 & 9.980e-01 \\
 & VF & 4.023e-01 & 4.216e-02 & 1.719e-04 & 1.454e-01 & 3.168e-05 & 2.419e-06 & 8.791e-09 & 1.521e-09 \\
\midrule
OREGO & Traj. & 9.865e-01 & 4.446e+21 & 9.860e-01 & 9.873e-01 & 7.550e+01 & \textbf{9.851e-01} & 1.181e+00 & 9.868e-01 \\
 & Spec. & 9.905e-01 & 1.213e+00 & 9.234e-01 & 2.419e+00 & 6.781e+00 & 9.331e-01 & \textbf{8.753e-01} & 9.583e-01 \\
 & VF & 7.553e-01 & 1.763e+02 & 2.866e-01 & 5.853e-01 & 1.488e+00 & 8.795e-02 & \textbf{4.730e-06} & 7.513e-01 \\
\midrule
HIRES & Traj. & 9.891e+06 & 5.455e+04 & 1.761e+03 & 1.368e+04 & 3.751e+04 & 6.306e+03 & 1.794e+04 & 5.522e-01 \\
 & Spec. & 1.072e+00 & 9.897e-01 & 8.743e-01 & \textbf{4.244e-01} & 9.863e-01 & 8.237e-01 & 7.974e-01 & 9.920e-01 \\
 & VF & 3.070e+07 & 1.022e+01 & 1.419e+01 & 1.678e+04 & 1.239e+01 & 1.071e+01 & 9.383e+00 & 1.001e-01 \\
\bottomrule
\end{tabular}%
}
\end{table}

\begin{table}[t]
\centering
\small
\caption{Minimum extrapolation errors with multiple shooting.}
\label{tab:ms-minimum}
\setlength{\tabcolsep}{3pt}
\resizebox{\linewidth}{!}{%
\begin{tabular}{ll|ccc|ccc|c|c}
\toprule
& & \multicolumn{3}{c|}{MS} & \multicolumn{3}{c|}{D$\to$MS} & D$\to$C & \\
\textbf{Problem} & \textbf{Metric} & MLP & Kim21 & StiffNet & MLP & Kim21 & StiffNet & StiffNet & $u\equiv0$ \\
\midrule
VDPOL & Traj. & 5.472e-01 & 5.058e-01 & 5.124e-01 & 7.107e-01 & 5.322e-01 & 1.070e-01 & \textbf{1.137e-03} & 5.120e-01 \\
 & Spec. & 7.469e-01 & 7.391e-01 & 5.467e+00 & 9.288e-02 & 8.197e-02 & 3.048e-02 & \textbf{4.804e-03} & 7.768e-01 \\
 & VF & 6.746e-03 & 3.558e-03 & 1.099e+01 & 5.470e-05 & 1.244e-04 & 5.776e-05 & \textbf{5.785e-06} & 1.323e-02 \\
\midrule
ROBER & Traj. & 4.992e+01 & 3.752e+11 & 8.157e-02 & 2.516e+01 & 5.303e+17 & 1.047e-01 & \textbf{3.828e-02} & 9.349e-01 \\
 & Spec. & 2.338e+04 & 5.292e-01 & 7.113e-01 & 1.987e+03 & 5.387e-01 & 5.632e-01 & \textbf{5.179e-01} & 5.403e-01 \\
 & VF & 3.065e+06 & 4.606e-02 & 2.358e-01 & 3.372e+06 & 3.934e+00 & 3.172e-02 & \textbf{1.570e-02} & 5.306e-02 \\
\midrule
Davis--Skodje & Traj. & 6.146e-03 & 1.825e+05 & 6.082e-06 & 1.582e-04 & 8.700e-04 & 9.831e-08 & \textbf{2.098e-10} & 1.901e-09 \\
 & Spec. & 4.437e-01 & 9.716e-01 & 2.662e-01 & \textbf{5.247e-03} & 2.768e-01 & 2.807e-01 & 3.862e-02 & 9.980e-01 \\
 & VF & 2.512e-04 & 1.052e-06 & 5.334e-06 & 1.326e-03 & 2.344e-06 & 9.738e-09 & \textbf{2.619e-12} & 1.521e-09 \\
\midrule
OREGO & Traj. & 9.861e-01 & 9.845e-01 & 9.793e-01 & 8.845e-01 & 9.218e-01 & 9.702e-01 & \textbf{1.921e-01} & 9.868e-01 \\
 & Spec. & 9.453e-01 & 9.290e-01 & 7.981e-01 & 9.507e-01 & 1.012e+00 & 8.109e-01 & \textbf{7.073e-01} & 9.583e-01 \\
 & VF & 7.298e-01 & 6.616e-01 & 4.842e-03 & 5.225e-01 & 3.606e-01 & 2.996e-03 & \textbf{2.209e-07} & 7.513e-01 \\
\midrule
HIRES & Traj. & 1.598e+04 & 1.114e+04 & 2.947e+01 & 7.971e+01 & 4.741e+03 & 6.288e+01 & 1.986e+02 & 5.522e-01 \\
 & Spec. & \textbf{2.916e-01} & 9.602e-01 & 3.312e-01 & 3.054e-01 & 8.754e-01 & 4.778e-01 & 5.388e-01 & 9.920e-01 \\
 & VF & 1.006e+06 & 1.543e+00 & 4.461e-01 & 4.135e+02 & 1.545e+00 & 1.656e+00 & 2.569e-01 & 1.001e-01 \\
\bottomrule
\end{tabular}%
}
\end{table}

\begin{table}[t]
\centering
\small
\caption{Completion and extrapolation success with multiple shooting.}
\label{tab:ms-reliability}
\setlength{\tabcolsep}{4pt}
\resizebox{\linewidth}{!}{%
\begin{tabular}{ll|ccc|ccc|c}
\toprule
& & \multicolumn{3}{c|}{MS} & \multicolumn{3}{c|}{D$\to$MS} & D$\to$C \\
\textbf{Problem} & \textbf{Statistic} & MLP & Kim21 & StiffNet & MLP & Kim21 & StiffNet & StiffNet \\
\midrule
VDPOL & \textit{Completed} & 50/50 & 50/50 & 50/50 & 28/50 & 42/50 & 48/50 & 50/50 \\
 & \textit{Below zero} & 0/50 & 1/50 & 0/50 & 0/50 & 0/50 & 5/50 & 26/50 \\
\midrule
ROBER & \textit{Completed} & 49/50 & 50/50 & 50/50 & 50/50 & 50/50 & 50/50 & 50/50 \\
 & \textit{Below zero} & 0/50 & 0/50 & 5/50 & 0/50 & 0/50 & 10/50 & 19/50 \\
\midrule
Davis--Skodje & \textit{Completed} & 50/50 & 50/50 & 50/50 & 50/50 & 50/50 & 50/50 & 50/50 \\
 & \textit{Below zero} & 0/50 & 0/50 & 0/50 & 0/50 & 0/50 & 0/50 & 5/50 \\
\midrule
OREGO & \textit{Completed} & 50/50 & 20/50 & 50/50 & 49/50 & 23/50 & 40/50  & 50/50 \\
 & \textit{Below zero} & 48/50 & 1/50 & 43/50 & 6/50 & 4/50 & 26/50 & 11/50 \\
\midrule
HIRES & \textit{Completed} & 46/50 & 50/50 & 50/50 & 50/50 & 49/50 & 48/50 & 50/50 \\
 & \textit{Below zero} & 0/50 & 0/50 & 0/50 & 0/50 & 0/50 & 0/50 & 0/50 \\
\bottomrule
\end{tabular}%
}
\end{table}

The following three subsections examine how extrapolation depends on the initial condition, how exposure to a fast transient affects spectral recovery and how fast-rate estimates change during training.

\subsection{Sensitivity to initial conditions}\label{app:ic-variation}

To assess sensitivity beyond network initialization, we repeat the comparison of Section \ref{sec:results} using ten perturbed initial conditions per benchmark and five network initialization seeds per condition. Each run fits a single trajectory independently, using the original training hyperparameters and evaluation intervals. 

We use perturbation scale $s=0.1$. For VDPOL, we add independent $\mathcal{N}(0,(2s)^2)$ perturbations to each initial state component. For ROBER, we sample $y_2(0)=10^{-3}sU_1$ and $y_3(0)=0.5sU_2$, with independent $U_1,U_2\sim\mathrm{Uniform}(0,1)$, and set $y_1(0)=1-y_2(0)-y_3(0)$ to preserve total mass. For the remaining benchmarks, each initial component is multiplied by $\exp(sZ)$, with independent $Z\sim\mathcal{N}(0,1)$; initially zero components remain zero.

Table \ref{tab:t2-ic-median} and~\ref{tab:t3-ic-min} report median and minimum extrapolation errors respectively. Runs exceeding the time limit are excluded, and undefined metric values are omitted. The zero prediction column reports the median baseline across initial conditions. Minima are selected independently for each metric and may therefore correspond to different initial conditions and network seeds. Success counts in Table \ref{tab:ic-reliability} instead compare each run against the zero prediction for its own initial condition. 

StiffNet with D$\to$C achieves the lowest median trajectory error among the evaluated neural models on VDPOL, POLLU, and Davis--Skodje. Note that the success counts are still problem dependent. Indeed, POLLU increases from 36/50 to 42/50, VDPOL decreases from 26/50 to 22/50, and ROBER decreases from 19/50 to 0/50 under initial-condition variation.

The ROBER decline motivates a closer examination of the information provided by the training trajectories. Five of the ten perturbed initial conditions place $y_2(0)$ within $20\%$ of its quasi-steady value, reducing the initial displacement from the quasi steady surface. A trajectory that exhibits little fast relaxation may constrain the associated Jacobian rate only weakly. Thus, one may posit that reduced fast transient exposure could be a contributor to the changed learning behavior. However, proximity alone does not establish the cause of extrapolation failures.

Sections~\ref{app:rober-fast-rate} and~\ref{app:fast-rate-training} examine two related questions: whether training corrects inaccurate fast-rate estimates, and whether those estimates depend on the amount of fast motion represented in the data.

\begin{table}[t]
\centering
\caption{Median extrapolation errors under initial-condition variation; the zero-prediction column reports the median over the ten initial conditions.}
\label{tab:t2-ic-median}
\resizebox{\textwidth}{!}{%
\begin{tabular}{ll|ccc|ccc|c}
\toprule
& & \multicolumn{3}{c|}{$\mathbf{D\to S}$} & \multicolumn{3}{c|}{$\mathbf{D\to C}$} & \\
\textbf{Problem} & \textbf{Metric} & \textbf{MLP} & \textbf{Kim21} & \textbf{StiffNet} & \textbf{MLP} & \textbf{Kim21} & \textbf{StiffNet} & $u\equiv0$ \\
\midrule
\multirow{3}{*}{VDPOL} & Traj. & 2.754e+01 & 1.047e+00 & 1.430e+00 & 2.718e+01 & 1.036e+00 & 9.041e-01 & 6.006e-01 \\
 & Spec. & 3.396e-01 & 7.494e-01 & 3.308e-01 & 3.413e-01 & 4.985e-01 & \textbf{1.214e-01} & 7.996e-01 \\
 & VF & 2.569e-02 & 7.510e-01 & 8.112e-03 & 3.985e-03 & 5.269e-03 & \textbf{3.801e-05} & 1.279e-01 \\
\midrule
\multirow{3}{*}{POLLU} & Traj. & -- & -- & -- & 1.221e+37 & 8.220e+01 & \textbf{7.239e-03} & 9.955e-01 \\
 & Spec. & -- & -- & -- & 1.252e+05 & \textbf{9.937e-01} & 3.175e+01 & 9.937e-01 \\
 & VF & -- & -- & -- & 7.559e+05 & 7.681e-01 & \textbf{1.469e-01} & 4.960e-01 \\
\midrule
\multirow{3}{*}{ROBER} & Traj. & 5.071e+03 & 1.120e+20 & 1.062e+01 & 9.851e+12 & 1.228e+21 & 3.207e+02 & 9.356e-01 \\
 & Spec. & 7.753e+04 & 5.467e-01 & 4.011e+01 & 5.810e+04 & 5.427e-01 & 2.571e+01 & 5.418e-01 \\
 & VF & 6.147e+07 & 8.484e+01 & 2.348e+00 & 9.771e+05 & 1.961e+01 & 1.603e+00 & 5.507e-02 \\
\midrule
\multirow{3}{*}{OREGO} & Traj. & \textbf{9.850e-01} & 9.965e-01 & 9.915e-01 & 1.188e+02 & 7.837e+00 & 1.187e+00 & 9.876e-01 \\
 & Spec. & 1.830e+00 & 4.874e+00 & 9.808e-01 & 1.835e+00 & 4.800e+00 & \textbf{9.192e-01} & 9.746e-01 \\
 & VF & 6.415e-01 & 2.135e+00 & 5.854e+00 & 6.180e-01 & 3.961e-01 & \textbf{1.502e-05} & 8.383e-01 \\
\midrule
\multirow{3}{*}{HIRES} & Traj. & 1.335e+03 & 1.571e+04 & 6.160e+02 & 1.868e+08 & 4.844e+04 & 5.489e+03 & 5.792e-01 \\
 & Spec. & \textbf{4.898e-01} & 9.837e-01 & 9.186e-01 & 7.411e-01 & 9.852e-01 & 8.714e-01 & 9.924e-01 \\
 & VF & 1.407e+04 & 6.148e+00 & 4.859e+01 & 6.765e+01 & 3.854e+00 & 1.359e+01 & 1.631e-01 \\
\midrule
\multirow{3}{*}{Davis--Skodje} & Traj. & 3.487e-01 & 1.815e+00 & 6.475e-03 & 3.374e-06 & 1.295e-04 & 5.512e-08 & 1.838e-09 \\
 & Spec. & 2.467e+00 & 9.428e-01 & 4.919e-01 & 7.083e+00 & 9.303e-01 & \textbf{4.855e-01} & 9.980e-01 \\
 & VF & 1.023e+00 & 8.772e-05 & 5.300e-05 & 1.124e-04 & 4.631e-08 & 8.762e-09 & 1.521e-09 \\
\bottomrule
\end{tabular}%
}
\end{table}

\begin{table}[t]
\centering
\caption{Minimum extrapolation errors under initial-condition variation; the zero-prediction column reports the median over the ten initial conditions.}
\label{tab:t3-ic-min}
\resizebox{\textwidth}{!}{%
\begin{tabular}{ll|ccc|ccc|c}
\toprule
& & \multicolumn{3}{c|}{$\mathbf{D\to S}$} & \multicolumn{3}{c|}{$\mathbf{D\to C}$} & \\
\textbf{Problem} & \textbf{Metric} & \textbf{MLP} & \textbf{Kim21} & \textbf{StiffNet} & \textbf{MLP} & \textbf{Kim21} & \textbf{StiffNet} & $u\equiv0$ \\
\midrule
\multirow{3}{*}{VDPOL} & Traj. & 5.294e-01 & 3.690e-01 & 5.106e-01 & 5.259e-01 & 5.343e-01 & \textbf{1.012e-03} & 6.006e-01 \\
 & Spec. & 7.331e-02 & 2.619e-01 & 1.646e-02 & 7.331e-02 & 1.116e-01 & \textbf{2.529e-03} & 7.996e-01 \\
 & VF & 8.466e-05 & 7.513e-05 & 3.114e-05 & 8.466e-05 & 5.246e-05 & \textbf{2.409e-06} & 1.279e-01 \\
\midrule
\multirow{3}{*}{POLLU} & Traj. & -- & -- & -- & 1.498e+27 & 9.303e-01 & \textbf{1.352e-04} & 9.955e-01 \\
 & Spec. & -- & -- & -- & 3.055e+01 & \textbf{9.924e-01} & 1.048e+00 & 9.937e-01 \\
 & VF & -- & -- & -- & 1.173e+03 & 9.741e-03 & \textbf{8.957e-04} & 4.960e-01 \\
\midrule
\multirow{3}{*}{ROBER} & Traj. & 2.275e+01 & 2.527e+17 & \textbf{6.254e-01} & 8.043e+02 & 2.651e+17 & 1.155e+00 & 9.356e-01 \\
 & Spec. & 1.012e+03 & \textbf{5.101e-01} & 5.439e-01 & 2.062e+02 & 5.101e-01 & 5.101e-01 & 5.418e-01 \\
 & VF & 3.376e+05 & 4.466e+00 & 2.644e-02 & 2.787e+03 & 1.198e-01 & \textbf{1.139e-03} & 5.507e-02 \\
\midrule
\multirow{3}{*}{OREGO} & Traj. & 8.691e-01 & 8.641e-01 & 7.933e-01 & 9.131e-01 & 8.617e-01 & \textbf{4.054e-01} & 9.876e-01 \\
 & Spec. & 9.562e-01 & 9.533e-01 & 9.038e-01 & 9.480e-01 & 9.661e-01 & \textbf{6.833e-01} & 9.746e-01 \\
 & VF & 5.394e-01 & 3.091e-01 & 9.899e-03 & 5.157e-01 & 5.273e-02 & \textbf{1.019e-07} & 8.383e-01 \\
\midrule
\multirow{3}{*}{HIRES} & Traj. & 5.875e+01 & 2.140e+02 & 1.369e+00 & 1.634e+01 & 4.958e+02 & 2.033e+00 & 5.792e-01 \\
 & Spec. & \textbf{3.547e-01} & 8.488e-01 & 5.988e-01 & 4.980e-01 & 8.622e-01 & 4.153e-01 & 9.924e-01 \\
 & VF & 6.789e+02 & 5.062e-01 & 8.450e-01 & 2.622e+00 & 4.853e-01 & 1.128e+00 & 1.631e-01 \\
\midrule
\multirow{3}{*}{Davis--Skodje} & Traj. & 4.920e-03 & 2.152e-02 & 1.345e-06 & 1.573e-08 & 2.084e-08 & \textbf{1.518e-10} & 1.838e-09 \\
 & Spec. & 1.357e-01 & 2.583e-01 & 3.841e-01 & \textbf{6.616e-04} & 4.061e-01 & 4.356e-01 & 9.980e-01 \\
 & VF & 1.964e-02 & 3.989e-06 & 6.407e-10 & 6.223e-07 & 1.162e-11 & \textbf{1.068e-11} & 1.521e-09 \\
\bottomrule
\end{tabular}%
}
\end{table}

\begin{table}[ht]
  \centering
  \small
  \caption{StiffNet D$\to$C extrapolation success under
  initial-condition variation. }
  \label{tab:ic-reliability}
  \begin{tabular}{lcc}
    \toprule
    \textbf{Benchmark} & \textbf{Default IC} & \textbf{Varied ICs} \\
    \midrule
    VDPOL         & 26/50 & 22/50 \\
    POLLU         & 36/50 & 42/50 \\
    ROBER         & 19/50 & 0/50  \\
    OREGO         & 11/50 & 11/50 \\
    HIRES         & 0/50  & 0/50  \\
    Davis--Skodje & 5/50  & 2/50  \\
    \bottomrule
  \end{tabular}
\end{table}

\subsection{Fast transients and spectral recovery}
\label{app:rober-fast-rate}
Motivated by the ROBER sensitivity in Section \ref{app:ic-variation}, we vary the initial displacement from the quasi steady surface and examine StiffNet's recovery of the fastest Jacobian rate. This experiment tests whether exposing the fast relaxation improves spectral recovery and whether that improvement depends on the subsequent training formulation. 

The quasi-steady value $y_2^\ast(y_1, y_3)$ satisfies:
\begin{equation}
    k_1 y_1 - k_2 (y_2^*)^2 - k_3 y_2^* y_3 = 0,
    \label{eq:rober-quasi-steady}
\end{equation}
which balances production and consumption of the fast species $y_2$. When balanced, this approximates the slow manifold. For each $y_3(0)\in\{0,0.05,0.25\}$ we construct initial conditions satisfying
\begin{equation}
    y_2(0)=(1+\delta)y_2^*(y_1(0),y_3(0)),
    \qquad \delta\in\{0,2\},
    \label{eq:rober-initial-offset}
\end{equation}
together with $y_1(0)+y_2(0)+y_3(0)=1$. The $\delta = 0$ initialization starts on the quasi steady surface whereas $\delta =2$ exposes a fast initial relaxation. Each initial condition uses five matched network initialization seeds, 
noise-free observations, and the same non-adaptive sampling grid. 

We evaluate fast recovery during the initial transient and during the subsequent quasi steady portion of the training trajectory. In the latter, production and consumption of $y_2$ approximately balance while $y_1, y_3$ continue to evolve. In both cases the Jacobian rate remains well defined as it describes the relaxation of perturbations away from the quasi steady surface even when the observed trajectory contains little motion in that direction. 

Table~\ref{tab:rober-transient-rates} reports median learned/true fast-rate magnitude ratios during the visible transient for $\delta=2$. The ratios range from $0.88$ to $1.00$ across all three training approaches, with much of the recovery already achieved by derivative matching.

\begin{table}[ht]
  \centering
  \small
  \caption{StiffNet fast-rate recovery during the visible ROBER training transient $(\delta = 2)$. Entries are median learned/true fast rate magnitude ratios: one indicates exact recovery.}
  \label{tab:rober-transient-rates}
  \begin{tabular}{cccc}
    \toprule
    $y_3(0)$ & D & D$\to$S & D$\to$C \\
    \midrule
    0    & 0.94 & 0.94 & 0.98 \\
    0.05 & 0.88 & 0.97 & 0.88 \\
    0.25 & 0.99 & 0.92 & 1.00 \\
    \bottomrule
  \end{tabular}
\end{table}

Table~\ref{tab:rober-qss-rates} compares both offsets at matched quasi-steady observation times. With $\delta = 0$, all three approaches substantially underestimate the fast rate. Initial transient exposure improves every reported quasi-steady ratio, but the remaining error depends strongly on $y_3(0)$. For D$\to$C, the ratio rises from $1.1\times10^{-4}$ to $0.19$ at $y_3(0)=0.05$, and from $1.4\times10^{-5}$ to $0.76$ at $y_3(0)=0.25$. Accurate recovery during the initial transient therefore does not extend uniformly to the later training states. 

\begin{table}[ht]
  \centering
  \small
  \caption{StiffNet fast-rate recovery at quasi steady ROBER training times. Entries are median learned/true fast rate magnitude ratios: one indicates exact recovery.}
  \label{tab:rober-qss-rates}
  \begin{tabular}{ccccc}
    \toprule
    $y_3(0)$ & Offset $\delta$ & D & D$\to$S & D$\to$C \\
    \midrule
    0    & 0  & $1.4\times10^{-4}$ & $1.4\times10^{-4}$ & $1.2\times10^{-4}$ \\
    0    & +2 & $6.0\times10^{-3}$ & $9.9\times10^{-3}$ & $4.9\times10^{-3}$ \\
    \midrule
    0.05 & 0  & $9.2\times10^{-5}$ & $1.1\times10^{-4}$ & $1.1\times10^{-4}$ \\
    0.05 & +2 & $0.19$             & $0.31$             & $0.19$             \\
    \midrule
    0.25 & 0  & $2.3\times10^{-5}$ & $9.5\times10^{-6}$ & $1.4\times10^{-5}$ \\
    0.25 & +2 & $0.91$             & $0.59$             & $0.76$             \\
    \bottomrule
  \end{tabular}
\end{table}

The comparison supports fast transient exposure as an important source of information for spectral recovery. We next return to the default initial conditions and examine the complementary question of how training changes initially inaccurate fast rate estimates.

\subsection{Fast-rate diagnostic details}
\label{app:fast-rate-training}

This subsection supplements Section~\ref{subsec:fast-rate-correction}. We evaluate the default benchmark initial conditions after derivative matching and after subsequent shooting or collocation.

For each run, we take the median base-10 logarithm of the learned-to-true fast-rate magnitude ratio over visible training points. A median above $0.05$ is classified as overestimated, below $-0.05$ as underestimated, and otherwise as within tolerance. The tolerance corresponds to a multiplicative factor of $10^{0.05}\approx1.122$. Incomplete runs and runs with undefined diagnostic values are omitted, so the totals in Table~\ref{tab:over-approx-under} can differ between training stages.

The starting regimes also differ across architectures. Kim21 predominantly underestimates the rate on ROBER, OREGO, HIRES, and POLLU, but is usually within tolerance on VDPOL and Davis--Skodje. StiffNet is within tolerance on Davis--Skodje at every training stage. Thus, overestimation is relevant to several benchmarks but is not a universal description of the
warm start.

\end{document}